\IfFileExists{venue_preamble.tex}{\def\VenueMode{1}
  \input{venue_preamble}
}{\documentclass[11pt]{article}
  \usepackage[margin=1in]{geometry}
}

\usepackage[T1]{fontenc}
\usepackage{microtype}
\usepackage{amsmath}
\usepackage{amssymb}
\usepackage{amsthm}
\usepackage{aliascnt}
\usepackage{mathtools}
\usepackage{graphicx}
\usepackage{booktabs}
\usepackage{xcolor}
\usepackage{tikz}
\usetikzlibrary{arrows.meta}
\usepackage{needspace}
\definecolor{linkblue}{HTML}{004488}
\definecolor{tolblue}{HTML}{4477AA}
\definecolor{tolred}{HTML}{EE6677}
\usepackage{algorithm}
\usepackage{algpseudocode}
\usepackage{hyperref}
\usepackage[nameinlink,capitalize,noabbrev]{cleveref}

\crefname{algorithm}{Algorithm}{Algorithms}
\crefname{fact}{Fact}{Facts}
\crefname{claim}{Claim}{Claims}
\Crefname{algorithm}{Algorithm}{Algorithms}
\algrenewcommand\algorithmicrequire{\textbf{Input:}}
\algrenewcommand\algorithmicensure{\textbf{Output:}}
\algrenewcommand\textproc{\textsf}
\algrenewcommand\algorithmiccomment[1]{\hfill\(\triangleright\)\,\parbox[t]{.34\linewidth}{\raggedright #1}}
\makeatletter
\providecommand{\theHALG@line}{}
\renewcommand{\theHALG@line}{\thealgorithm.\arabic{ALG@line}}
\makeatother

\ifdefined\VenueMode
\else
  \hypersetup{
    colorlinks=true,
    citecolor=linkblue,
    linkcolor=linkblue,
    urlcolor=linkblue,
    bookmarksnumbered=true
  }
\fi

\graphicspath{{figures/}}
\allowdisplaybreaks

\newcommand{\R}{\mathbb{R}}

\newcommand{\E}{\mathbb{E}}
\newcommand{\norm}[1]{\left\lVert #1 \right\rVert}
\newcommand{\abs}[1]{\left\lvert #1 \right\rvert}
\newcommand{\inner}[2]{\left\langle #1, #2 \right\rangle}
\newcommand{\citevenue}[2][]{\nocite{#2}\hyperlink{cite.#2}{[#1]}}
\newcommand{\citeurl}[2]{\url{#2}}

\DeclareMathOperator{\tr}{tr}

\theoremstyle{plain}
\newtheorem{theorem}{Theorem}[section]
\newaliascnt{lemma}{theorem}
\newtheorem{lemma}[lemma]{Lemma}
\aliascntresetthe{lemma}
\newaliascnt{proposition}{theorem}
\newtheorem{proposition}[proposition]{Proposition}
\aliascntresetthe{proposition}
\newaliascnt{corollary}{theorem}

\aliascntresetthe{corollary}
\newaliascnt{conjecture}{theorem}

\aliascntresetthe{conjecture}
\newaliascnt{fact}{theorem}
\newtheorem{fact}[fact]{Fact}
\aliascntresetthe{fact}
\newaliascnt{claim}{theorem}
\newtheorem{claim}[claim]{Claim}
\aliascntresetthe{claim}

\theoremstyle{definition}
\newaliascnt{definition}{theorem}
\newtheorem{definition}[definition]{Definition}
\aliascntresetthe{definition}
\newaliascnt{assumption}{theorem}

\aliascntresetthe{assumption}
\newaliascnt{example}{theorem}

\aliascntresetthe{example}

\theoremstyle{remark}
\newaliascnt{remark}{theorem}

\aliascntresetthe{remark}
\DeclareMathOperator{\range}{range}
\DeclareMathOperator{\Sym}{Sym}

\DeclareMathOperator{\TV}{TV}
\DeclareMathOperator{\poly}{poly}

\newcommand{\op}{\mathrm{op}}
\newcommand{\ii}{\mathrm{i}}
\newcommand{\1}{\mathbf{1}}

\newcommand{\PaperTitle}{Learning Mixtures of Linear Regressions in Polynomial Time}
\newcommand{\AuthorCao}{Yang Cao}
\newcommand{\AuthorQi}{Haoran Qi}
\newcommand{\AuthorWang}{Hanzhi Wang}
\newcommand{\PaperAuthors}{\AuthorCao\thanks{Pennsylvania State University. \texttt{yangcao@psu.edu}.} \and \AuthorQi\thanks{Jilin University.} \and \AuthorWang\thanks{Tsinghua University.}}
\newcommand{\PaperPdfAuthors}{\AuthorCao, \AuthorQi, \AuthorWang}
\newcommand{\PaperDate}{}

\newif\ifPaperPrintReferences
\PaperPrintReferencestrue

\title{\PaperTitle}
\author{\PaperAuthors}
\date{\PaperDate}
\hypersetup{pdftitle={\PaperTitle},pdfauthor={\PaperPdfAuthors}}
\providecommand{\PaperMakeTitle}{\maketitle}
\providecommand{\PaperPrintBibliography}{\ifPaperPrintReferences
    \Needspace{10\baselineskip}
    \phantomsection
    \addcontentsline{toc}{section}{\refname}
    \bibliographystyle{alpha}
    \bibliography{references}
  \fi}
\providecommand{\PaperEndMatter}{}

\begin{document}
\PaperMakeTitle
\begin{abstract}
Given samples from a mixture of $k$ linear regressions, the goal is to learn the joint distribution of covariates and labels in total variation distance.
The covariates are standard Gaussian in $\R^d$, and the Gaussian noise has an unknown common standard deviation $\sigma\geq0$.
We give an algorithm that, with probability at least $9/10$, outputs a sampler with error at most $\epsilon$ using $(dk/\epsilon)^{O(1)}$ samples and real-arithmetic operations.
This removes the dependence on $\sigma$ from the $\poly(d,k)(1/\epsilon)^{O(\sigma^{-2})}$ sample bound of Diakonikolas and Kane~\citevenue[FOCS 2025]{dk25}, resolving their open question. Their bound assumes that $\sigma$ is known and that the slopes have norm at most one.
Fitting examples with small residuals can reduce the distance to a target slope by an arbitrarily large factor. For the remaining scales we estimate high-order moments using a bounded Gaussian weight and compressed linear measurements.
When $\sigma=0$ and every mixing weight is at least a given $\alpha>0$, we recover all distinct slopes exactly with high probability in $\poly(d,k,1/\alpha)$ time, regardless of their separation.

\end{abstract}

\clearpage
\enlargethispage{2\baselineskip}
\tableofcontents

\clearpage
\section{Introduction}
\label{sec:intro}

We study how the noise level affects the cost of learning a regression. Take $Y=\beta^\top X+\sigma Z$ with independent standard Gaussian $X$ and $Z$. Least squares on $n\geq Cd$ examples finds the slope up to an error of $O(\sigma\sqrt{d/n})$, with high constant probability. The error is proportional to $\sigma$, and an error of $\epsilon\sigma$ in the slope changes the joint law by at most $\epsilon$ in total variation (TV) distance. Thus for known noise, $O(d/\epsilon^2)$ examples suffice for TV error $\epsilon$, however small $\sigma$ is. At $\sigma=0$ the fit is exact almost surely. We show that this independence of the noise level survives mixing.

In a \emph{mixture of linear regressions}, an example consists of a design vector $X\in\R^d$ and a label $Y\in\R$, generated by
\begin{align}
Y=\beta_I^\top X+\sigma Z,\qquad X\sim\mathcal N(0,I_d),\qquad Z\sim\mathcal N(0,1),\qquad\Pr[I=i]=w_i\quad(1\leq i\leq k),
\label{eq:model}
\end{align}
where $X$, $Z$ and the index $I$ are independent. We omit components of zero weight and combine components with the same slope. The learner receives independent examples and does not see their indices. The \emph{slopes} $\beta_1,\ldots,\beta_k\in\R^d$, the weights $w_1,\ldots,w_k$ and the common noise level $\sigma\geq0$ are unknown. We write $\mathcal L$ for the joint law of $(X,Y)$. The task is to construct a \emph{sampler}, that is, a randomized procedure that returns independent draws from a fixed law, such that this output law is within total variation distance $\epsilon$ of $\mathcal L$.

Diakonikolas and Kane~\cite{dk25} solve this task at a cost that is polynomial in $d$ and $k$. For slopes of norm at most one and known $0<\sigma\leq1$, their algorithm uses
\begin{align}
\poly(d,k)\cdot\Bigl(\frac1\epsilon\Bigr)^{O(\sigma^{-2})}
\label{eq:dk-bound}
\end{align}
examples and time polynomial in that number \cite[Theorem~1.1]{dk25}. As long as $\sigma$ is bounded below by a constant, this is polynomial in all parameters. For small $\sigma$ the bound grows exponentially in $\sigma^{-2}$, and they left open whether the dependence on $\sigma$ can be removed. Our main result removes it, in a model that counts operations on real numbers.

\begin{theorem}[Learning the joint law]
\label{thm:main}
There is an algorithm that takes $d,k\geq1$, $\epsilon,\delta\in(0,1/2]$ and independent examples from \eqref{eq:model}. For arbitrary slopes, weights and common noise level $\sigma\geq0$, it outputs with probability at least $1-\delta$ a sampler whose law $Q$ satisfies
\begin{align*}
\TV(Q,\mathcal L)\leq\epsilon.
\end{align*}
In every run, the number of examples, the number of operations, the storage and the number of operations per draw of the sampler are at most a polynomial in $d$, $k$, $1/\epsilon$ and $\log(1/\delta)$. This polynomial does not depend on the slopes, the weights or $\sigma$.
\end{theorem}

Here $k$ may be any upper bound on the number of components. We require neither separation nor a weight floor. We do use that the design is standard Gaussian and that all components have the same noise level. The polynomial is large, and we have not tried to optimize it.

At $\sigma=0$, even an arbitrarily small error in a slope matters. The hyperplane $y=\beta_i^\top x$ has probability $w_i$ under $\mathcal L$ and probability zero under any noiseless mixture that omits $\beta_i$. If we are given a lower bound on the weights, we can recover every distinct slope exactly.

\begin{theorem}[Exact recovery without noise]
\label{thm:exact}
Suppose $\sigma=0$ and each distinct slope has total weight at least $\alpha\in(0,1]$. Given $d,k,\alpha$, a failure probability $\delta\in(0,1/2]$ and independent examples, an algorithm recovers exactly the set of distinct slopes with probability at least $1-\delta$. On every run, the sample count, operation count and storage are polynomial in $d,k,1/\alpha,\log(1/\delta)$, independently of the slopes.
\end{theorem}

A slope of weight $w$ goes unseen in $n$ examples with probability $(1-w)^n$. This is why we assume a weight floor for exact recovery. Once we know the slopes, counting exact matches estimates their weights but does not recover them exactly.

Our algorithm maintains at most $k$ candidate slopes. Fix a slope of appreciable weight and consider its distance to the nearest candidate. Halving this distance in every round could take arbitrarily long to reach the noise level. But there are at most $k-1$ distances from the target slope to the others. Near one of these distances, a high-order moment gives the halving step. Between consecutive distances, one least-squares fit on examples with small residuals can cross the whole gap. We try both steps in every round, without knowing where the gaps are. At positive noise levels we use the same moment estimator to learn the conditional density near the final candidates (\cref{sec:overview}).

\subsection{Related work}
\label{sec:related}

\Cref{tab:comparison} lists bounds for learning the joint law. The algorithm of Diakonikolas and Kane in~\cite{dk20} shrinks a common radius around its candidates by a constant factor per round until it reaches the noise level. The noise enters the bound only through a power of $\log(1/\sigma)$, but the cost is quasi-polynomial in $k$. Their later algorithm approximates the density relative to a Gaussian by a polynomial of degree $O(\sigma^{-2}\log(1/\epsilon))$ \cite[Theorem~4.22]{dk25}, at a cost exponential in the degree \cite[Section~4.4]{dk25}. This gives \eqref{eq:dk-bound}.

\begin{table}[!ht]
\centering
\small
\renewcommand{\arraystretch}{1.3}
\setlength{\tabcolsep}{3pt}
\begin{tabular*}{\linewidth}{@{\extracolsep{\fill}}llll@{}}
\toprule
Result & Noise level & Samples $N$ & Running time\\
\midrule
\cite[Theorem~5]{dk20} & known $0<\sigma\leq1$ & $\begin{aligned}[t]
  &\bigl(d^2\poly(k)+k^{O(\log k)}\bigr)\widetilde O(\log(2/\sigma))\\
  &\quad{}+(k/\epsilon)^{O(\log^2 k)}
\end{aligned}$ & $\poly(N)$\\
\addlinespace
\cite[Theorem~1.1]{dk25} & known $0<\sigma\leq1$ & $\poly(d,k)(1/\epsilon)^{O(\sigma^{-2})}$ & $\poly(N,d)$\\
\addlinespace
\cite[Theorem~1.2]{ck26b} & unknown $\sigma>0$ & $(Cdk)^{O(k)}\epsilon^{-2}$ & $(Cdk)^{O(k)}\epsilon^{-2}\log(1/\epsilon)$\\
\midrule
\Cref{thm:main} & unknown $\sigma\geq0$ & $(dk/\epsilon)^{O(1)}$ & $(dk/\epsilon)^{O(1)}$\\
\bottomrule
\end{tabular*}
\caption{Learning the joint law of a mixture of $k$ linear regressions to total variation error $\epsilon$ with constant success probability. The first two rows assume $\norm{\beta_i}\leq1$ for every $i$, and the first also assumes uniform weights. The third row quotes the density estimation bound of \cite{ck26b} in dimension $d+1$, absorbing the change into $C$. Their method also permits sampling. The last row counts operations in the model of \cref{sec:model}.}
\label{tab:comparison}
\end{table}

For $\sigma>0$ each component is a nonsingular Gaussian on $\R^{d+1}$, so polynomially many \emph{samples} suffice \cite[Theorem~1.1]{abh18}. What remains is the computational cost. The estimator of Chen and Kalavasis~\cite[Theorem~1.2 and remark~2]{ck26b}, based on positive semidefinite fitting~\cite[Theorem~1.3]{ckpsd26}, needs no lower bound on the weights or the noise, but $k$ occurs in the exponent. It does not cover the singular case $\sigma=0$.

\paragraph{Recovering the slopes.}
This is a harder task and needs assumptions. Even in dimension one, two mixtures of $O(k)$ regressions can be $\exp(-\Omega(k^{2/3}))$ close in TV although their slope sets are separated by $\Omega(\sigma k^{-2/3})$ \cite[Section~8.11]{dk20}. Known algorithms assume separated slopes \cite{ll18,cls20} or a good initialization at a high signal-to-noise ratio \cite{kc20}.

Without noise, exact recovery is known under conditioning assumptions on the slopes or moments \cite{ycs16,zjd16}. The bounds of Diakonikolas and Kane~\cite[Theorems~6 and~48]{dk20} avoid these but depend on the separation, and for equal weights they are quasi-polynomial in $k$. \Cref{thm:exact} requires only a weight floor.

\paragraph{Techniques.}
We build on the moment recursion of~\cite{dk25}, which raises the order one at a time and keeps only $k$ weighted sums of the entries. Their regression statistic uses powers of the label, and its second-moment bound is exponential in the degree \cite[Lemma~4.23]{dk25}. We replace it by a bounded weight on the label. We store the weighted sums as products of small matrices, known as tensor trains~\cite{ose11}.

Several ideas have been used for related problems. For positive sums of ReLUs, \cite[Section~1.2]{ddwz26} maintains and prunes a short list of candidate directions, and \cite[Section~4]{zhe26} samples a direction one index at a time from compressed moments. For Gaussian location mixtures, \cite{th26} combines a cover with local Hermite expansions. Refitting the examples with small residuals is the update of iterative least trimmed squares \cite[Algorithm~1]{ss19}, which keeps a prescribed fraction of the examples. Here the scales are unknown and unbounded. We take the threshold for the residuals from a fresh example, fit whole groups of slopes at once and prune every candidate at its own radius.

\subsection{Model of computation}
\label{sec:model}

We count additions, subtractions, multiplications, divisions, comparisons and square roots on real numbers, and draws of a standard Gaussian or a uniform variable on $[0,1]$. Storage counts real numbers. We compute integer ceilings by doubling and binary search. We have no primitive for exponentials, logarithms or eigenvectors. All resource bounds hold even on unsuccessful runs.

The sample bound is independent of the noise level. The precision needed to record each sample is not. In $Y=2^B X+2^{-B}Z$, an error of $2^{-p}$ in $X$ changes the prediction by $2^{B-p}$, as large as the noise when $p=2B$. This example gives the right leading term even for mixtures. When we count bits, we take $\epsilon$ and $\delta$ to be powers of two.

\Needspace{6\baselineskip}
\begin{theorem}[Observation precision]
\label{thm:bits}
In the setting of \cref{thm:main}, let $B\geq1$ be a given integer and suppose $\norm{\beta_i}\leq 2^B$ and $2^{-B}\leq\sigma\leq 2^B$.
There is a learner using $N=\poly(d,k,1/\epsilon,\log(1/\delta))$ examples, independent of $B$, with each coordinate rounded down to
\begin{align*}
p=2B+O\bigl(\log(2dk/\epsilon)+\log\log(4/\delta)\bigr)
\end{align*}
binary digits after the point, with an overflow symbol for examples outside a finite box. With probability at least $1-\delta$ it outputs a sampler of grid cells whose law, filled uniformly within each cell, is within TV distance $\epsilon$ of $\mathcal L$. Training, storage and each cell draw cost $\poly(d,k,1/\epsilon,\log(1/\delta),B)$ bits and bit operations, including random bits.

Conversely, let $d=k=1$, $\beta=2^B$ and $\sigma\in\{2^{-B},2^{1-B}\}$. Even with exact labels, if $X$ is rounded down to $p\geq0$ fractional bits, any learner achieving TV error $1/10$ with probability $2/3$ for both noise levels from $N$ examples requires $p\geq2B-\log_2(6N)$.
\end{theorem}

The bound on $p$ is for the measurements. The finer grid for computation uses random bits, not additional observations (Appendix~\ref{sec:bits}).

\section{Technical overview}
\label{sec:overview}

Consider three equally likely slopes with
\begin{align}
\norm{\beta_1-\beta_3}=1,\qquad\norm{\beta_1-\beta_2}=\tau,\qquad 0<\sigma\ll\tau\ll1.
\label{eq:three-slopes}
\end{align}
We cannot merge the first two slopes. For any single replacement, one of the two, say $\beta_i$, is at distance at least $\tau/2$ from it. The event $\abs{Y-\beta_i^\top X}\leq\sigma$ has constant probability, but after the replacement its probability would be only $O(\sigma/\tau)$. So we have to get from scale $1$ down to scale $\tau$. If we halve our distance in every round, this takes $\Theta(\log(1/\tau))$ rounds, and we have no bound on $1/\tau$.

A least-squares fit is faster. Suppose that we have a point $c$ at distance $t$ from $\beta_1$, far above $\tau$ and far below $1$. Seen from $c$, the first two slopes are almost the same, and the third is far away. Take a batch of polynomial size. If the gap between $t$ and $1$ is wide enough, the residuals $\abs{Y-c^\top X}$ of all examples from $\beta_3$ are likely to be much larger than those of the other examples. We keep the examples with small residuals and fit a \emph{single} slope to them. With constant probability the result is within $O(\tau)$ of both $\beta_1$ and $\beta_2$. This one step crosses all scales between $t$ and $\tau$, and we do not need to know $\tau$.

In general we need only find the \emph{heavy} slopes, those of weight at least $\alpha\coloneqq\epsilon/(32k)$. The \emph{light} slopes have total weight at most $\epsilon/32$, but we still see their examples.

\begin{algorithm}[!b]
\caption{\textsf{LearnMLR}$(d,k,\epsilon,\delta)$}
\label{alg:learn}
\begin{algorithmic}
\Require dimension $d$, component bound $k$, TV error $\epsilon$, failure budget $\delta$, and i.i.d.\ pairs $(X,Y)$
\Ensure a sampler with law $Q$ such that $\TV(Q,\mathcal L)\leq\epsilon$ with probability at least $1-\delta$
\end{algorithmic}
\begin{enumerate}
\item \emph{Find centers.} Let $\alpha=\epsilon/(32k)$ and $(\mathcal C,q)=\textsf{CoverSlopes}(\alpha,\delta)$ (\cref{alg:cover}). Let $q_*=\min_{c\in\mathcal C}q_c$.
\item \textbf{If} $q_*=0$, treat the data as noiseless:
\begin{enumerate}
\item Let $\mathcal C_0=\{c\in\mathcal C:q_c=0\}$ and $\pi=\textsf{CountMatches}(\mathcal C_0)$ (\cref{alg:count}).
\item Return the sampler of $(X,C^\top X)$ with independent $X\sim\mathcal N(0,I_d)$ and $C\sim\pi$.
\end{enumerate}
\item \textbf{Otherwise}, treat the data as noisy:
\begin{enumerate}
\item Let $b_0=q_*/(2(H_0+1))$ be the unit for labels and centers. Let $\overline{\mathcal C}$ be the list of the rescaled centers $z/b_0$ with $z\in\mathcal C$, in a fixed order.
\item \textbf{For} each $c\in\overline{\mathcal C}$, let $A_c=\textsf{LearnWindow}(c,b_0)$ (\cref{alg:window}).
\item Return the sampler that calls $\textsf{Draw}(\overline{\mathcal C},(A_c)_c,b_0)$ (\cref{alg:draw}).
\end{enumerate}
\end{enumerate}
\end{algorithm}

The first step, \textsf{CoverSlopes}, returns at most $k$ \emph{centers} $c$ with scores $q_c$ measuring the size of $\abs{Y-c^\top X}$. With high probability they form a \emph{good cover} (\cref{def:good-cover,thm:cover}): each heavy slope is within $H_0\sigma$ of a center for a known polynomial factor $H_0$ (\cref{sec:prune}). Moreover, each score $q_c$ is at least $\alpha/4$ times the smallest standard deviation that $Y-c^\top X$ has in any component, and at most twice its standard deviation in every heavy component.

The smallest score tells us how to sample (\cref{lem:scale}). For a good cover it is zero exactly when there is no noise. The centers of score zero are then true slopes and include every heavy slope. We estimate their weights by counting exact matches, and assign an example without a match to the first of these centers. To generate a new example, we pick a slope with these frequencies and apply it to a fresh Gaussian design.

Otherwise the smallest score gives a unit $b_0$ in which the noise level lies between one and a known polynomial. For each rescaled center $c$ we estimate the conditional density of the rescaled label $Y/b_0$ in a \emph{window}, an interval around the prediction $c^\top X$. The sampler draws a fresh Gaussian $X$ and then uses rejection. It repeatedly proposes a uniform label in a random window and accepts it with a probability proportional to the estimated density. A label in several windows is accepted only through the first of them. The sampler multiplies the accepted label by $b_0$.

\Cref{alg:learn} trains once. If a failed estimate makes an operation undefined, it returns the fixed sampler $(X,0)$. Each call to the resulting sampler uses fresh randomness and no further examples. The numbers $d,k,\epsilon,\delta,\alpha$ and the parameters computed from them stay fixed during a run. All procedures may use them and may draw fresh examples. Every new batch of examples is independent of the past. Every random draw uses fresh randomness and follows the stated law given the choices made so far.

\paragraph{Organization.}
Each subroutine has a subsection with its algorithm, its guarantee and the proof. For \textsf{EstimateMoment}, \textsf{CoverSlopes} and \textsf{Draw}, the section states the guarantee first and proves it at the end, once its subroutines are in place.
\begin{itemize}
\item \Cref{sec:moments} constructs \textsf{EstimateMoment}, an estimator for \emph{moment tensors}. These are weighted sums of tensor powers of rescaled slopes (\cref{def:moments}). Both the cover and the sampler use it.
\item \Cref{sec:cover} constructs \textsf{CoverSlopes} from the three subroutines \textsf{Halve}, \textsf{Jump} and \textsf{Prune}.
\item \Cref{sec:no-noise} treats the case $\sigma=0$. It proves \cref{thm:exact} and constructs \textsf{CountMatches}.
\item \Cref{sec:sampling} treats the case $\sigma>0$ and constructs \textsf{LearnWindow} and \textsf{Draw}.
\item \Cref{sec:main-proof} combines the guarantees into a proof of \cref{thm:main}. Appendix~\ref{sec:bits} proves \cref{thm:bits}.
\end{itemize}
The rest of this overview explains the cover first, then how to estimate and use the moments, and finally how to sample a label.

\subsection{Covering the slopes in few rounds}
\label{sec:ov-rounds}

We improve the list of centers in rounds, starting with the single center $0$. Follow one heavy slope $\beta_i$, and let $t$ be its distance to the nearest center $c$.

Only the slopes near $\beta_i$ will matter. Let the \emph{group} of $\beta_i$ consist of the slopes at distance at most $Pt$ from it, where $P$ is a certain polynomial factor. Its \emph{radius} $r_i(t)$ is the largest distance from $\beta_i$ to a slope in the group, or $\sigma$ if that is larger (\cref{def:group}). As long as $t>H_0\sigma$, a successful round reduces the distance to
\begin{align*}
t'\leq\min\{t/2,\,H_0 r_i(t)\}.
\end{align*}

\begin{figure}[!htb]
\centering
\begin{tikzpicture}[x=.92cm,y=1cm,font=\small,>=Stealth]
  \fill[tolblue!9] (4.4,-.19) rectangle (15.2,.19);
  \draw[->] (.1,0) -- (16,0);
  \foreach \x/\lab in {.65/\sigma,2.5/{r/P},4.4/r,7.1/H_0r,11.6/t,13.35/Pt}
    \draw (\x,.09) -- (\x,-.09) node[below=3pt] {$\lab$};
  \foreach \x in {1.1,1.45,3.95,4.4,15.2,15.5}
    \fill (\x,0) circle[radius=2.05pt];
  \draw[thick,dashed,tolred,->] (11.6,.12) -- (11.6,.85) -- node[above=2pt,text=black] {one filtered fit} (7.1,.85) -- (7.1,.12);
  \foreach \j in {0,...,4}{
    \draw[thick,tolblue,->] ({7.1-\j},.24) to[bend right=42] ({6.1-\j},.24);
  }
  \node[anchor=south] at (4.55,.86) {halvings};
  \node[anchor=south] at (14.4,.34) {next distance};
  \node at (9.8,-.92) {no slope distances in this interval};
  \draw[tolblue] (4.4,-.69) -- (4.4,-.93) -- (6.65,-.93)
                (12.95,-.93) -- (15.2,-.93) -- (15.2,-.69);
\end{tikzpicture}
\caption{Distances from one target slope, on a logarithmic axis (schematic). Dots mark distances to other slopes. Here $r>\sigma$ is the largest distance at most $Pt$, and the current distance $t$ of the target to the nearest center lies far above $H_0r$. In a successful round, one filtered fit reduces it to at most $H_0r$. After a number of halvings it is below $r/P$, and the slope at distance $r$ has left the group, unless the target distance $H_0\sigma$ was reached before. The algorithm does not know the locations of the dots.}
\label{fig:gap}
\end{figure}
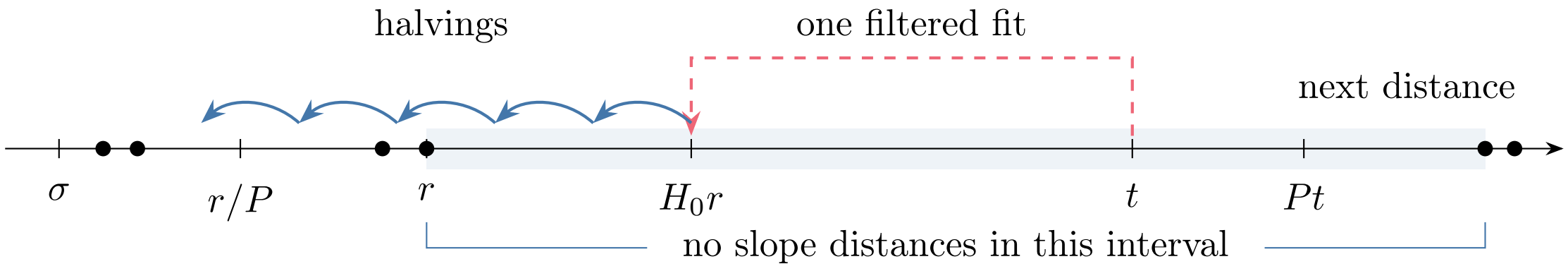

The first bound is a halving. The second is a jump whose length does not matter. \Cref{fig:gap} shows how they work together. Fix the current value $r=r_i(t)$. After one round the distance is at most $H_0r$. If $r=\sigma$, we are done. Otherwise $r$ is the distance from $\beta_i$ to another slope, and we go on halving. After $O(\log(PH_0))$ rounds we are done or $t<r/P$, and then this slope stays out of the group until we are done. We charge these rounds to the distance $r$. There are at most $k-1$ such distances, so $O(k\log(PH_0))$ rounds suffice, however wide the gaps are (\cref{sec:rounds}).

Take \eqref{eq:three-slopes} with scales that are far enough apart. Once $t$ is below $1/P$ we jump to $H_0\tau$, need a few halvings to get below $\tau/P$, and jump to $H_0\sigma$. If $\sigma=0$, this last jump ends exactly at $\beta_1$.

It remains to carry out one round. First we need the order of magnitude of $t$. An example from $\beta_i$ has a Gaussian residual $Y-c^\top X$ with standard deviation $\sqrt{t^2+\sigma^2}$. For $t$ well above $\sigma$, the absolute residual $\hat t$ of a random example therefore lies in $[t,3t]$ with probability at least $\alpha/10$. We call $\hat t$ a \emph{pilot}, and a \emph{good} pilot if it lies in this interval. We cannot recognize a good pilot, so we try many.

\paragraph{The jump (\textsf{Jump}).}
Given a good pilot, draw a batch of $n$ examples, where $n$ is polynomial in $d$ and $1/\alpha$. Keep those with $\abs{Y-c^\top X}\leq20n\hat t$.
\begin{itemize}
\item We are likely to keep \emph{all} examples from $\beta_i$. This is why the threshold has the generous factor $n$.
\item We are likely to keep \emph{no} example from a slope outside the group. The residuals of such a slope are spread over a scale of at least $(P-1)t$, so each of them is below the threshold with probability $O(n/P)$. For the whole batch this gives $O(n^2/P)$, and we take $P$ to be a large multiple of $n^2$.
\end{itemize}

Now fit one slope to the kept examples by least squares. The kept examples are no longer Gaussian, but two simple facts show that the fit is close to $\beta_i$.
\begin{itemize}
\item \emph{The slope $\beta_i$ itself fits well.} All kept examples come from slopes in the group. Even if we had kept all examples from these slopes, the squared errors of $\beta_i$ would add up to only $O(nr_i(t)^2)$.
\item \emph{A distant slope fits badly.} The examples from $\beta_i$ are all there. On them alone, the predictions of a slope at distance $x$ from $\beta_i$ differ from those of $\beta_i$ by $\Omega(\alpha nx^2)$ in total square.
\end{itemize}
The best fit has squared errors no larger than those of $\beta_i$, so its predictions cannot be far from those of $\beta_i$. Hence it is within $O(r_i(t)/\sqrt\alpha)$ of $\beta_i$ (\cref{lem:jump}).

\paragraph{The halving (\textsf{Halve}).}
If another slope is at distance about $t$, then $r_i(t)$ is at least about $t$, and the jump may not help. For this case we compute a second point from a high-order moment, at distance at most $\alpha t/100$ from $\beta_i$. This is the subject of \cref{sec:ov-moments,sec:ov-halving,sec:ov-frames}. We do not know which case we are in, so we try both steps for every positive pilot.

\paragraph{Pruning to $k$ points (\textsf{Prune}).}
All these points and the old centers form a pool. We give each point $z$ a \emph{score} $q_z$, the empirical $\alpha/2$ quantile of $\abs{Y-z^\top X}$ on fresh examples. Then we go through the pool in the order of increasing scores. We keep $z$ unless we have already kept a point within $8q_z/\alpha$ of it. The kept points are the new centers (\cref{sec:prune}).
\begin{itemize}
\item \emph{At most $k$ points are kept.} A Gaussian is rarely much smaller than its standard deviation. A small score therefore means that $z$ is close to \emph{some} slope, at distance at most $4q_z/\alpha$. Two points with the same nearest slope are too close to each other to be both kept.
\item \emph{We lose only a factor $20/\alpha$.} Suppose that $z$ is within $e$ of a heavy slope. Then $q_z\leq2(e+\sigma)$, since the examples from this slope have small residuals. If we remove $z$, there is a kept point within $8q_z/\alpha$ of $z$, and it is within $20(e+\sigma)/\alpha$ of the slope.
\end{itemize}
Because of this loss, the halving needs a point within $\alpha t/100$ of the slope. The factor $H_0$ combines the loss in pruning with the loss in the fit. A heavy slope that has a center within $H_0\sigma$ stays covered in all later rounds. Indeed, the halving still works below $H_0\sigma$, down to a smaller distance $L\sigma$, with the factor $L$ of \cref{sec:ov-halving}. And if a center is at distance at most $L\sigma$, a center within $H_0\sigma$ remains after the loss in pruning.

Each of these steps can fail, but one pilot gives both points with probability $\Omega(\alpha)$. We fix a sufficient number of pilots in advance. With probability at least $1-\delta/2$, every heavy slope that is not yet covered makes progress in every round (\cref{lem:schedule}).

\subsection{One statistic for two tasks}
\label{sec:ov-moments}

We will use one statistic twice, to halve a distance in \cref{sec:ov-halving} and to learn the density of the label in \cref{sec:ov-density}. It measures tensor powers of the slopes, since high powers separate directions. For unit vectors $u$ and $z$, the arrays $u^{\otimes s}$ and $z^{\otimes s}$ of all $s$-fold products of coordinates have inner product $(u^\top z)^s$. For a fixed angle strictly between $0$ and $\pi$ this tends to zero as $s$ grows. A high even power thus determines a direction precisely, up to its sign.

One could look for these powers in powers of the label, but their variance can be enormous. We use a bounded function of the label instead.

Consider a regression $U=b_I^\top G+\sigma Z$ with a standard Gaussian design $G$ in $\R^D$. The two tasks will use different regressions of this form. Give each example the weight
\begin{align*}
K(U)=\frac ra\exp\left(-\frac{U^2}{2a^2}\right).
\end{align*}
The bandwidth $a$ sets the resolution, and $r$ is a scale that we choose. It has nothing to do with the group radius $r_i(t)$. Put
\begin{align*}
S_i^2=\norm{b_i}^2+\sigma^2+a^2,\qquad u_i=\frac{b_i}{S_i}.
\end{align*}
The vectors $u_i$ are shorter than one and have the directions of the slopes. We choose $r$ with $a\leq r\leq\min_iS_i$, so that $r/S_i\leq1$, and keep $r/a$ polynomial. This is possible although the $S_i$ are unknown. In both tasks we add a known offset to the regression, which makes every $\norm{b_i}$ at least $r$.

If $G$ is large in the direction of $b_i$, then $U$ tends to be large and the weight is small. So the weight reveals the direction of $b_i$. To compute this effect, fix a unit vector $z$ and shift the mean of $G$ by $xz$ for a number $x$. The label mean in component $i$ moves by $xb_i^\top z$. We do not need new examples for this, since the shifted design has density $e^{xz^\top G-x^2/2}$ relative to the original one. Integrating the Gaussian weight gives
\begin{align*}
\E\bigl[K(U)e^{xz^\top G-x^2/2}\bigr]
=\sum_i w_i\frac r{S_i}\exp\left(-\frac{x^2(u_i^\top z)^2}{2}\right).
\end{align*}
The coefficient of $x^2$ is $\frac12\E[K(U)((z^\top G)^2-1)]$ on the left and $-\frac12\sum_iw_i\frac r{S_i}(u_i^\top z)^2$ on the right. Hence
\begin{align*}
\E\bigl[K(U)\bigl(1-(z^\top G)^2\bigr)\bigr]=\sum_i w_i\frac r{S_i}(u_i^\top z)^2.
\end{align*}
In the same way we get every even power $s$. Let $h_s(y)$ be the coefficient of $x^s$ in $e^{xy-x^2/2}$ times $\sqrt{s!}$, which is the normalized Hermite polynomial. Then
\begin{align*}
\E\bigl[K(U)h_s(z^\top G)\bigr]=h_s(0)\sum_i w_i\frac r{S_i}(u_i^\top z)^s.
\end{align*}

So far we have looked at one direction. We want the whole tensor
\begin{align*}
M_s=\sum_i w_i\frac r{S_i}u_i^{\otimes s}.
\end{align*}
Many of its entries are equal. At degree two, for example, the tensor $u\otimes u$ of a vector $u=(u_1,u_2)$ contains both $u_1u_2$ and $u_2u_1$. We replace them by the single coordinate $\sqrt2\,u_1u_2$, where the factor preserves the norm. In general an entry of $u^{\otimes s}$ depends only on its \emph{counts} $m=(m_1,\ldots,m_D)$ with $\sum_jm_j=s$, where $m_j$ says how often the index $j$ occurs. The entries with these counts become the single coordinate
\begin{align*}
u^{\otimes s}(m)=\sqrt{\frac{s!}{m_1!\cdots m_D!}}\;u_1^{m_1}\cdots u_D^{m_D}.
\end{align*}

If we use a separate shift $x_j$ for each coordinate of $G$ and compare the coefficients of $\prod_jx_j^{m_j}$, we obtain every coordinate (\cref{lem:kernel}):
\begin{align*}
\E\left[K(U)\prod_j h_{m_j}(G_j)\right]=h_s(0)M_s(m).
\end{align*}

There are too many coordinates to estimate one by one. But we can measure the inner product of $M_s$ with any given symmetric tensor $C$ of norm one, and the number of examples does not depend on the number of coordinates. We call $C$ a \emph{test}. By linearity $\inner C{M_s}$ is the mean of
\begin{align*}
\frac{K(U)}{h_s(0)}\,p_C(G),\qquad p_C(G)=\sum_m C(m)\prod_j h_{m_j}(G_j).
\end{align*}
The products of Hermite polynomials are orthonormal, so $\E p_C(G)^2=1$ (\cref{lem:hermite}). The weight is at most $r/a$, and $h_s(0)^2\geq1/(s+1)$ for even $s$ (\cref{fact:hermite-zero}). So the second moment of the statistic is at most $(s+1)(r/a)^2$, which is polynomial. In the algorithm we replace the exponential in $K$ by a rational function (\cref{sec:one-coordinate}).

\subsection{Recovering a slope from a high-order moment}
\label{sec:ov-halving}

We now compute the second point promised in \cref{sec:ov-rounds}. Let $v=\beta_i-c$ be the unknown displacement of length $t$, and let $\hat t\in[t,3t]$ be a good pilot.

Suppose first that we knew $\theta^{\otimes s}$ for a unit vector $\theta$. For two coordinates and $s=2$, its coordinates are $\theta_1^2$, $\sqrt2\,\theta_1\theta_2$ and $\theta_2^2$. Their squares are the probabilities of the possible counts in two independent draws, where the index $j$ has probability $\theta_j^2$. The same holds for every $s$. Let $P_\theta$ be the law of the counts in $s$ such draws. If we sample from $P_\theta$, the frequencies of the indices tell us the squares $\theta_j^2$. The signs are lost.

To recover them, we use a known offset $\rho$. Each unknown coordinate then becomes a difference of two squares,
\begin{align*}
(\rho+v_j)^2-(\rho-v_j)^2=4\rho v_j.
\end{align*}
We can put all $2d$ numbers $\rho\pm v_j$ into the slope of one regression whose design is still standard Gaussian. Draw an independent copy $X'$ of $X$ and add $\rho\sum_jX'_j$ to the residual:
\begin{align*}
G=\frac{(X+X',-X+X')}{\sqrt2},\qquad
U=Y-c^\top X+\rho\sum_{j=1}^d X'_j.
\end{align*}
With the all-ones vector $\mathbf 1$, the slope of the target becomes
\begin{align*}
b_i=\frac1{\sqrt2}\bigl(\rho\mathbf 1+v,\ \rho\mathbf 1-v\bigr),\qquad \norm{b_i}^2=r^2+\norm v^2,\qquad r=\rho\sqrt d.
\end{align*}
We choose a large offset, $r=L\hat t$ with a large even integer $L$ of polynomial size. Then the length of $b_i$ is almost known.

Let $\theta=b_i/\norm{b_i}$. Record a draw of the index $j\leq d$ as $e_j$ and a draw of $d+j$ as $-e_j$. The average $\bar e$ of the $s$ recorded vectors satisfies
\begin{align*}
\E_{P_\theta}\left[\frac{r\sqrt d}{2}\,\bar e\right]
=\frac{v}{1+\norm v^2/r^2}.
\end{align*}
We return $c+\frac{r\sqrt d}2\bar e$ as an estimate of $\beta_i$.

It remains to choose the degree $s$. There are two competing requirements.
\begin{itemize}
\item \emph{Accuracy.} The bias of the estimate is at most $\hat t/L^2$ by the last display. The average of $s$ draws fluctuates, and after rescaling this contributes at most $r\sqrt{d/s}/2$ in root mean square. For this we want a large $s$.
\item \emph{Visibility.} We can only measure $M_s$, where the target appears as $u_i=b_i/S_i$. This vector is shorter than one, and its power
\begin{align*}
\norm{u_i}^s=\left(1+\frac{\sigma^2+a^2}{\norm{b_i}^2}\right)^{-s/2}
\end{align*}
must not vanish. For this we need $\sigma^2+a^2=O(r^2/s)$.
\end{itemize}
The choice $s=L^4$ and $a=r/(2L^2)$ satisfies both. The fluctuation is at most $\hat t\sqrt d/(2L)$. If $t$ is at least $L\sigma$, then $\sigma\leq r/L^2$, as required. The other slopes in $M_s$ do no harm. For even $s$ all terms of the following sum are nonnegative, and the target alone gives (\cref{lem:overlap})
\begin{align*}
\inner{M_s}{\theta^{\otimes s}}
=\sum_j w_j\frac r{S_j}(u_j^\top\theta)^s\geq e^{-3/4}\alpha.
\end{align*}

So far we have sampled from $P_\theta$. In fact we have only an estimate $\widehat M_s$ of $M_s$, say within $\alpha/32$. We sample counts from the squares of its normalized coordinates. Let $Q$ be this law. It can be far from $P_\theta$, but the two tensors overlap, and this suffices. If two unit vectors have inner product at least $\alpha/4$, then an event of probability at least $1-(\alpha/32)^2$ under the squares of one has probability $\Omega(\alpha^2)$ under the squares of the other.

To verify this, call counts \emph{good} if their estimate is within $\alpha\hat t/320$ of $\beta_i$. If $L$ is a sufficiently large multiple of $\sqrt d/\alpha^2$, the bad counts have probability at most $(\alpha/32)^2$ under $P_\theta$. Split the inner product into good and bad counts and apply Cauchy--Schwarz to each part (\cref{lem:decode}):
\begin{align*}
\frac{\alpha}{4}\leq\frac{\inner{\widehat M_s}{\theta^{\otimes s}}}{\norm{\widehat M_s}}
\leq \sqrt{Q(\mathrm{good})}+\sqrt{P_\theta(\mathrm{bad})}.
\end{align*}
So $O(1/\alpha^2)$ draws from $Q$ are likely to contain a good one, whose estimate is within $3\alpha t/320<\alpha t/100$ of $\beta_i$. We do not know which one it is, and add all estimates to the pool of \cref{sec:ov-rounds}.

\subsection{Computing with high powers}
\label{sec:ov-frames}

It remains to estimate $M_s$, a tensor with far too many coordinates to write down. Let $u$ be a random vector that equals $u_i$ with probability $w_ir/S_i$ and zero otherwise. Then $M_n$ is the mean of $x_n=u^{\otimes n}$ for every $n\geq1$, and $x_n$ has at most $k$ nonzero values. If we knew their span, $k$ tests would determine $M_n$. We do not know it. We find suitable tests one degree at a time, starting with the constant test at degree zero. There are two separate problems. We have to keep the \emph{number} of tests at $k$, and we have to keep the \emph{description} of each test small.

\paragraph{The number of tests.}
Suppose that we have at most $k$ tests of degree $n-1$. Let $\Phi_{n-1}$ be the matrix with these tests as columns. We will keep its operator norm at most one, and call it a \emph{frame}. Combine each test with each of the $D$ coordinates of $u$, that is, take the symmetrized tensor product with each coordinate vector. We obtain a list $A$ of at most $Dk$ tests of degree $n$, whose answers on $x_n$ are the products
\begin{align*}
y=A^\top x_n=(\Phi_{n-1}^\top x_{n-1})\otimes u.
\end{align*}

We now go back to $k$ tests. The vector $y$ has at most $k$ nonzero values, so $B=\E[yy^\top]$ has rank at most $k$. If the columns of $V$ are orthonormal and span its range, then the at most $k$ tests $AV$ preserve the norms of the answers on all values of $x_n$.

We can measure $B$, although we never see $x_n$. Its entries are means of products of two answers. A product of two linear functions of $u^{\otimes n}$ is a linear function of $u^{\otimes2n}$, so each entry is the answer of one test of degree $2n$. This degree is even, as our statistic requires.

With an estimate of $B$ we lose a little at each degree. We cannot find the range of $B$ if some of its nonzero eigenvalues are tiny. But we need only $k$ directions that capture almost the full trace of $B$, and the main directions of the estimate do. All our operations on lists of tests are contractions, so $\norm{\Phi_n^\top x}\leq\norm x$ for every $x$. The \emph{deficit}
\begin{align*}
\E\bigl[\norm{x_n}^2-\norm{\Phi_n^\top x_n}^2\bigr]\geq0
\end{align*}
measures what the tests miss. Going up one degree multiplies the difference inside the expectation by $\norm u^2\leq1$, and the selection adds the part of the trace of $B$ that it discards. So the losses of the degrees are added, not amplified. At an even final degree we measure the answers $\Phi_n^\top M_n$ and multiply them by $\Phi_n$. If a contraction almost preserves the norm of $x_n$ on average, then this almost reproduces its mean. The error in $M_n$ is controlled by the deficit and the errors of the answers (\cref{lem:readout}).

\paragraph{The size of a test.}
A single test still has too many coefficients. We store it as a \emph{train}, a product of small matrices with a scalar result,
\begin{align*}
C(m)=\mathcal G_1(m_1)\,\mathcal G_2(m_2)\cdots\mathcal G_D(m_D).
\end{align*}
The product is zero unless the counts sum to the degree of the test. Combining a test with a coordinate of $u$ changes one factor. A linear combination of tests is again such a product, with larger matrices (\cref{sec:frame-trains}). To evaluate $p_C(G)$, we replace the factor $\mathcal G_j(m_j)$ by $\sum_lh_l(G_j)\,\mathcal G_j(l)$. To sample counts with probabilities proportional to $C(m)^2$, we fix one count after the other and sum over the remaining ones by multiplying matrices (\cref{lem:train-use}).

Linear combinations can make the matrices larger, so we compress them after every degree. We want small matrices and almost the same answers on powers $u^{\otimes n}$. Cut the list of coordinates into two parts. A test becomes a matrix, with rows for the counts in the first part and columns for the counts in the second. Stack the matrices of all tests. The squared norm of the stack is at most $k$, since there are at most $k$ tests of norm at most one. We keep up to $q$ approximate top right singular directions and project the rows onto them. In every discarded unit direction the squared entries of the stack then add up to at most $2k/q$.

The stack has exponentially many rows, and the projection may change many of them. This does no harm, because we need the answers only on powers. Cut a power in the same way. For two coordinates and a cut between them, the row with first count $m_1$ is a multiple of the $(n-m_1)$-th power of $u_2$. In general, a row is determined up to a factor by the \emph{number} of indices that fall into the first part. There are only $n+1$ possible numbers. Rows with the same number remain proportional after projection onto the discarded space. So the discarded part of a power has at most $n+1$ directions at each cut.

In each of these directions the tests lose at most $2k/q$. By Cauchy--Schwarz, the squared changes of all answers add up to at most $2(n+1)k/q$, which is small for a polynomial $q$. We treat the $D-1$ cuts from right to left, each within the space kept at the previous one. This space has a small basis, and the Gram matrix of the stack in this basis is computed by multiplying small matrices. We never write down the stack itself (\cref{sec:sweep}).

\subsection{From the centers to the joint law}
\label{sec:ov-density}

Suppose we have a good cover. If the minimum score is zero, counting exact matches suffices (\cref{sec:no-noise}). We now explain the other branch of \cref{alg:learn}. Divide the labels and centers by $b_0$. The noise now has standard deviation at least one, and every heavy slope in these units is within a known polynomial distance of a center. Write $y=Y/b_0$ and let $c$ be a rescaled center.

We need the conditional density of the residual $y-c^\top X$ on an interval $[-W,W]$ of polynomial length, the \emph{window} of $c$. We cannot tell which slopes contribute to it, so we learn the density of the whole mixture there.

To learn the density at one point $z$, we could give weight to the examples whose residual is close to $z$. But we need all $z$ in the window, and $z$ would be an intercept, which our statistic does not allow. Instead we take $z=Wg$ for an independent standard normal $g$. The intercept becomes one more coordinate of the slopes:
\begin{align*}
G=(X,g),\qquad U=y-c^\top X-Wg.
\end{align*}
We use the weight of \cref{sec:ov-moments} with $r=1$. Its conditional mean given $X$ and $g$ is $\sqrt{2\pi}$ times the density at $Wg$ of the residual with independent noise $\mathcal N(0,a^2)$ added. In the Hermite basis, the coefficients of this function are known multiples of the moments that we can estimate (\cref{lem:kernel}):
\begin{align*}
\E[K(U)\mid X,g]=\sum_{j\geq0} h_{2j}(0)\,p_{M_{2j}}(X,g).
\end{align*}

There are three sources of error.
\begin{itemize}
\item \emph{The added noise.} The label already has noise of standard deviation at least one. Adding a little more changes its conditional density by at most $a$ in $L_1$, over the whole line. All centers estimate the same slightly noisier density, so we pay this once. We take $a$ of order $\epsilon$.
\item \emph{The cutoff.} We keep only the terms up to a polynomial degree. For a very long slope the terms decay slowly. But then the residual is rarely close to $Wg$, and the weight of this slope in the moments has the small factor $1/S_i$. This compensates (\cref{lem:kernel-tail}).
\item \emph{The estimates.} One run of the recursion in \cref{sec:ov-frames} gives the tensors of all positive even degrees up to the cutoff, and $M_0$ is one more average. Their errors are orthogonal as functions of $(X,g)$, so their squares add.
\end{itemize}
This controls the mean square error at $Wg$ for independent $X$ and $g$. The density of $g$ is bounded below on $[-1,1]$. By Cauchy--Schwarz, the integrated error on $[-W,W]$, averaged over $X$, is therefore at most $O(W)$ times the root mean square error (\cref{lem:window}).

It remains to draw a label. For large $W$, the probability that the label lies outside all windows is small, even accounting for the light slopes (\cref{lem:window-mass}). Where windows overlap, all estimates refer to the same density. We assign each label to the first window that contains it.

This gives the sampler in \cref{alg:draw}. Draw $X$ once. Pick a window uniformly and propose $y=c^\top X+z$ with $z$ uniform on $[-W,W]$. Reject $y$ if it belongs to an earlier window. Otherwise accept it with probability $A_c(X,z)$, the estimated density times $\sqrt{2\pi}$, clipped to $[0,1]$. On acceptance, output $(X,b_0y)$ in the original units. If no proposal is accepted within the trial limit, output $(X,0)$. A polynomial number of trials suffices (\cref{lem:capped-rejection}).

\section{Estimating moment tensors}
\label{sec:moments}

This section constructs \textsf{EstimateMoment}. It receives examples of a regression mixture and estimates a weighted sum of tensor powers of the rescaled slopes. The cover uses it at one high degree, and the sampler uses all low degrees together. \Cref{prop:tower} states the guarantee, and the rest of the section proves it.

\Cref{sec:tensor-tools} collects the tools. \Cref{sec:kernel-tests,sec:one-coordinate} show how to estimate one inner product with the tensor, which gives the subroutine \textsf{Measure}. \Cref{sec:frames,sec:select} show which inner products to take. \Cref{sec:frame-trains,sec:sweep} show how to store them in little space. \Cref{sec:recursion} combines the steps into the algorithm.

\subsection{The guarantee}
\label{sec:tower-statement}

Fix integers $D,k\geq1$. In this section, an example is a pair $(G,U)$ of a design vector and a label with
\begin{align*}
G\sim\mathcal N(0,I_D),\qquad U=\inner{b_I}{G}+\sigma Z.
\end{align*}
Here $Z\sim\mathcal N(0,1)$ is independent of $G$, the index $I$ is independent of both, and $I$ takes at most $k$ values, each value $i$ with probability $w_i$. The slopes $b_i\in\R^D$ and the noise level $\sigma\geq0$ are arbitrary. The algorithm knows $D$ and $k$, but not the slopes, the weights or the noise level. Both applications add independent Gaussian coordinates to the design and a linear function of the enlarged design to the label. We choose the transformation before drawing the examples to which we apply it.

Our measurements give more weight to examples whose label is near zero. The weight is a Gaussian kernel in the label with a bandwidth $a$. Its mean can be small simply because $U$ has a large standard deviation. We therefore multiply it by $\kappa=r/a$, where $r\geq a$ is a known lower bound on every $S_i$ below.

\begin{definition}[Moment tensors]
\label{def:moments}
For a bandwidth $a>0$ and a scale $r\geq a$, put
\begin{align*}
S_i^2\coloneqq\norm{b_i}^2+\sigma^2+a^2,\quad\
u_i\coloneqq b_i/S_i,\quad\ \omega_i\coloneqq w_i r/S_i,\quad\
M_j\coloneqq\sum_i\omega_i u_i^{\otimes j}\quad(j\geq0).
\end{align*}
\end{definition}

Thus $S_i$ is the standard deviation of the label in component $i$ after adding independent Gaussian noise of standard deviation $a$. The vector $u_i$ has the direction of the slope $b_i$ and length at most one. If $r\leq\min_iS_i$, then $\sum_i\omega_i\leq1$, and $M_j$ has Euclidean norm at most one. In particular, $M_0=\sum_i\omega_i$ need not equal one. The tensor $M_j$ belongs to the space $\Sym^j(\R^D)$ of symmetric tensors in $(\R^D)^{\otimes j}$. Only the even orders will be needed.

We cannot see $M_j$ itself. We learn it by asking for single numbers.

\begin{definition}[Test]
\label{def:test}
A \emph{test} of order $j$ is a symmetric tensor $C\in\Sym^j(\R^D)$ with $\norm C\leq1$. Its \emph{answer} on a tensor $M\in\Sym^j(\R^D)$ is the inner product $\inner CM$.
\end{definition}

The output of \textsf{EstimateMoment} is a tensor with too many entries to write down. It is stored in a compressed format, a \emph{train}, which we define in \cref{sec:tensor-tools}. There we also define the \emph{count coordinates} of a symmetric tensor, one for each way to distribute the order over the $D$ indices, and the polynomial $p_C$ of a tensor $C$, which turns a design vector into a statistic for the test $C$. For now it matters only that the format is small and that the two operations at the end of the proposition are cheap.

\begin{proposition}[Guarantee for \textsf{EstimateMoment}]
\label{prop:tower}
Let $T$ be a positive even integer, $0<a\leq r\leq\min_i S_i$, and $0<\eta,\gamma\leq1/2$. Run $\textsf{EstimateMoment}(D,k,T,r,a,\eta,\gamma)$ on independent examples $(G,U)$ as above. With probability at least $1-\gamma$, its output $\widehat M_T\in\Sym^T(\R^D)$ satisfies
\begin{align*}
\norm{\widehat M_T-M_T}\leq\eta.
\end{align*}
The output is given by a train of rank at most $\poly(D,k,T,1/\eta)$ whose count coordinates vanish at every $m$ with $\abs{m}\neq T$. The numbers of examples and of operations and the storage are at most $\poly(D,k,T,\kappa,1/\eta,\log(1/\gamma))$ on every run, even if the bound $r\leq\min_i S_i$ fails. Given the output, each of the following takes $\poly(D,k,T,1/\eta)$ operations:
\begin{itemize}
\item to compute $p_{\widehat M_T}(x)$ at a point $x\in\R^D$;
\item if $\widehat M_T\neq0$, to draw a random multi-index that equals $m$ with probability $\widehat M_T(m)^2/\norm{\widehat M_T}^2$, by means of $D$ independent uniform variables.
\end{itemize}
\end{proposition}

The ratio $\kappa$ determines how many examples a scalar test needs. No loop length depends on the absolute scale of the labels. The computation uses only the operations of \cref{sec:model}.

\subsection{Tools: counts, Hermite polynomials and trains}
\label{sec:tensor-tools}

We need three tools: coordinates without repetitions, polynomials that measure these coordinates, and a compressed format.

\paragraph{Counts.}
In formulas for individual entries, $a=(a_1,\ldots,a_D)$ is a multi-index of counts and not the bandwidth. For $a\in\{0,1,2,\dots\}^D$ write $\abs{a}\coloneqq\sum_ia_i$, $a!\coloneqq\prod_ia_i!$ and $v^a\coloneqq\prod_iv_i^{a_i}$.

\begin{definition}[Count coordinates]
\label{def:counts}
A tensor $C\in\Sym^s(\R^D)$ has a common entry $C_{[a]}$ on all index strings with counts $a$. Its \emph{count coordinates} are
\begin{align*}
C(a)\coloneqq\sqrt{\frac{s!}{a!}}\,C_{[a]}\quad(\abs{a}=s),\qquad C(a)\coloneqq0\quad(\abs{a}\neq s).
\end{align*}
\end{definition}

There are $s!/a!$ index strings with the counts $a$, so $\inner{C}{C'}=\sum_aC(a)C'(a)$. The square root thus makes the passage to count coordinates an isometry, and we use the same letter for a symmetric tensor and for its array of count coordinates. A power $v^{\otimes s}$ has the count coordinates $\sqrt{s!/a!}\,v^a$. If $v$ is a unit vector, then their squares are multinomial probabilities, which is how \cref{sec:cover} reads a slope from a tensor.

\paragraph{Hermite polynomials.}
The normalized Hermite polynomials $h_0,h_1,\dots$, and the polynomial $p_C$ on $\R^D$ that belongs to a tensor $C\in\Sym^s(\R^D)$, are defined by
\begin{align}
e^{\lambda y-\lambda^2/2}=\sum_{j\geq0}\frac{\lambda^j}{\sqrt{j!}}\,h_j(y),\qquad
p_C(x)\coloneqq\sum_{\abs{a}=s}C(a)\prod_{i=1}^Dh_{a_i}(x_i).
\label{eq:tensor-polynomial}
\end{align}
The values $h_j(y)$ are computed from $h_0=1$ and $h_1(y)=y$ by the recurrence $\sqrt{j+1}\,h_{j+1}(y)=yh_j(y)-\sqrt j\,h_{j-1}(y)$. We use two standard facts in this normalization.

\begin{fact}[Hermite polynomials of tensors]
\label{lem:hermite}
Let $G\sim\mathcal N(0,I_D)$. For $C\in\Sym^s(\R^D)$ and $C'\in\Sym^{s'}(\R^D)$,
\begin{align}
\E\bigl[p_C(G)p_{C'}(G)\bigr]=\inner{C}{C'}\quad(s=s'),\qquad
\E\bigl[p_C(G)p_{C'}(G)\bigr]=0\quad(s\neq s').
\label{eq:hermite-isometry}
\end{align}
For $v\in\R^D$ and $\lambda\in\mathbb C$, both pointwise and in $L_2(\mathcal N(0,I_D))$,
\begin{align}
e^{\lambda\inner{v}{x}-\lambda^2\norm{v}^2/2}=\sum_{s\geq0}\frac{\lambda^s}{\sqrt{s!}}\,p_{v^{\otimes s}}(x).
\label{eq:hermite-exponential}
\end{align}
\end{fact}

\begin{proof}
First consider one coordinate $G_1\sim\mathcal N(0,1)$ of $G$. Expand both exponentials on the left side of
\begin{align*}
\E\Bigl[e^{\lambda G_1-\lambda^2/2}\,e^{\lambda'G_1-\lambda'^2/2}\Bigr]=e^{\lambda\lambda'}=\sum_{j\geq0}\frac{\lambda^j\lambda'^j}{j!}
\end{align*}
by the definition of the $h_j$, and compare the coefficients of $\lambda^j\lambda'^{j'}$. This is valid under the expectation since the normal law has finite exponential moments of every order. Hence the $h_j$ are orthonormal in $L_2(\mathcal N(0,1))$. The coordinates of $G$ are independent, so the products $\prod_ih_{a_i}(G_i)$, one for every multi-index $a$, are orthonormal as well. By \eqref{eq:tensor-polynomial}, the count coordinates $C(a)$ are the coefficients of $p_C(G)$ in this system, and
\begin{align*}
\E\bigl[p_C(G)p_{C'}(G)\bigr]=\sum_aC(a)\,C'(a).
\end{align*}
For $s=s'$ this is $\inner{C}{C'}$. For $s\neq s'$ it is zero, because $C(a)$ vanishes unless $\abs{a}=s$ and $C'(a)$ vanishes unless $\abs{a}=s'$.

For \eqref{eq:hermite-exponential}, take the series that defines the $h_j$ with $\lambda v_i$ and $x_i$ in place of $\lambda$ and $y$, multiply over the coordinates $i$, and collect the terms of total degree $s$:
\begin{align*}
e^{\lambda\inner{v}{x}-\lambda^2\norm{v}^2/2}
&=\prod_{i=1}^D\sum_{j\geq0}\frac{(\lambda v_i)^j}{\sqrt{j!}}\,h_j(x_i)\\
&=\sum_{s\geq0}\lambda^s\sum_{\abs{a}=s}\frac{v^a}{\sqrt{a!}}\prod_{i=1}^Dh_{a_i}(x_i).
\end{align*}
The count coordinates of $v^{\otimes s}$ are $\sqrt{s!/a!}\,v^a$, so the inner sum is $p_{v^{\otimes s}}(x)/\sqrt{s!}$. This proves the pointwise identity. By \eqref{eq:hermite-isometry} the terms of the series are orthogonal, with squared norms $\abs{\lambda}^{2s}\norm{v}^{2s}/s!$. These are summable, so the series also converges in $L_2$.
\end{proof}

\begin{fact}[Hermite polynomials at zero]
\label{fact:hermite-zero}
The odd polynomials $h_1,h_3,\ldots$ vanish at zero. The numbers $c_m\coloneqq h_{2m}(0)$ satisfy
\begin{align*}
c_m=(-1)^m\frac{\sqrt{(2m)!}}{2^m m!},\qquad
\frac1{2m+1}\leq c_m^2=4^{-m}\binom{2m}{m}\leq\frac1{\sqrt{m+1}}.
\end{align*}
\end{fact}

\begin{proof}
Set $y=0$ in the generating function $e^{\lambda y-\lambda^2/2}$ and compare coefficients. For the lower bound, the $2m+1$ numbers $\binom{2m}j$ sum to $4^m$, and the middle one is the largest. For the upper bound, start at $c_0=1$ and use $c_{m+1}^2/c_m^2=(2m+1)/(2m+2)\leq\sqrt{(m+1)/(m+2)}$.
\end{proof}

\paragraph{Trains.}
We store tensors of high order in the tensor-train format \cite{ose11}.

\begin{definition}[Train]
\label{def:train}
A \emph{train} of rank at most $q$ for $C\in\Sym^s(\R^D)$ consists of matrices $\mathcal G_j(a)$ with at most $q$ rows and columns, for $1\leq j\leq D$ and $0\leq a\leq s$, such that
\begin{align}
C(a)=\mathcal G_1(a_1)\,\mathcal G_2(a_2)\cdots\mathcal G_D(a_D)\qquad\text{for all }a\in\{0,\dots,s\}^D.
\label{eq:train}
\end{align}
The first factor is a row and the last is a column. For fixed $j$, the matrices $\mathcal G_j(0),\dots,\mathcal G_j(s)$ form the $j$th \emph{core}.
\end{definition}

A train consists of at most $D(s+1)q^2$ numbers, whereas the array $C(a)$ has $(s+1)^D$ entries. The format is useful because we can work with $C$ without leaving it.

\begin{fact}[Working with a train]
\label{lem:train-use}
Let $C\in\Sym^s(\R^D)$ be given by a train of rank at most $q$.
\begin{itemize}
\item \textbf{Evaluation.} For every $x\in\R^D$,
\begin{align*}
p_C(x)=\prod_{j=1}^D\Bigl(\sum_{a=0}^sh_a(x_j)\,\mathcal G_j(a)\Bigr),
\end{align*}
where the matrices are multiplied in the order $j=1,\dots,D$. This takes $O(D(s+1)q^2)$ operations once the numbers $h_a(x_j)$ are known.
\item \textbf{Prefix masses.} Put $N_{D+1}\coloneqq1$ and $N_j\coloneqq\sum_{a=0}^s\mathcal G_j(a)N_{j+1}\mathcal G_j(a)^\top$ for $j=D,\dots,1$. For $0\leq j\leq D$ and every prefix $(a_1,\dots,a_j)$, the row vector $y\coloneqq\mathcal G_1(a_1)\cdots\mathcal G_j(a_j)$ satisfies
\begin{align}
\sum_{a_{j+1},\dots,a_D}C(a)^2=yN_{j+1}y^\top.
\label{eq:prefix-mass}
\end{align}
For $j=0$ we have $y=1$, and the sum is $\norm{C}^2=N_1$.
\item \textbf{Sampling.} If $C\neq0$, we can draw a multi-index that equals $a$ with probability $C(a)^2/\norm{C}^2$ from $D$ independent uniform variables with $O(D(s+1)q^3)$ operations.
\end{itemize}
\end{fact}

\begin{proof}
\emph{Evaluation.} Since $C(a)=0$ for $\abs{a}\neq s$, the sum in \eqref{eq:tensor-polynomial} may run over all $a\in\{0,\dots,s\}^D$. Insert \eqref{eq:train}. The $j$th factor of each summand depends only on $a_j$, so the sum is a product.

\emph{Prefix masses.} Write $C(a)=yz$ with the column vector $z\coloneqq\mathcal G_{j+1}(a_{j+1})\cdots\mathcal G_D(a_D)$. Then $C(a)^2=yzz^\top y^\top$, and summing $zz^\top$ over $a_D$, then over $a_{D-1}$, and so on, gives $N_{j+1}$.

\emph{Sampling.} We choose the counts in order, as in the sequential direction sampler of \cite[Section~4]{zhe26}. Suppose that $a_1,\dots,a_{j-1}$ have been chosen, and let $y$ be the row vector of this prefix. By \eqref{eq:prefix-mass}, the next count has to be $a$ with probability
\begin{align*}
\frac{y\,\mathcal G_j(a)\,N_{j+1}\,\mathcal G_j(a)^\top y^\top}{y\,N_j\,y^\top}\qquad(0\leq a\leq s).
\end{align*}
Take a uniform variable in $[0,1)$, replacing the endpoint $1$ by $0$ if necessary, and choose the first count for which the cumulative probability strictly exceeds this variable. The denominator is positive, because it is $\norm{C}^2>0$ at the start and a prefix of mass zero is never chosen. The result always satisfies $\abs{a}=s$, since all other multi-indices have probability zero.
\end{proof}

\subsection{A statistic for one test}
\label{sec:kernel-tests}

We derive the Hermite expansion of the Gaussian kernel (a form of Mehler's formula) in our normalization. It turns one weight on the label into tests of every even degree.

\begin{lemma}[Gaussian kernel expansion]
\label{lem:kernel}
Let $K(U)=\kappa\exp(-U^2/(2a^2))$. In $L_2$ of the standard Gaussian design,
\begin{align}
\E[K(U)\mid G]=\sum_{m\geq0}c_m p_{M_{2m}}(G).
\label{eq:kernel-expansion}
\end{align}
Here the constant term is $M_0$. For each $m\geq0$ and each test $C$ of order $2m$, the statistic
\begin{align}
\frac{K(U)}{c_m}\,p_C(G)
\label{eq:kernel-statistic}
\end{align}
has mean $\inner{C}{M_{2m}}$ and second moment at most $\kappa^2(2m+1)$.
\end{lemma}

\begin{proof}
The shift calculation in \cref{sec:ov-moments} suggests the coefficients. To prove the entire expansion at once, write the kernel as an average of the exponentials in \cref{lem:hermite}.

Fix a component $i$ and put $\tau^2=\sigma^2+a^2$. For every real $x$, the Gaussian integral over the noise is
\begin{align*}
\E_Z\exp\left(-\frac{(x+\sigma Z)^2}{2a^2}\right)=\frac a\tau\exp\left(-\frac{x^2}{2\tau^2}\right).
\end{align*}
With $x=\inner{b_i}G$ and $\kappa=r/a$ this gives
\begin{align*}
\E[K(U)\mid G,I=i]=\frac r\tau\exp\left(-\frac{\inner{b_i}G^2}{2\tau^2}\right).
\end{align*}
Let $H$ be an independent standard normal. Since $1-\norm{u_i}^2=\tau^2/S_i^2$, the Gaussian characteristic function gives, for every real $x$,
\begin{align*}
\E_H\exp\left(\ii Hx+\frac{H^2\norm{u_i}^2}2\right)
=\int_\R\frac{1}{\sqrt{2\pi}}\exp\left(\ii hx-\frac{h^2\tau^2}{2S_i^2}\right)dh
=\frac{S_i}\tau\exp\left(-\frac{x^2S_i^2}{2\tau^2}\right).
\end{align*}
With $x=\inner{u_i}G=\inner{b_i}G/S_i$ we obtain
\begin{align*}
\E[K(U)\mid G,I=i]=\frac r{S_i}\E_H\exp\left(\ii H\inner{u_i}G+\frac{H^2\norm{u_i}^2}{2}\right).
\end{align*}

Now expand the exponential by \cref{lem:hermite} with $\lambda=\ii H$ and $v=u_i$. For fixed $H$, orthogonality bounds the $L_2(G)$ norm of every partial sum by that of the exponential, $e^{H^2\norm{u_i}^2/2}$. Its expectation is $S_i/\tau<\infty$, so we may average the series in $L_2(G)$. Odd terms vanish and
\begin{align*}
\frac{\E[(\ii H)^{2m}]}{\sqrt{(2m)!}}
=(-1)^m\frac{\sqrt{(2m)!}}{2^m m!}=c_m.
\end{align*}
Thus the component contributes $(r/S_i)c_m p_{u_i^{\otimes 2m}}$ at degree $2m$.

Averaging the expansions over $i$ gives \eqref{eq:kernel-expansion} and hence the mean in \eqref{eq:kernel-statistic}. For the second moment use $K(U)\leq\kappa$, $\E p_C(G)^2\leq1$ and \cref{fact:hermite-zero}.
\end{proof}

The randomized Hermite tensor of \cite[Definition~4.1]{dk25} is an unbiased replacement for $p_C(G)$ that is easy to compute, but its second moment is exponential in the degree. It uses an independent Gaussian $G'$. Already in dimension one, the replacement for $h_j(G)$ is $\Re((G+\ii G')^j)/\sqrt{j!}$. Its second moment is $2^{j-1}$ for $j\geq1$, since $G+\ii G'$ has a uniform angle and $\E\abs{G+\ii G'}^{2j}=2^j j!$. Taking $U=0$ and $a=r$ makes $K(U)=1$, so even our bounded kernel would not remove this cost. The regression statistic of \cite[Lemma~4.23]{dk25} also uses a power of the label. We instead evaluate $p_C$ from its train by \cref{lem:train-use} and use the same kernel at all degrees.

\subsection{\textsf{Measure}: estimating the answers of tests}
\label{sec:one-coordinate}

By \cref{lem:kernel}, the answer of a test on $M_{2m}$ is the mean of a statistic with polynomially bounded second moment. To estimate it with our operations, we first replace the kernel by a rational function. We cannot call the exponential function as a primitive. Nor can we afford a loop whose length grows with $\abs U$. For $x\geq0$ and an integer $l\geq2$ we have
\begin{align*}
0\leq(1+x/l)^{-l}-e^{-x}
&=(1+x/l)^{-l}\bigl(1-e^{-(x-l\ln(1+x/l))}\bigr)\\
&\leq(1+x/l)^{-l}\frac{x^2}{2l}\leq\frac2l.
\end{align*}
Here $\ln(1+y)\geq y-y^2/2$ for $y\geq0$, and the quadratic term alone gives $(1+x/l)^l\geq x^2/4$.

For a test $C$ of even order $j$ and tolerance $0<\rho\leq1$, use
\begin{align}
\Psi_C(G,U)\coloneqq\frac{\kappa}{h_j(0)}\left(1+\frac{(U/a)^2}{2\ell_0}\right)^{-\ell_0}p_C(G),\qquad
\ell_0\coloneqq\Bigl\lceil\frac{100\kappa(j+1)}\rho\Bigr\rceil.
\label{eq:kernel-approx}
\end{align}
For the constant term we take $j=0$ and $C=p_C=1$. The integer $\ell_0$ can be found by comparison, and the power by repeated multiplication. Once a train for $C$ is given, the work is polynomial in its size, $j+1$, $\kappa$ and $1/\rho$. \Cref{alg:measure} averages this statistic.

\begin{algorithm}[!htb]
\caption{\textsf{Measure}$(\mathcal T,\rho,\gamma')$}
\label{alg:measure}
\begin{algorithmic}
\Require list $\mathcal T$ of tests of even order $j$, tolerance $\rho$, failure budget $\gamma'$ per test, and fresh pairs $(G,U)$
\Ensure an estimate of the answer $\inner C{M_j}$ for every $C\in\mathcal T$
\end{algorithmic}
\begin{enumerate}
\item Let $b$ be the least odd number with $2^b\geq(2/\gamma')^2$. Draw $b$ blocks of $\lceil128\kappa^2(j+1)/\rho^2\rceil$ fresh pairs $(G,U)$. All tests use the same blocks.
\item \textbf{For} each $C\in\mathcal T$, average the statistic $\Psi_C$ of \eqref{eq:kernel-approx} over each block, take the median of the $b$ averages and clip it to $[-1,1]$.
\item Return the clipped medians.
\end{enumerate}
\end{algorithm}

\begin{lemma}[Guarantee for \textsf{Measure}]
\label{lem:scalar}
Let $0<a\leq r\leq\min_i S_i$, $0<\rho\leq1$ and $0<\gamma'\leq1/2$, and let $\mathcal T$ be fixed before the blocks are drawn. For each $C\in\mathcal T$, the estimate misses $\inner C{M_j}$ by more than $\rho$ with probability at most $\gamma'$.

More precisely, except with probability at most $\gamma'$, the median before clipping has error at most $\rho/2$. On this event the error remains at most $\rho$ if we perturb each statistic by at most $\rho/50$ and round the clipped median within $\rho/8$ in $[-1,1]$.
\end{lemma}

\begin{proof}
By Cauchy--Schwarz, $\E\abs{p_C(G)}\leq1$. The uniform approximation above thus changes the mean in \eqref{eq:kernel-statistic} by at most $2\kappa\sqrt{j+1}/\ell_0\leq\rho/50$. The second moment is still at most $\kappa^2(j+1)$ since the rational factor replacing the exponential lies in $[0,1]$.

By Chebyshev's inequality a block mean misses its own expectation by more than $\rho/4$ with probability at most $1/8$. The probability that at least half the blocks do so is at most $2^b(1/8)^{b/2}=2^{-b/2}\leq\gamma'/2$, by the choice of $b$. Otherwise the median has error at most $\rho/4+\rho/50<\rho/2$. Perturbing every statistic by at most $\rho/50$ changes each block mean, and hence the median, by at most $\rho/50$. The target is in $[-1,1]$ since $\sum_i\omega_i\leq1$, so clipping cannot increase the error.
\end{proof}

We call the numbers returned by \textsf{Measure} \emph{scalar estimates}. The same examples serve all tests of a list, because we take a union bound over them. We need fresh examples only when the next tests depend on earlier answers. The recursion below draws examples only through \textsf{Measure}.

\subsection{Frames: tests of one degree}
\label{sec:frames}

It remains to choose the tests. Fix the parameters of one call of \textsf{EstimateMoment} and use the same $r$ and $a$ at every degree. Recall the vectors $u_i=b_i/S_i$ of \cref{def:moments}. Give $u_i$ probability $\omega_i=w_i r/S_i$, and put the remaining probability at zero. Write $u$ for a draw from this law and set
\begin{align*}
x_0\coloneqq 1,\qquad x_n\coloneqq u^{\otimes n},\qquad M_n=\E[x_n]\qquad(n\geq1).
\end{align*}
Thus $\norm u\leq1$, and each $x_n$ with $n\geq1$ has at most $k$ \emph{nonzero} values. The added mass at zero does not enter any of these moments. We use $x_0$ only to start the recursion, not to estimate $M_0$.

If we knew an orthonormal basis for the span of the possible values of $x_T$, at most $k$ inner products would determine $M_T$. We do not know this span, so we build the tests one degree at a time. To go from degree $n-1$ to degree $n$ we take three steps.
\begin{enumerate}
\item \emph{Lift.} Combine each of the at most $k$ tests of degree $n-1$ with each of the $D$ coordinates of $u$ (\cref{lem:frame-lift}).
\item \emph{Select.} Return to at most $k$ tests of degree $n$. For this we estimate the second moment matrix of the answers and keep its main directions (\cref{lem:select}).
\item \emph{Compress.} The trains that store the tests have grown. Reduce their rank (\cref{lem:sweep}).
\end{enumerate}
One number, the \emph{deficit}, measures what is lost in all three steps.

We write $\norm{\cdot}_{\op}$ for the operator norm. The norm $\norm{\cdot}$ is Euclidean, hence Frobenius for matrices.

\begin{definition}[Frame and deficit]
\label{def:frame}
A \emph{frame} of degree $n$ with $\ell$ columns is a linear map $\Phi\colon\R^\ell\to\Sym^n(\R^D)$ with $\norm{\Phi}_{\op}\leq1$. It replaces $x_n$ by the vector $\Phi^\top x_n$ of inner products with its columns $\Phi^{(1)},\ldots,\Phi^{(\ell)}$. Its \emph{deficit} is the average loss in squared norm,
\begin{align*}
\Delta(\Phi)\coloneqq\E\bigl[\norm{x_n}^2-\norm{\Phi^\top x_n}^2\bigr]\geq0.
\end{align*}
\end{definition}

For orthonormal columns this is the expected squared distance to their span. We allow the columns to be dependent or even zero. The next lemma explains why we never have to orthonormalize them.

\begin{lemma}[Readout]
\label{lem:readout}
Let $\Phi$ be a frame of degree $n\geq1$ with $\ell$ columns. For every $y\in\R^\ell$,
\begin{align*}
\norm{\Phi y-M_n}^2\leq\norm{y-\Phi^\top M_n}^2+\Delta(\Phi).
\end{align*}
\end{lemma}

\begin{proof}
Use $\norm{\Phi y}\leq\norm y$ and complete the square:
\begin{align*}
\norm{\Phi y-M_n}^2
&\leq\norm y^2-2\inner{y}{\Phi^\top M_n}+\norm{M_n}^2\\
&=\norm{y-\Phi^\top M_n}^2+\norm{M_n}^2-\norm{\Phi^\top M_n}^2.
\end{align*}
The quadratic form $x\mapsto\norm x^2-\norm{\Phi^\top x}^2$ is nonnegative and hence convex. Its value at $M_n=\E[x_n]$ is at most $\Delta(\Phi)$.
\end{proof}

To pass from $x_{n-1}$ to $x_n=x_{n-1}\otimes u$ we adjoin one factor to the frame. Write $\Sym$ for the orthogonal projection that averages over permutations of the tensor factors.

\begin{lemma}[Lift]
\label{lem:frame-lift}
Let $n\geq1$ and let $\Phi$ be a frame of degree $n-1$ with $\ell$ columns. Then $\Phi^\uparrow\coloneqq\Sym(\Phi\otimes I_D)$ is a frame of degree $n$ with $D\ell$ columns, and
\begin{align*}
(\Phi^\uparrow)^\top x_n=(\Phi^\top x_{n-1})\otimes u,\qquad
\Delta(\Phi^\uparrow)\leq\Delta(\Phi).
\end{align*}
\end{lemma}

\begin{proof}
Both maps in the composition are contractions. Since $\Sym x_n=x_n$, the adjoint acts as $\Phi^\top\otimes I_D$ on $x_n$, giving the identity. Thus
\begin{align*}
\norm{x_n}^2-\norm{(\Phi^\uparrow)^\top x_n}^2
=\norm u^2\bigl(\norm{x_{n-1}}^2-\norm{\Phi^\top x_{n-1}}^2\bigr).
\end{align*}
The difference in parentheses is nonnegative and $\norm u^2\leq1$. Take expectations.
\end{proof}

The lift does not amplify earlier errors. We can therefore afford an additive loss of order $\eta^2/T$ in the other two steps at each degree.

\subsection{Select: returning to $k$ tests}
\label{sec:select}

After a lift we want to return to at most $k$ columns. Let $A=(A_1,\ldots,A_m)$ be a frame of degree $n\geq1$. For any matrix $V$ with $m$ rows and orthonormal columns, $AV$ is a frame and
\begin{align}
\Delta(AV)-\Delta(A)=\tr B-\tr(V^\top BV),\qquad
B\coloneqq\E\bigl[(A^\top x_n)(A^\top x_n)^\top\bigr].
\label{eq:selection-loss}
\end{align}
The matrix $B$ has rank at most $k$, since $A^\top x_n$ has at most $k$ nonzero values. A choice of $V$ whose columns span the range of $B$ would therefore cost nothing. We can estimate $B$, since each entry is the answer of a single test of even order:
\begin{align*}
B_{ii'}=\E\bigl[\inner{A_i}{x_n}\inner{A_{i'}}{x_n}\bigr]
=\inner{\Sym(A_i\otimes A_{i'})}{M_{2n}}.
\end{align*}
The last equality uses $x_n\otimes x_n=x_{2n}$. We only need to capture nearly the full trace. We need not locate the range of $B$ accurately.

\begin{lemma}[Selecting columns]
\label{lem:select}
Let $A,B$ be as in \eqref{eq:selection-loss} and $\ell\coloneqq\min\{k,m\}$. Suppose $Q$ is orthogonal, $\Lambda$ is diagonal and $\norm{B-Q\Lambda Q^\top}_{\op}\leq\zeta$. If $V$ consists of the $\ell$ columns of $Q$ corresponding to the $\ell$ largest diagonal entries of $\Lambda$, then
\begin{align*}
\Delta(AV)\leq\Delta(A)+2k\zeta.
\end{align*}
\end{lemma}

\begin{proof}
By the Ky Fan maximum principle, among matrices $W$ with $\ell$ orthonormal columns, $V$ maximizes $\tr(W^\top Q\Lambda Q^\top W)$. Indeed, the weights on the diagonal entries of $\Lambda$ are the diagonal entries of the projector $Q^\top WW^\top Q$, numbers in $[0,1]$ summing to $\ell$. Replacing $Q\Lambda Q^\top$ by $B$ changes each trace by at most $\ell\zeta$. Compare $V$ with a matrix $W$ whose column space contains the range of $B$:
\begin{align*}
\tr(V^\top BV)\geq\tr(W^\top BW)-2\ell\zeta=\tr B-2\ell\zeta.
\end{align*}
Now apply \eqref{eq:selection-loss}.
\end{proof}

To diagonalize a matrix with our operations we use classical Jacobi rotations with rational parameters, both here and in the compression. In the compression the matrix has blocks, and it will matter that the rotation respects them.

\begin{fact}[Jacobi rotations]
\label{lem:rotation}
Let $H$ be a symmetric $m\times m$ matrix with $\norm H\leq F$, where $F\geq1$, and let $0<\tau<1$. In $\poly(m,F,1/\tau)$ arithmetic operations and comparisons we can compute a rational orthogonal $Q$ such that $Q^\top HQ$ has nonincreasing diagonal and its off-diagonal part has Frobenius norm at most $\tau$. In particular, for its diagonal part $\Lambda$,
\begin{align*}
\norm{H-Q\Lambda Q^\top}_{\op}\leq\tau.
\end{align*}
If $H$ is block diagonal with respect to a partition of the coordinates, each column of $Q$ is supported in a single block. A common denominator of $Q$ is a product of at most $m^2F^2/\tau^2$ integers, each at most $2\lceil32mF/\tau\rceil^2$.
\end{fact}

\begin{proof}
While some off-diagonal entry has magnitude greater than $\tau/m$, rotate its two coordinates to reduce this entry to magnitude at most $\tau/(2m)$. The other off-diagonal entries are rotated in pairs or left unchanged. Each step thus decreases the squared off-diagonal norm by at least $2(\tau/m)^2-2(\tau/(2m))^2\geq(\tau/m)^2$, so there are at most $m^2F^2/\tau^2$ steps. When we stop, all off-diagonal entries are at most $\tau/m$ in magnitude, and the off-diagonal part has norm at most $\tau$. Each pivot is within a block. At the end we permute the columns to sort the diagonal.

Rounding the entries of a rotation could destroy orthogonality. Instead we discretize its parameter. Use
\begin{align*}
Q(z)=\frac1{1+z^2}\begin{pmatrix}1-z^2&-2z\\2z&1-z^2\end{pmatrix},\qquad
z=\frac lP,\quad 0\leq l\leq P=\lceil32mF/\tau\rceil.
\end{align*}
At $z=0$ and $z=1$ the pivot has opposite signs, since $Q(1)$ is a quarter turn. Each column has derivative of norm $2/(1+z^2)$, so the pivot has derivative of magnitude at most $4F$. Bisection on the grid finds a zero or two adjacent points bracketing one. Either endpoint then leaves magnitude at most $4F/P\leq\tau/(2m)$. The denominator of the rotation is $P^2+l^2\leq2P^2$.
\end{proof}

\subsection{Frames as tensor trains}
\label{sec:frame-trains}

We store a frame in the tensor-train format and implement the lift, the selection and the tests on trains. The $\ell$ columns of a frame $E$ share a train. Only its first core depends on the column:
\begin{align}
E_c(a)=\mathcal G_1(c,a_1)\,\mathcal G_2(a_2)\cdots\mathcal G_D(a_D)
\qquad(c\leq\ell,\ a\in\{0,\ldots,n\}^D).
\label{eq:frame-train}
\end{align}

All columns share the cores after the first. Hence multiplication by a matrix $V$ on the right of $E$ changes only the first core: replace $\mathcal G_1(c',t)$ by $\sum_c V_{cc'}\mathcal G_1(c,t)$. For the lift and the tests we use the same product rule.

\begin{fact}[Products in count coordinates]
\label{lem:products}
Let $C\in\Sym^l(\R^D)$ and $C'\in\Sym^{l'}(\R^D)$. For $\abs{a}=l+l'$,
\begin{align}
\Sym(C\otimes C')(a)=\sqrt{\frac{l!\,l'!}{(l+l')!}}\sum_{v+w=a}\Bigl(\prod_{j=1}^D\sqrt{\frac{a_j!}{v_j!\,w_j!}}\Bigr)C(v)\,C'(w).
\label{eq:product-rule}
\end{align}
If the two trains have cores $\mathcal G_j,\mathcal G'_j$ and ranks at most $q_1,q_2$, the product has rank at most $q_1q_2$. Its cores are
\begin{align}
\sum_{v+w=t}\sqrt{\frac{t!}{v!\,w!}}\;\mathcal G_j(v)\otimes\mathcal G'_j(w)\qquad(0\leq t\leq l+l'),
\label{eq:product-cores}
\end{align}
where $v,w$ are now single counts in $[0,l]$ and $[0,l']$, and the first core is multiplied by $\sqrt{l!\,l'!/(l+l')!}$.
\end{fact}

\begin{proof}
In count coordinates, $\inner{C}{z^{\otimes l}}=\sum_{\abs v=l}C(v)\sqrt{l!/v!}\,z^v$. The homogeneous polynomial of $\Sym(C\otimes C')$ is the product of the two homogeneous polynomials, since $z^{\otimes(l+l')}$ is symmetric. Comparing coefficients of $z^a$ gives \eqref{eq:product-rule}. The weights and the summation over splittings factor across coordinates. Substituting the trains and using $(A\otimes B)(A'\otimes B')=AA'\otimes BB'$ gives \eqref{eq:product-cores}. The result vanishes off degree $l+l'$ because the inputs vanish off their respective degrees.
\end{proof}

For the lift, take $C=\Phi^{(c)}$ of degree $n-1$ and $C'=e_i$, the $i$th coordinate vector. Then
\begin{align*}
\Sym(\Phi^{(c)}\otimes e_i)(a)=\sqrt{\frac{a_i}n}\;\Phi^{(c)}(a-e_i),
\end{align*}
with value zero if $a_i=0$. For fixed $i$ we replace the $i$th core at count $t$ by $\sqrt{t/n}\,\mathcal G_i(t-1)$, taking the slice at $-1$ to be zero. Extend the other cores by zero at count $n$. Thus each column of $\Phi^\uparrow$ has the same rank bound as $\Phi$, and two such columns give a test of at most the square of that rank by \cref{lem:products}.

To form $E=AV$, group the columns by $i$ and apply the corresponding rows of $V$ to each group. The result is the sum of $D$ trains. We concatenate their first cores horizontally and their last cores vertically, with block diagonal cores in between, so the ranks add. For $D=1$ there is just one core. This gives the bound $Dq$ before compression, starting from rank at most $q$.

\subsection{Compress: keeping the trains small}
\label{sec:sweep}

Few columns do not imply a small train. Even a single column can need an exponential rank. To see this, take $D=2n$ and consider $n$ lifts without compression. At lift $i$ take the unit combination $(e_i+e_{n+i})/\sqrt2$ of the $D$ columns. The resulting tensor $C$ satisfies
\begin{align*}
\inner{C}{z^{\otimes n}}=2^{-n/2}\prod_{i=1}^n(z_i+z_{n+i}).
\end{align*}
Arrange $C(a)$ as a matrix with rows indexed by the first $n$ counts and columns by the last $n$. On binary counts it pairs each subset with its complement, with the same nonzero coefficient. This submatrix has rank $2^n$, whereas \eqref{eq:frame-train} factors the matrix through the train index at the middle cut. These are arbitrary unit combinations, not necessarily the ones selected from accurate estimates. We control the train rank separately by compressing after each selection.

For the deficit, the compression need only preserve the inner products with powers. Indeed, for frames $E,E'$ of the same dimensions and $\norm x\leq1$, factoring the difference of squares gives
\begin{align}
\Bigl\lvert\norm{E^\top x}^2-\norm{{E'}^\top x}^2\Bigr\rvert
\leq 2\norm{(E-E')^\top x}.
\label{eq:mass-change}
\end{align}
We do not need the individual columns of $E'$ to approximate those of $E$ in norm. This makes compression possible. The following proposition uses only the train of $E$, not the examples or the unknown law of $u$.

\begin{proposition}[Guarantee for the compression]
\label{lem:sweep}
Let $E$ be a frame of degree $n\geq1$ with at most $k$ columns, given by a train of rank at most $q_{\mathrm{in}}$, and let $q\geq k$ be an integer. We can compute a train of rank at most $q$ for a frame $PE$ of the same degree, where $P$ is an orthogonal projector and for every $v\in\R^D$ with $\norm v\leq1$,
\begin{align}
\norm{E^\top(I-P)v^{\otimes n}}\leq\sqrt{\frac{2k(n+1)(D-1)}q}.
\label{eq:sweep-error}
\end{align}
The cost is polynomial in $D,n,k,q_{\mathrm{in}},q$.
\end{proposition}

We prove \cref{lem:sweep} by a right-to-left version of tensor-train rounding \cite{ose11}. At each cut we choose a basis for the suffixes, shared by all columns of $E$. We keep at most $q$ directions in this basis. We bound the energy in one discarded direction. A power needs at most $n+1$ such directions at each cut, and its discarded parts are orthogonal across cuts.

\begin{proof}[Proof of \cref{lem:sweep}]
For $D=1$ there are no cuts. Take $P=I$ and keep the original core. Suppose $D\geq2$. First we construct the projector $P$.

\emph{The suffix spaces.} The cut before coordinate $j$ splits $a$ into a prefix $p=(a_1,\ldots,a_{j-1})$ and a suffix $s=(a_j,\ldots,a_D)$. For each column $c$ and prefix $p$, write $E_c[p]$ for the column vector with entries $E_c(p,s)$ over all suffixes $s$.

From right to left we construct matrices $S_{D+1},S_D,\ldots,S_2$ with orthonormal columns. The rows of $S_j$ are indexed by the suffixes $s$ from coordinate $j$ on, and its $q_j\leq q$ columns span the space that we retain at the cut. Start with $S_{D+1}=[1]$, the basis for the empty suffix. For $j=D,D-1,\ldots,2$, extend $S_{j+1}$ by the count $a_j$. This gives a basis $\bar S_{j+1}$ with $(n+1)q_{j+1}$ columns, one for each value of the count and each column of $S_{j+1}$. The suffix vector $E_c[p]$ need not lie in the enlarged space. Its orthogonal projection onto that space has coordinates $b_{c,p}$ in the enlarged basis. We choose one subspace for all rows of all columns, so we sum their outer products:
\begin{align*}
\bar S_{j+1}&\coloneqq I_{n+1}\otimes S_{j+1},&
b_{c,p}&\coloneqq\bar S_{j+1}^\top E_c[p],&
H_j&\coloneqq\sum_{c,p} b_{c,p}b_{c,p}^\top.
\end{align*}
Since $H_j$ is positive semidefinite,
\begin{align*}
\norm{H_j}\leq\tr H_j=\sum_{c,p}\norm{b_{c,p}}^2\leq\sum_{c,p}\norm{E_c[p]}^2=\norm E^2\leq k.
\end{align*}
Apply \cref{lem:rotation} to $H_j$ with
\begin{align}
F=k+1,\qquad\tau_{\mathrm{cut}}\coloneqq\frac{k}{2q}.
\label{eq:cut-tolerance}
\end{align}
Take the first $q$ columns of the rotation, or all if fewer, as $Q_j$. Thus $Q_j$ is a matrix of size $(n+1)q_{j+1}\times q_j$. The new suffix basis is $S_j\coloneqq\bar S_{j+1}Q_j$. After the last cut we leave the first count untouched and project the remaining counts onto $S_2$:
\begin{align*}
P\coloneqq I_{n+1}\otimes S_2S_2^\top.
\end{align*}

Three claims about this construction give the error bound. The first says that all these spaces respect the degree. The second bounds what we lose in one discarded direction. The third says that a power needs only one direction per cut and degree.

\begin{claim}[Total degree]
\label{clm:degree}
Every column of $S_j$ is supported on suffixes of a single total degree. Moreover, $PE$ is a frame of degree $n$.
\end{claim}

\begin{proof}
The first assertion holds for the empty suffix. If it holds for $S_{j+1}$, it holds for $\bar S_{j+1}$, with the count $a_j$ added to the degree. Each $E_c[p]$ is supported on degree $n-\abs p$, so $b_{c,p}$ is supported in the corresponding block. Thus $H_j$ is block diagonal by degree, and \cref{lem:rotation} keeps each column of $Q_j$ in one block, even in a tie. This proves the assertion for $S_j$.

In particular, $S_2S_2^\top$ preserves degree $n-a_1$ at each fixed first count. Hence $P$ maps arrays supported on total degree $n$ to such arrays, and $PE$ is again a contraction into $\Sym^n(\R^D)$.
\end{proof}

At cut $j$ we discard the part of $\range\bar S_{j+1}$ orthogonal to $\range S_j$. We call it the \emph{discarded space} of the cut. Its projector is $\bar S_{j+1}\bar S_{j+1}^\top-S_jS_j^\top$, the difference of the two nested projections.

\begin{claim}[Discarded directions]
\label{clm:discarded}
Every unit vector $z$ in the discarded space of cut $j$ satisfies
\begin{align*}
\sum_{c,p}\inner{E_c[p]}z^2\leq\frac{2k}q.
\end{align*}
\end{claim}

\begin{proof}
Write $z=\bar S_{j+1}w$ with a unit vector $w$ orthogonal to the columns of $Q_j$. By construction,
\begin{align*}
\sum_{c,p}\inner{E_c[p]}z^2=w^\top H_jw
\leq\frac{k}{q+1}+\frac{k}{2q}\leq\frac{2k}{q}.
\end{align*}
Indeed, in the rotated basis the diagonal entries are nonnegative, sorted and sum to at most $k$. The first discarded entry is therefore at most $k/(q+1)$. The second term bounds the off-diagonal part by \eqref{eq:cut-tolerance}.
\end{proof}

Next we split the discarded part of a power. Let $\Pi_j$ act on each suffix row by projection onto $\range S_j$, leaving the prefix alone. The ranges are nested since $S_j=(I_{n+1}\otimes S_{j+1})Q_j$, with $\Pi_2=P$ and $\Pi_{D+1}=I$. Thus the differences $\Pi_{j+1}-\Pi_j$ are mutually orthogonal projections. For $x=v^{\otimes n}$ let $d_j=(\Pi_{j+1}-\Pi_j)x$. Then
\begin{align*}
(I-P)x=\sum_{j=2}^D d_j,\qquad
\sum_{j=2}^D\norm{d_j}^2=\norm{(I-P)x}^2\leq1.
\end{align*}

\begin{claim}[One direction per degree]
\label{clm:power-rows}
For every cut $j$ and degree $t$ there is a vector $z_{j,t}$, either zero or a unit vector in the discarded space of the cut, such that all rows of $d_j$ have the form $d_j[p]=\lambda_{j,p}z_{j,\abs p}$. The numbers $\lambda_{j,p}$ can be chosen with $\sum_{j,p}\lambda_{j,p}^2\leq1$.
\end{claim}

\begin{proof}
At cut $j$, the prefix $p$ enters the row of $x$ only through a scalar and its degree $t=\abs p$:
\begin{align*}
x[p](s)=\frac{v_{<j}^{p}}{\sqrt{p!}}\;\1[\abs s=n-t]\sqrt{\frac{n!}{s!}}\,v_{\geq j}^{s}.
\end{align*}
The same suffix projection acts on every row. Hence even after projection the nonzero rows of $d_j$ at each degree $t$ are proportional. Let $z_{j,t}$ be their common unit direction, or zero if all these rows vanish, and put $\lambda_{j,p}=0$ for zero rows. Then $\sum_{j,p}\lambda_{j,p}^2=\sum_j\norm{d_j}^2\leq1$.
\end{proof}

\emph{The error bound.} We combine the claims. Apply Cauchy--Schwarz once over all cuts and prefixes, then use \cref{clm:discarded} for each of the at most $(D-1)(n+1)$ directions of \cref{clm:power-rows}:
\begin{align*}
\norm{E^\top(I-P)x}^2
&=\sum_c\Bigl(\sum_{j,p} \lambda_{j,p}\inner{E_c[p]}{z_{j,\abs p}}\Bigr)^2\\
&\leq\sum_{j,t}\sum_c\sum_{p:\,\abs p=t}\inner{E_c[p]}{z_{j,t}}^2
\leq (D-1)(n+1)\frac{2k}{q}.
\end{align*}

\emph{Working on the train.} The matrices $S_j$ have exponentially many rows, so we never form them. The output needs only the rotations $Q_j$, and these come from small matrices.

Consider first $D=2$, where there is just one cut. The second core consists of columns $\mathcal G_2(t)$. Put them side by side into $\Psi=[\mathcal G_2(0)\ \cdots\ \mathcal G_2(n)]$. The row of $E$ at column $c$ and first count $a_1$ is then $\mathcal G_1(c,a_1)\Psi$. Hence
\begin{align*}
H_2=\Psi^\top L\,\Psi,\qquad L=\sum_{c,t}\mathcal G_1(c,t)^\top\mathcal G_1(c,t).
\end{align*}
Diagonalizing this matrix of order $n+1$ gives $Q_2$. The projection of the row onto the columns of $Q_2$ has coordinates $\mathcal G_1(c,a_1)\Psi Q_2$. So the projected entry is $\bigl(\mathcal G_1(c,a_1)\Psi Q_2\bigr)Q_2(a_2)^\top$, where $Q_2(a_2)$ is the row of $Q_2$ at $a_2$. This is a train of rank at most $q$, with $Q_2^\top$ as its second core.

For general $D$ we do the same at every cut. The cores to the left enter through their Gram matrix. The cores to the right enter after they have been multiplied with the basis that we already chose. Let $\mathcal G_1,\ldots,\mathcal G_D$ be the cores of $E$, where only the first depends on the column $c$, and put
\begin{align*}
L_1&\coloneqq\sum_{c,t}\mathcal G_1(c,t)^\top\mathcal G_1(c,t),&
L_i&\coloneqq\sum_{t=0}^n\mathcal G_i(t)^\top L_{i-1}\mathcal G_i(t)\quad(2\leq i<D),\\
\Xi_{D+1}&\coloneqq1,&
\Xi_j&\coloneqq\sum_{s=(a_j,\ldots,a_D)}\mathcal G_j(a_j)\cdots\mathcal G_D(a_D)\,S_j[s],
\end{align*}
where $S_j[s]$ is the row of $S_j$ at the suffix $s$. Write $Q_j(t)$ for the block of rows of $Q_j$ that belongs to the count $t$.

\begin{claim}[Computing with small matrices]
\label{clm:small-matrices}
For $2\leq j\leq D$ let $\Psi_j$ be the matrix with the blocks $\mathcal G_j(0)\Xi_{j+1},\ldots,\mathcal G_j(n)\Xi_{j+1}$ side by side. Then
\begin{align*}
H_j=\Psi_j^\top L_{j-1}\Psi_j,\qquad \Xi_j=\Psi_jQ_j,
\end{align*}
and the entries of the projected frame are
\begin{align*}
(PE)_c(a)=\bigl(\mathcal G_1(c,a_1)\Xi_2\bigr)\,Q_2(a_2)^\top\cdots Q_D(a_D)^\top.
\end{align*}
\end{claim}

\begin{proof}
Since $S_j=(I_{n+1}\otimes S_{j+1})Q_j$, its rows satisfy $S_j[t,s]=S_{j+1}[s]\,Q_j(t)$ for the first count $t$ and the remaining suffix $s$. Inserting this into the definition of $\Xi_j$ gives $\Xi_j=\sum_t\mathcal G_j(t)\Xi_{j+1}Q_j(t)=\Psi_jQ_j$.

Let $f_{c,p}\coloneqq\mathcal G_1(c,a_1)\cdots\mathcal G_{j-1}(a_{j-1})$ be the row vector of the prefix $p$. The coordinates of the orthogonal projection of $E_c[p]$ in the basis $\bar S_{j+1}$ are $b_{c,p}^\top=f_{c,p}\Psi_j$. Summing over one count at a time gives $\sum_{c,p}f_{c,p}^\top f_{c,p}=L_{j-1}$, and the formula for $H_j$ follows.

Finally, the projection of $E_c[a_1]$ onto $\range S_2$ has the coordinates $\mathcal G_1(c,a_1)\Xi_2$. Multiply them by the transpose of the row $S_2[a_2,\ldots,a_D]=Q_D(a_D)\cdots Q_2(a_2)$. The transposition reverses the order of the factors.
\end{proof}

We compute the $L_i$ from left to right and then, for $j=D,\ldots,2$, the matrices $\Psi_j$, $H_j$, $Q_j$ and $\Xi_j$ in this order. All of them have at most $\max\{q_{\mathrm{in}},(n+1)q\}$ rows and columns, so the number of prefixes and suffixes does not matter. Each $Q_j$ has at most $q$ columns, which gives the promised rank. All operations, including the rotations with tolerance $k/(2q)$, have the stated polynomial cost.
\end{proof}

\subsection{\textsf{EstimateMoment}: the algorithm and its analysis}
\label{sec:recursion}

\textsf{EstimateMoment} repeats lift, select and compress for every degree up to $T$ and then reads out the moment. We fix its parameters $\theta$, $\xi$, $q$ and $\gamma'$ below.

\begin{algorithm}[H]
\caption{\textsf{EstimateMoment}$(D,k,T,r,a,\eta,\gamma)$}
\label{alg:moment}
\begin{algorithmic}
\Require dimension $D$, component bound $k$, even degree $T$, scale $r\leq\min_iS_i$, bandwidth $a\leq r$, error $\eta$, failure budget $\gamma$, and fresh pairs $(G,U)$
\Ensure a train for a tensor $\widehat M_T$ that satisfies $\norm{\widehat M_T-M_T}\leq\eta$ with probability at least $1-\gamma$
\end{algorithmic}
\begin{enumerate}
\item Start with the frame $\Phi_0=[1]$ of degree zero.
\item \label{step:recursion} \textbf{For} $n=1,\ldots,T$, compute $\Phi_n$ from $\Phi_{n-1}$:
\begin{enumerate}
\item \emph{Lift.} Let $A=\Phi_{n-1}^\uparrow$, with columns $A_1,\ldots,A_m$.
\item \emph{Measure.} Run $\textsf{Measure}(\{\Sym(A_i\otimes A_{i'}):i\leq i'\},\xi/m,\gamma')$. Let $\widehat B$ be the symmetric matrix with these estimates as entries.
\item \emph{Select.} Compute the rotation $Q$ of \cref{lem:rotation} for $\widehat B$, with $F=m+1$ and $\tau=\xi$. It orders the approximate eigenvalues from largest to smallest. Let $V$ consist of the first $\min\{k,m\}$ columns of $Q$, and put $E=AV$.
\item \emph{Compress.} Let $\Phi_n=PE$ be the compression of $E$ to rank $q$ from \cref{lem:sweep}.
\end{enumerate}
\item \emph{Read out.} Let $\widehat y$ be the vector of estimates from $\textsf{Measure}(\{\text{columns of }\Phi_T\},\eta/(2k),\gamma')$. Return the train of $\widehat M_T\coloneqq\Phi_T\widehat y$.
\end{enumerate}
\end{algorithm}

We call step~\ref{step:recursion} the \emph{moment recursion}.

\paragraph{Parameters.}
We allow the deficit to grow by $O(\theta)$ at each degree. The tolerance $\xi$ for the matrix $B$ and the rank bound $q$ are chosen accordingly:
\begin{align*}
\theta\coloneqq\frac{\eta^2}{64T},\qquad
\xi\coloneqq\frac{\theta}{4k},\qquad
q\coloneqq\Bigl\lceil\frac{4D(T+1)k}{\theta^2}\Bigr\rceil.
\end{align*}
Then the right side of \eqref{eq:sweep-error} is at most $\theta$, and so is the selection loss $4k\xi$ when the scalar estimates meet their tolerances. Also $\xi<1$ and $q\geq k$. Each degree needs at most $(Dk)^2$ tests, one for each entry of $B$, and the readout needs at most $k$. We split the failure probability $\gamma$ equally among them:
\begin{align*}
N_{\mathrm{test}}\coloneqq T(Dk)^2+k,\qquad\gamma'\coloneqq\frac{\gamma}{N_{\mathrm{test}}}.
\end{align*}

The tests have even order ($2n$ or $T$) and norm at most one, since the frames are contractions and $\norm{\Sym(A_i\otimes A_{i'})}\leq\norm{A_i}\,\norm{A_{i'}}$. The tests that we measure together are fixed by the lift $A$ or the frame $\Phi_T$ before their examples are drawn.

\begin{lemma}[Accuracy of \textsf{EstimateMoment}]
\label{lem:frame-accuracy}
Suppose every scalar estimate in \textsf{EstimateMoment} meets its prescribed tolerance. Then
\begin{align*}
\Delta(\Phi_n)\leq\Delta(\Phi_{n-1})+5\theta\qquad(1\leq n\leq T),\qquad
\norm{\widehat M_T-M_T}\leq\eta.
\end{align*}
The bounds also hold if the lift is replaced by any frame $A$ with $\norm{A-\Phi_{n-1}^\uparrow}_{\op}\leq\theta$ and all rotations satisfy the conclusions of \cref{lem:rotation}.
\end{lemma}

\begin{proof}
\emph{Lift.} The exact lift does not increase the deficit by \cref{lem:frame-lift}. The perturbation allowed for Appendix~\ref{sec:bits} adds at most $2\theta$ by \eqref{eq:mass-change}.

\emph{Selection.} Each entry of $\widehat B$ has error at most $\xi/m$, so $\norm{\widehat B-B}\leq\xi$. Clipping gives $\norm{\widehat B}\leq m$. The rotation adds an error of at most $\xi$ by \cref{lem:rotation}, so $\norm{B-Q\Lambda Q^\top}_{\op}\leq2\xi$. Applying \cref{lem:select} with $\zeta=2\xi$ gives
\begin{align*}
\Delta(E)\leq\Delta(A)+4k\xi=\Delta(A)+\theta.
\end{align*}
\emph{Compression.} With our choice of $q$, \cref{lem:sweep} gives $\norm{E^\top(I-P)x_n}\leq\theta$ for every value of $x_n=u^{\otimes n}$. By \eqref{eq:mass-change},
\begin{align*}
\Delta(\Phi_n)\leq\Delta(E)+2\,\E\norm{E^\top(I-P)x_n}\leq\Delta(E)+2\theta.
\end{align*}
\emph{Readout.} The three increases sum to at most $5\theta$ per degree. Since $\Delta(\Phi_0)=0$, we have $\Delta(\Phi_T)\leq5T\theta$. The at most $k$ readout errors are each at most $\eta/(2k)$, so \cref{lem:readout} gives
\begin{align*}
\norm{\widehat M_T-M_T}^2&\leq\frac{\eta^2}{4}+5T\theta<\eta^2.\qedhere
\end{align*}
\end{proof}

\begin{proof}[Proof of \cref{prop:tower}]
\emph{Accuracy.} Condition on the past just before we measure a list of tests. By \cref{lem:scalar}, each of these estimates misses its tolerance with probability at most $\gamma'$. There are at most $N_{\mathrm{test}}$ entries in all stages together, and $\gamma'=\gamma/N_{\mathrm{test}}$. Thus some tolerance is missed with probability at most $\gamma$. Otherwise \cref{lem:frame-accuracy} proves the error bound.

\emph{Examples.} Every test has order at most $2T$ and tolerance
\begin{align*}
\rho\geq\min\Bigl\{\frac\xi{Dk},\frac\eta{2k}\Bigr\}=\frac{\eta^2}{256\,DTk^2}.
\end{align*}
Thus \cref{lem:scalar} and $b=O(\log(DTk/\gamma))$ give the polynomial bounds on the number of examples and the work per test apart from evaluating $p_C$. The integer $b$ is found by doubling, and all ceilings of polynomially bounded parameters can be computed by comparisons.

\emph{Operations.} The frames $\Phi_n$ have train rank at most $q=O(DkT^3/\eta^4)$ by \cref{lem:sweep}. By \cref{sec:frame-trains} the input ranks for compression are at most $Dq$, and all test ranks are at most $q^2$. Hence \cref{lem:train-use} gives polynomial evaluation cost. Each degree uses \cref{lem:rotation} once in selection and at most $D-1$ times in compression, on matrices of order at most $Dk$ and $(T+1)q$, respectively.

\emph{Every run.} The estimates are clipped, and each lift, selection and compression preserves contractivity regardless of accuracy. The norm bounds and hence the resource bounds therefore hold even on unsuccessful runs. They require no bound on the observations or the slopes. The promise $S_i\geq r$ is used for accuracy, not for the cost with the given $\kappa$.

\emph{Output.} The readout combines only the first core of $\Phi_T$ with $\widehat y$. This gives the output rank bound and preserves the support on total degree $T$. Evaluation and, for nonzero output, sampling with $D$ uniform draws now follow from \cref{lem:train-use}.
\end{proof}

The lift and selection follow \cite[Section~3]{dk25}, which tracks distances of individual weighted powers to a subspace of ordered tensors. We need symmetric count coordinates for polynomial evaluation, and our train compression can destroy orthonormality. This is why we track the deficit of a contraction.

The recursion does not use that the examples come from a regression. It needs a law on the unit ball with at most $k$ nonzero support points. It also needs accurate answers to its tests on the even moments up to degree $2T$. Here \textsf{Measure} supplies them.

\section{Covering the heavy slopes}
\label{sec:cover}

The slopes are arbitrary points of $\R^d$ and the noise level is unknown, so the distances between slopes can spread over arbitrarily many orders of magnitude. This section constructs \textsf{CoverSlopes}. It finds at most $k$ points that approximate every slope of non-negligible weight to within a polynomial multiple of $\sigma$, at a cost that does not depend on any of these magnitudes.

\Cref{sec:cover-plan} states the guarantee and the algorithm. Its three subroutines \textsf{Halve}, \textsf{Jump} and \textsf{Prune} follow in \cref{sec:contract,sec:jump,sec:prune}. \Cref{sec:cover-algorithm,sec:rounds} fix the numbers of trials and rounds and prove the guarantee. \Cref{sec:scale} explains what the output says about the noise level.

\subsection{The guarantee and the algorithm}
\label{sec:cover-plan}

Fix $0<\alpha\leq1$. Equal slopes are merged, so the $\beta_j$ are at most $k$ distinct vectors, and $w_j$ is the total weight of $\beta_j$. A slope $\beta_i$ is \emph{heavy} if $w_i\geq\alpha$. An example comes from $\beta_i$ when its hidden index is $i$.

A \emph{center} is a point of $\R^d$ that the algorithm considers as an approximation of a slope. The algorithm judges a center $z$ by the residuals $Y-z^\top X$ of fresh examples. If the example comes from $\beta_j$, then its residual $(\beta_j-z)^\top X+\sigma Z$ is a centered Gaussian variable with standard deviation
\begin{align*}
D_j(z)\coloneqq\bigl(\norm{z-\beta_j}^2+\sigma^2\bigr)^{1/2}.
\end{align*}
When the distance from $z$ to $\beta_j$ is much smaller than $\sigma$, this is almost the value $D_j(\beta_j)=\sigma$ of the slope itself. We therefore measure the radius of a cover in units of $\sigma$.

\Needspace{6\baselineskip}
\begin{definition}[Good cover]
\label{def:good-cover}
Let $H_0=O(\sqrt d/\alpha^3)$ be the explicit number computed from $d$ and $\alpha$ in \cref{sec:prune}. A nonempty set $\mathcal C\subset\R^d$ of at most $k$ centers with a number $q_c\geq0$ for every $c\in\mathcal C$ is a \emph{good cover} if every heavy slope $\beta_i$ satisfies
\begin{align*}
\min_{c\in\mathcal C}\norm{\beta_i-c}\leq H_0\sigma,
\end{align*}
and every $c\in\mathcal C$ satisfies
\begin{align*}
\frac\alpha4\min_jD_j(c)\leq q_c\leq2D_i(c)\qquad\text{for every heavy }\beta_i.
\end{align*}
\end{definition}

The number $q_c$ is the \emph{score} of the center $c$. It measures how large the residuals at $c$ are. The later sections use the output of this section only through \cref{def:good-cover}.

\begin{theorem}[Guarantee for \textsf{CoverSlopes}]
\label{thm:cover}
Let $0<\alpha\leq1$ and $0<\delta\leq1/2$, and suppose that at least one slope is heavy, which is automatic for $\alpha\leq1/k$. Then \textsf{CoverSlopes}$(\alpha,\delta)$ returns a nonempty set of at most $k$ centers with their scores. With probability at least $1-\delta/2$ the output is a good cover. The numbers of examples, operations and stored real numbers are bounded by a polynomial in $d$, $k$, $1/\alpha$ and $\log(1/\delta)$. The bound holds for every outcome of the random choices, and it does not depend on the slopes, their weights or the noise level.
\end{theorem}

The algorithm starts with the origin and improves its centers in rounds. For a current center $c$ it takes fresh absolute residuals $\hat t=\abs{Y-c^\top X}$ as \emph{pilots}. A pilot is \emph{good} for a slope at distance $t$ from $c$ if $t\leq\hat t\leq3t$. Each pilot is used for two \emph{proposals}.
\begin{itemize}
\item $\textsf{Halve}(c,\hat t)$ uses a high-degree moment. It gives points so close to the slope that the distance has halved even after pruning.
\item $\textsf{Jump}(c,\hat t)$ fits a slope by least squares to the examples with small residuals. It can cross a gap between the distances in one step.
\end{itemize}
A pilot with its two proposals is a \emph{trial}. At the end of a round, $\textsf{Prune}(\mathcal Z)$ reduces the pool $\mathcal Z$ of all these points to at most $k$ centers and computes their scores (\cref{alg:cover}).

\begin{algorithm}[!htb]
\caption{\textsf{CoverSlopes}$(\alpha,\delta)$}
\label{alg:cover}
\begin{algorithmic}
\Require weight threshold $\alpha$, failure budget $\delta$, and i.i.d.\ pairs from a mixture with a heavy slope
\Ensure at most $k$ centers with scores, forming a good cover with probability at least $1-\delta/2$
\end{algorithmic}
\begin{enumerate}
\item Start with $\mathcal C=\{0\}$.
\item \textbf{Repeat} $R_{\mathrm{cov}}$ times:
\begin{enumerate}
\item Start the pool with the old centers, $\mathcal Z=\mathcal C$.
\item \textbf{For} each $c\in\mathcal C$, make $N_{\mathrm{pil}}$ trials. In each trial, draw a fresh example $(X,Y)$ and let $\hat t=\abs{Y-c^\top X}$. \textbf{If} $\hat t>0$, add the points of $\textsf{Halve}(c,\hat t)$ and $\textsf{Jump}(c,\hat t)$ to $\mathcal Z$ (\cref{alg:halve,alg:jump}).
\item Replace the centers and their scores by $(\mathcal C,q)=\textsf{Prune}(\mathcal Z)$ (\cref{alg:prune}).
\end{enumerate}
\item Return $(\mathcal C,q)$.
\end{enumerate}
\end{algorithm}

The numbers $R_{\mathrm{cov}}$ of rounds and $N_{\mathrm{pil}}$ of trials are polynomial. We fix them in \cref{sec:cover-algorithm}. Both proposals use the same pilot, but each draws its own fresh examples. We need not decide which proposals are good. Only after all trials have finished do we draw the batch for the scores and prune the entire pool at once.

\subsection{\textsf{Halve}: halving the distance to a slope}
\label{sec:contract}

Let $c$ be a center at distance $t$ from a heavy slope $\beta_i$. We want a proposal so close to $\beta_i$ that the distance has halved even after pruning. Pruning can turn an error $e$ into $\Lambda(e+\sigma)$, where $\Lambda\coloneqq20/\alpha$ (\cref{lem:prune}). For $t$ well above the noise level we therefore aim for an error of order $t/\Lambda$.

The construction follows \cref{sec:ov-halving}. A good pilot $\hat t$ tells us the order of $t$. We add an offset of length $r=L\hat t$ to the unknown displacement $\beta_i-c$, so that its signs appear as differences of squares. Then we estimate a moment tensor of degree $s$, draw counts from its squared coordinates and decode them into a point.

The parameter $L$ controls the accuracy. Suppose first that we could sample counts from the exact power of the target. For $s=L^4$ the decoded point then has error of order $\hat t\sqrt d/L$, so its error exceeds $\hat t/(16\Lambda)$ with probability $O(d\Lambda^2/L^2)$. In fact we sample from an estimated moment. This still works if the probability is at most a small multiple of $\alpha^2$ (\cref{lem:decode}). So we need $L$ of order $\Lambda\sqrt d/\alpha$. Take the least even $L$ satisfying
\begin{align*}
L\geq 10^5\Lambda\sqrt d/\alpha,\qquad s\coloneqq L^4.
\end{align*}
In particular $L>\sqrt d$ and $L\geq8\Lambda$.

Fix a positive pilot $\hat t$ and set $r=L\hat t$. We encode each residual coordinate twice, with opposite signs and the same offset. For each example draw an independent $X'\sim\mathcal N(0,I_d)$ and set
\begin{align}
G\coloneqq\frac1{\sqrt2}\begin{pmatrix}X+X'\\-X+X'\end{pmatrix},\qquad
U\coloneqq Y-c^\top X+\frac r{\sqrt d}\sum_{j=1}^dX'_j.
\label{eq:augmentation}
\end{align}
The transformation of $(X,X')$ is orthogonal, so $G$ is standard Gaussian and independent of the index and noise. With $v_i=\beta_i-c$, the slope in component $i$ and its squared length are
\begin{align}
\widetilde\beta_i
=\frac1{\sqrt2}\begin{pmatrix}(r/\sqrt d)\mathbf 1+v_i\\(r/\sqrt d)\mathbf 1-v_i\end{pmatrix},
\qquad \norm{\widetilde\beta_i}^2=r^2+\norm{v_i}^2.
\label{eq:lift-norm}
\end{align}
Here $\mathbf 1$ is the all-ones vector in $\R^d$. The cross terms cancel in the sum of the squares. The differences of the squares will give us $v_i$.

Choose the bandwidth $r/(2L^2)$. The moment tensors of \cref{sec:tower-statement} now take the form
\begin{align}
M_s=\sum_j w_j\frac r{S_j}u_j^{\otimes s},\qquad
u_j=\frac{\widetilde\beta_j}{S_j},\qquad
S_j^2=\norm{\widetilde\beta_j}^2+\sigma^2+\frac{r^2}{4L^4}.
\label{eq:lifted-moment}
\end{align}
By \eqref{eq:lift-norm}, $S_j\geq r$ for all $j$, even for a poor pilot. Thus \cref{prop:tower} applies with $\kappa=2L^2$. For a target with $\norm{v_i}\leq\hat t$, write
\begin{align}
\theta=\widetilde\beta_i/\norm{\widetilde\beta_i},\qquad
x=\norm{v_i}^2/r^2\leq L^{-2}.
\label{eq:lift-radius}
\end{align}
If we had the single tensor $\theta^{\otimes s}$, its squared count coordinates would give the multinomial law
\begin{align*}
P_\theta(a)=\frac{s!}{a!}\prod_{\nu=1}^{2d}\theta_\nu^{2a_\nu}.
\end{align*}
Here $a=(a_1,\ldots,a_{2d})$ is a vector of counts with sum $s$. Under $P_\theta$ we can read off the residual slope directly from the differences between paired counts. The learner samples from the squared coordinates of the estimated moment instead. These need not form a mixture of multinomials. But the target is still visible in $M_s$, and this overlap lets us transfer the success probability.

A count vector $a$ is decoded into the point
\begin{align}
z\coloneqq c+\frac{r\sqrt d}{2s}\,(a_1-a_{d+1},\ldots,a_d-a_{2d})^\top.
\label{eq:decode}
\end{align}
\Cref{alg:halve} decodes $N_{\mathrm{cnt}}\coloneqq\lceil64/\alpha^2\rceil$ count vectors.

\begin{algorithm}[H]
\caption{\textsf{Halve}$(c,\hat t)$}
\label{alg:halve}
\begin{algorithmic}
\Require center $c$ and pilot $\hat t>0$
\Ensure a set of at most $N_{\mathrm{cnt}}$ points
\end{algorithmic}
\begin{enumerate}
\item \emph{Transform.} Form pairs $(G,U)$ from fresh examples by \eqref{eq:augmentation}, with $r=L\hat t$.
\item \emph{Estimate.} Let $\widehat M$ be the output of $\textsf{EstimateMoment}(2d,k,s,r,r/(2L^2),\alpha/32,1/2)$ on these pairs. \textbf{If} $\widehat M=0$, return the empty set.
\item \emph{Decode.} Draw $N_{\mathrm{cnt}}$ count vectors $a$ with probability proportional to $\widehat M(a)^2$ (\cref{lem:train-use}). Return the points $z$ that \eqref{eq:decode} assigns to them.
\end{enumerate}
\end{algorithm}

\begin{lemma}[Guarantee for \textsf{Halve}]
\label{lem:halve}
Let $\beta_i$ be a heavy slope with $t\coloneqq\norm{\beta_i-c}>0$ and $t\geq L\sigma$, and let $\hat t\in[t,3t]$ be fixed before the call. With probability at least $1/4$, the set $\textsf{Halve}(c,\hat t)$ contains a point $z$ with
\begin{align*}
\norm{z-\beta_i}\leq\frac{3t}{16\Lambda}.
\end{align*}
\end{lemma}

\begin{proof}
By \cref{prop:tower}, the estimate satisfies $\norm{\widehat M-M_s}\leq\alpha/32$ with probability at least $1/2$. Given any such estimate, \cref{lem:decode} below says that $\widehat M\neq0$ and that each count draw gives a point within $\hat t/(16\Lambda)\leq3t/(16\Lambda)$ of $\beta_i$ with probability at least $\alpha^2/64$. The chance of at least one such point is at least
\begin{align*}
1-(1-\alpha^2/64)^{N_{\mathrm{cnt}}}\geq 1-e^{-1}\geq 1/2.
\end{align*}
Together this gives probability at least $1/4$.
\end{proof}

It remains to analyze one count draw.

\begin{lemma}[Decoding a slope from paired counts]
\label{lem:decode}
Let $\hat t>0$ with $\hat t\geq L\sigma$, and let $\beta_i$ be a heavy slope with $\norm{\beta_i-c}\leq \hat t$. Suppose that a symmetric tensor $\widehat M$ of order $s$ satisfies $\norm{\widehat M-M_s}\leq\alpha/32$ for the tensor $M_s$ of \eqref{eq:lifted-moment}. Then $\widehat M\neq0$. Draw a count vector $a$ with probability proportional to $\widehat M(a)^2$, and let $z$ be the point \eqref{eq:decode}. Then
\begin{align*}
\Pr\Bigl[\norm{z-\beta_i}\leq\frac{\hat t}{16\Lambda}\Bigr]\geq\frac{\alpha^2}{64}.
\end{align*}
\end{lemma}

\begin{proof}
Two claims prepare the comparison of the two laws. The first says that the target is still visible at degree $s$.

\begin{claim}[Overlap]
\label{lem:overlap}
We have $\inner{M_s}{\theta^{\otimes s}}\geq e^{-3/4}\alpha$.
\end{claim}

\begin{proof}
The pilot gives $\sigma\leq r/L^2$, so $\tau^2\coloneqq\sigma^2+r^2/(4L^4)\leq5r^2/(4s)$. Because $\norm{\widetilde\beta_i}\geq r$,
\begin{align*}
\norm{u_i}^s
=\left(1+\frac{\tau^2}{\norm{\widetilde\beta_i}^2}\right)^{-s/2}
\geq\left(1+\frac5{4s}\right)^{-s/2}\geq e^{-5/8}.
\end{align*}
Also $S_i^2/r^2\leq1+L^{-2}+5/(4L^4)\leq1+1/4$ by \eqref{eq:lift-radius} and $L\geq3$. Hence $r/S_i\geq e^{-1/8}$. Since $s$ is even, every term of the inner product is nonnegative. The target alone gives
\begin{align*}
\inner{M_s}{\theta^{\otimes s}}&\geq w_i\frac r{S_i}\norm{u_i}^s\geq\alpha e^{-3/4}.\qedhere
\end{align*}
\end{proof}

Call a count vector \emph{good} if its decoded point satisfies $\norm{z-\beta_i}\leq\hat t/(16\Lambda)$, and \emph{bad} otherwise. The second claim is about the law $P_\theta$ that belongs to the exact power.

\begin{claim}[Decoding the exact power]
\label{clm:exact-power}
We have $P_\theta(\mathrm{bad})\leq(\alpha/32)^2$.
\end{claim}

\begin{proof}
In one draw from the $2d$ coordinates with probabilities $\theta_\nu^2$, let $V=e_j$ on outcome $j$ and $V=-e_j$ on outcome $d+j$, for $1\leq j\leq d$. By \eqref{eq:lift-norm},
\begin{align*}
\E V_j=\theta_j^2-\theta_{d+j}^2
=\frac{2r(v_i)_j}{\sqrt d\,(r^2+\norm{v_i}^2)}.
\end{align*}
Under $P_\theta$, $z-c$ is $r\sqrt d/2$ times the average of $s$ independent copies of $V$. Its mean is $v_i/(1+x)$, within $\hat t/L^2$ of $v_i$ by \eqref{eq:lift-radius}. Since $\norm V=1$, the variance and squared bias give, with $r=L\hat t$ and $s=L^4$,
\begin{align*}
\E_{P_\theta}\norm{z-\beta_i}^2
\leq \frac{r^2d}{4s}+\frac{\hat t^2}{L^4}
=\frac{d\hat t^2}{4L^2}+\frac{\hat t^2}{L^4}
\leq \frac{d\hat t^2}{L^2}.
\end{align*}
Since $L\geq10^5\Lambda\sqrt d/\alpha$, Markov's inequality gives
\begin{align*}
P_\theta(\mathrm{bad})&\leq\frac{256d\Lambda^2}{L^2}\leq(\alpha/32)^2.\qedhere
\end{align*}
\end{proof}

It remains to pass to the estimated moment. By \cref{lem:overlap}, $\inner{\widehat M}{\theta^{\otimes s}}\geq(e^{-3/4}-1/32)\alpha>0$, so $\widehat M\neq0$. Also $\norm{\widehat M}\leq\norm{M_s}+\alpha/32\leq33/32$. The normalized overlap is therefore at least
\begin{align*}
\frac{\inner{\widehat M}{\theta^{\otimes s}}}{\norm{\widehat M}}\geq\frac{e^{-3/4}-1/32}{33/32}\,\alpha>\frac\alpha4.
\end{align*}
Let $Q$ be the count law of $\widehat M$. The two unit tensors $\widehat M/\norm{\widehat M}$ and $\theta^{\otimes s}$ have squared coordinates $Q$ and $P_\theta$. Applying Cauchy--Schwarz separately on good and bad counts and then \cref{clm:exact-power} gives
\begin{align*}
\frac\alpha4\leq\frac{\inner{\widehat M}{\theta^{\otimes s}}}{\norm{\widehat M}}
&\leq\sqrt{Q(\mathrm{good})P_\theta(\mathrm{good})}+\sqrt{Q(\mathrm{bad})P_\theta(\mathrm{bad})}\\
&\leq\sqrt{Q(\mathrm{good})}+\frac\alpha{32}.
\end{align*}
Thus $Q(\mathrm{good})\geq(7\alpha/32)^2\geq\alpha^2/64$. The decoder itself never needs to test whether a count vector is good.
\end{proof}

\subsection{\textsf{Jump}: crossing a gap}
\label{sec:jump}

\textsf{Jump} draws $n$ examples, keeps those with small residuals at $c$ and fits one slope to them. Let $t$ be the distance from $c$ to the target, and suppose that the pilot is good. We need enough examples from the target to determine the fit. We also want to keep no example from a slope at distance more than $Pt$ from the target, since a single one could move the fit by about $t$ or more, and the jump would gain nothing. We keep one with probability $O(n^2/P)$. We take
\begin{align*}
n\coloneqq\Bigl\lceil\frac{10^5(d+1)^2}\alpha\Bigr\rceil,\qquad P\coloneqq10^5n^2.
\end{align*}

\begin{algorithm}[H]
\caption{\textsf{Jump}$(c,\hat t)$}
\label{alg:jump}
\begin{algorithmic}
\Require center $c$ and pilot $\hat t>0$
\Ensure a set with at most one point
\end{algorithmic}
\begin{enumerate}
\item \emph{Filter.} Draw a block of $n$ fresh examples and keep those with $\abs{Y-c^\top X}\leq20n\hat t$. \textbf{If} their design vectors do not span $\R^d$, return the empty set.
\item \emph{Fit.} Otherwise let $z\in\R^d$ be the unique minimizer of the sum of $(Y-z^\top X)^2$ over the kept examples, the \emph{fit} of the block. Return $\{z\}$.
\end{enumerate}
\end{algorithm}

The accuracy of the fit depends on the slopes near the target. The algorithm does not know them.

\begin{definition}[Group]
\label{def:group}
For a heavy slope $\beta_i$ and $t>0$, the \emph{group} of $\beta_i$ at scale $t$ consists of all slopes $\beta_j$ with $\norm{\beta_j-\beta_i}\leq Pt$, including $\beta_i$ itself. Its \emph{radius} is
\begin{align*}
r_i(t)\coloneqq\max\bigl(\{\sigma\}\cup\{\norm{\beta_j-\beta_i}:\norm{\beta_j-\beta_i}\leq Pt\}\bigr).
\end{align*}
\end{definition}

We include the noise level because we do not need a more accurate fit than that. The function $r_i$ is nondecreasing. Its values are $\sigma$ and distances from $\beta_i$ to other slopes, so it takes at most $k$ different values. The radius $r_i(t)$ has nothing to do with the offset length $r=L\hat t$ of \textsf{Halve}.

\begin{lemma}[Guarantee for \textsf{Jump}]
\label{lem:jump}
Let $\beta_i$ be a heavy slope with $t\coloneqq\norm{\beta_i-c}>0$ and $t\geq L\sigma$, and let $\hat t\in[t,3t]$ be fixed before the call. With probability at least $1/2$, the set $\textsf{Jump}(c,\hat t)$ contains a point $z$ with
\begin{align*}
\norm{z-\beta_i}\leq Lr_i(t).
\end{align*}
\end{lemma}

\begin{proof}
The retained examples are not independent Gaussian rows. Instead we bound the design matrix from below using only rows from $\beta_i$, and the response error from above using all rows from its group. Both sets of rows are defined before filtering. We call the rows from $\beta_i$ the \emph{target rows}.

\begin{claim}[Surviving rows]
\label{clm:rows}
With probability at least $1-1/n-10^{-3}$, the filter keeps all target rows and no row from outside the group. This remains true if each residual used by the filter changes by at most $nt$.
\end{claim}

\begin{proof}
We show that all target rows have absolute residual at most $19nt$ at $c$, and all rows from outside the group have absolute residual greater than $61nt$. The target residual has variance at most $2t^2$. Outside the group the residual has standard deviation greater than $(P-1)t$, so its density is at most $1/(2(P-1)t)$. A union bound over the block gives failure probability at most
\begin{align*}
n\frac{2t^2}{(19nt)^2}+n\frac{61nt}{(P-1)t}\leq\frac1n+10^{-3}.
\end{align*}
The cutoff $20n\hat t$ lies in $[20nt,60nt]$. This leaves room for a change of $nt$ on both sides.
\end{proof}

\begin{claim}[Design]
\label{clm:design}
With probability at least $1-10^{-3}$, the design matrix $\mathbf X$ of every set of rows that contains all target rows satisfies $\mathbf X^\top\mathbf X\succeq(n\alpha/2)I_d$.
\end{claim}

\begin{proof}
For one row put $V=\1_{\{I=i\}}XX^\top$. We have $\E V=w_iI_d$ and $\E\norm V^2=w_i\E\norm X^4=w_i d(d+2)$ in Frobenius norm. By independence, for the sum over the $n$ rows,
\begin{align*}
\Pr\Bigl[\Bigl\lVert\sum V-nw_iI_d\Bigr\rVert>nw_i/2\Bigr]
\leq\frac{4nw_i d(d+2)}{(nw_i)^2}\leq10^{-3}.
\end{align*}
Outside this event, $\mathbf X^\top\mathbf X\succeq\sum V\succeq(n\alpha/2)I_d$ for every such set of rows.
\end{proof}

\begin{claim}[Response error]
\label{clm:response}
With probability at least $1-1/50$, every set of rows from the group has an error vector $\mathbf e$, with entries $Y-\beta_i^\top X$, of norm at most $10\sqrt n\,r_i(t)$.
\end{claim}

\begin{proof}
Every slope in the group gives $Y-\beta_i^\top X$ second moment at most $2r_i(t)^2$. The expected sum of squares over all group rows is thus at most $2n r_i(t)^2$. Apply Markov's inequality. If $r_i(t)=0$, all these errors vanish almost surely.
\end{proof}

The events of the three claims hold together with probability at least $1/2$. Then \cref{clm:design,clm:response} apply to the kept rows. Their labels are $\mathbf X\beta_i+\mathbf e$, and $\mathbf X$ has full column rank. Least squares projects $\mathbf e$ onto its column space, so
\begin{align*}
\sqrt{n\alpha/2}\,\norm{z-\beta_i}\leq\norm{\mathbf X(z-\beta_i)}\leq\norm{\mathbf e}\leq10\sqrt n\,r_i(t).
\end{align*}
This proves the lemma, since $10\sqrt{2/\alpha}\leq L$.
\end{proof}

If $\sigma=0$ and $\beta_i$ is alone in its group, then $r_i(t)=0$ and the fit is exact on the success event of the lemma. If the group contains a slope whose distance from $\beta_i$ is comparable with $t$, then the lemma gives no improvement, and the round relies on halving.

\subsection{\textsf{Prune}: at most $k$ centers}
\label{sec:prune}

At the end of a round the old centers and all proposals form a finite set $\mathcal Z\subset\R^d$, the \emph{pool}. We do not know which proposals are accurate or which slopes they approximate. We compare the points through their residuals on a batch of fresh examples. For $z\in\mathcal Z$ let $\widehat F_z(y)$ be the fraction of examples in the batch with $\abs{Y-z^\top X}\leq y$, and define the score
\begin{align*}
q_z\coloneqq\min\bigl\{y\geq0:\widehat F_z(y)\geq\alpha/2\bigr\}.
\end{align*}
If the batch has $m$ examples, then $q_z$ is the $\lceil\alpha m/2\rceil$th smallest absolute residual of $z$. The score is small when a heavy slope lies close to $z$, because the examples from this slope alone provide enough small residuals. Conversely, a small score forces some slope, heavy or not, to lie close to $z$, because a Gaussian variable is rarely much smaller than its standard deviation.

\begin{lemma}[Scores]
\label{lem:quantile}
Suppose that at least one slope is heavy, and let the finite set $\mathcal Z$ be fixed before a batch of $m$ examples is drawn. With probability at least $1-2\abs{\mathcal Z}e^{-\alpha^2m/8}$, the scores computed from the batch satisfy
\begin{align}
\frac\alpha4\min_jD_j(z)\leq q_z\leq2D_i(z)\qquad\text{for every }z\in\mathcal Z\text{ and every heavy }\beta_i.
\label{eq:pool-quantile}
\end{align}
\end{lemma}

\begin{proof}
Fix $z$ and put $y_-=(\alpha/4)\min_jD_j(z)$ and $y_+=2\min_{i:\,w_i\geq\alpha}D_i(z)$. For $V=\abs{Y-z^\top X}$ and $g$ standard normal,
\begin{align*}
\Pr[V<y_-]&\leq\Pr[\abs g<\alpha/4]\leq\alpha/4,\\
\Pr[V\leq y_+]&\geq\alpha\Pr[\abs g\leq2]\geq3\alpha/4.
\end{align*}
The first bound holds for each component by the Gaussian density bound, and the second counts only a heavy component attaining the minimum and uses Chebyshev's inequality. The strict inequality at the lower endpoint makes both statements valid even at zero. By Hoeffding's inequality, except with probability $2e^{-\alpha^2m/8}$, fewer than an $\alpha/2$ fraction of the samples lie below $y_-$ and at least that fraction lie at or below $y_+$. This places $q_z$ in $[y_-,y_+]$. Take the union bound over $z$.
\end{proof}

\begin{algorithm}[H]
\caption{\textsf{Prune}$(\mathcal Z)$}
\label{alg:prune}
\begin{algorithmic}
\Require finite set $\mathcal Z\subset\R^d$, the pool
\Ensure at most $k$ points of $\mathcal Z$ with their scores
\end{algorithmic}
\begin{enumerate}
\item \emph{Score.} Compute the scores $q_z$ of all $z\in\mathcal Z$ on one batch of $N_{\mathrm{val}}$ fresh examples. We fix this number in \eqref{eq:n-val}.
\item \textbf{For} each $z\in\mathcal Z$ in the order of increasing scores, with ties broken arbitrarily:
\begin{enumerate}
\item \textbf{If} every point $z'$ kept so far satisfies $\norm{z-z'}>8q_z/\alpha$, keep $z$.
\item \textbf{If} $k$ points have been kept, leave the loop.
\end{enumerate}
\item Return the kept points with their scores.
\end{enumerate}
\end{algorithm}

The kept points are the new centers. The limit of $k$ matters only when the scores fail \eqref{eq:pool-quantile} (\cref{lem:prune}).

\begin{lemma}[Guarantee for \textsf{Prune}]
\label{lem:prune}
Suppose that at least one slope is heavy and that \eqref{eq:pool-quantile} holds. Then pruning retains at most $k$ points even without the stopping rule. For every $z\in\mathcal Z$ and every heavy slope $\beta_i$ it retains a point $z'$ with
\begin{align*}
\norm{z'-\beta_i}\leq\Lambda\bigl(\norm{z-\beta_i}+\sigma\bigr).
\end{align*}
\end{lemma}

\begin{proof}
Write $\rho_z=8q_z/\alpha$ for the pruning radius. The two score bounds give
\begin{align*}
2\min_jD_j(z)\leq\rho_z\leq(\Lambda-1)D_i(z)\qquad(\beta_i\text{ heavy}).
\end{align*}
These inequalities and the nondecreasing order of the radii are all we need.

Assign each point $z$ to a nearest slope. Its distance to this slope is at most $\min_jD_j(z)\leq\rho_z/2$. If two points $z',z$ in that order are assigned to the same slope, their distance is therefore at most $(\rho_{z'}+\rho_z)/2\leq\rho_z$. They cannot both survive. Thus at most $k$ points survive, and we may analyze the rule without the cap.

Every $z$ is within $\rho_z$ of a retained point $z'$, possibly itself. Hence
\begin{align*}
\norm{z'-\beta_i}\leq\norm{z-\beta_i}+\rho_z\leq\Lambda D_i(z)\leq\Lambda\bigl(\norm{z-\beta_i}+\sigma\bigr).
\end{align*}
This reasoning also applies to the rounded scores in Appendix~\ref{sec:bits}.
\end{proof}

A retained point may have been proposed for a different slope. This does no harm, because pruning sends an error at most $Lr$ to an error at most $H_0r$ for every $r\geq\sigma$, where
\begin{align*}
H_0\coloneqq\Lambda(L+1).
\end{align*}
We will use this with $r=\sigma$ for old centers and $r=r_i(t)$ for fits.

\subsection{The numbers of trials and rounds}
\label{sec:cover-algorithm}

We need only one successful trial at a nearest center of each heavy slope. A trial that fails merely adds points to the pool, since the scores are computed on independent data. This is why constant success probability is enough for \textsf{Halve} and \textsf{Jump}. We spend the confidence budget on repetitions.

\paragraph{Number of rounds.}
The previous subsections fixed $\Lambda$, $L$ and $s$ for \textsf{Halve}, $n$ and $P$ for \textsf{Jump}, and $H_0=\Lambda(L+1)$. These numbers depend only on $d$ and $\alpha$. Write $\ell(x)\coloneqq\lceil\log_2x\rceil$, which we compute by repeated doubling. The number of rounds is
\begin{align*}
R_{\mathrm{cov}}\coloneqq k\bigl(1+\ell(PH_0+1)\bigr).
\end{align*}
One successful round brings the distance down to at most $H_0$ times the group radius. After $\ell(PH_0+1)$ further halvings we have reached the distance $H_0\sigma$, or the group has a smaller radius. There are at most $k$ radii (\cref{sec:rounds}).

\paragraph{Repetitions and validation.}
We split $\delta/2$ equally between missing proposals and incorrect scores. For each of the at most $kR_{\mathrm{cov}}$ pairs of a heavy slope and a round, allow a probability $\delta_{\mathrm{cov}}$ of missing proposals, where
\begin{align*}
\delta_{\mathrm{cov}}\coloneqq\frac{\delta}{4kR_{\mathrm{cov}}}.
\end{align*}
For each center we make
\begin{align*}
N_{\mathrm{pil}}\coloneqq\Bigl\lceil\frac{80}\alpha\,\ell(1/\delta_{\mathrm{cov}})\Bigr\rceil
\end{align*}
independent trials. A center contributes itself, at most one fit per trial and at most $N_{\mathrm{cnt}}$ decoded points per trial. With $N_{\mathrm{cnt}}=\lceil64/\alpha^2\rceil$ from \cref{sec:contract} this gives at most $3N_{\mathrm{pil}}N_{\mathrm{cnt}}$ points per center. To score the whole pool we use one fresh batch of
\begin{align}
N_{\mathrm{val}}\coloneqq\Bigl\lceil\frac8{\alpha^2}\,\ell\Bigl(\frac{6N_{\mathrm{pil}}N_{\mathrm{cnt}}}{\delta_{\mathrm{cov}}}\Bigr)\Bigr\rceil
\label{eq:n-val}
\end{align}
examples, as dictated by \cref{lem:quantile}. Both choices use $e^{-\ell(x)}\leq1/x$ for $x\geq1$.

\paragraph{All rounds succeed.}
Good pilots are not rare.

\begin{lemma}[Pilots]
\label{lem:pilot}
Let $c\in\R^d$, and let $\beta_i$ be a heavy slope with $t\coloneqq\norm{\beta_i-c}>0$ and $t\geq L\sigma$. Then a single example satisfies
\begin{align*}
\Pr\bigl[t\leq\abs{Y-c^\top X}\leq3t\bigr]\geq\frac\alpha{10}.
\end{align*}
\end{lemma}

\begin{proof}
With probability at least $\alpha$ the example comes from $\beta_i$. Its absolute residual is then $D_i(c)\abs g$, where $g$ is standard normal and $t\leq D_i(c)\leq\sqrt2\,t$. We record a little slack for Appendix~\ref{sec:bits}. If $1.1\leq\abs g\leq1.8$, the residual magnitude lies in $[1.1t,2.9t]$. This event has probability at least $1.4\,e^{-1.8^2/2}/\sqrt{2\pi}>1/10$.
\end{proof}

Fix a heavy slope at distance $t$ from the old centers. If $t\leq L\sigma$, the pool already has a center close enough. Otherwise we want two points in the pool: a decoded point close enough to halve the distance and a fit whose error depends on the group radius $r_i(t)$. Neither point has to survive the pruning. By \cref{lem:prune}, a retained center near each of them will do.

With high probability this happens in every round, and all scores are accurate.

\Needspace{5\baselineskip}
\begin{lemma}[All rounds succeed]
\label{lem:schedule}
With probability at least $1-\delta/2$ the following two statements hold in every round, where $\mathcal C$ is the list at the beginning of the round and $\mathcal Z$ is the pool.
\begin{itemize}
\item \textbf{Scores.} The scores of the points in $\mathcal Z$ satisfy the bounds of \cref{lem:quantile}.
\item \textbf{Proposals.} For every heavy slope $\beta_i$ whose distance $t$ from $\mathcal C$ is larger than $L\sigma$, the pool contains points $z_1$ and $z_2$ with
\begin{align*}
\norm{z_1-\beta_i}\leq\frac{3t}{16\Lambda},\qquad\norm{z_2-\beta_i}\leq Lr_i(t).
\end{align*}
\end{itemize}
\end{lemma}

\begin{proof}
Fix the history at the start of a round. For a heavy slope $\beta_i$ at distance $t>L\sigma$ from the list, take the first center $c$ at that distance.

\begin{claim}[One trial]
\label{clm:trial}
One trial at $c$ adds both points $z_1$ and $z_2$ to the pool with probability at least $\alpha/80$.
\end{claim}

\begin{proof}
By \cref{lem:pilot}, the pilot lies in $[t,3t]$ with probability at least $\alpha/10$. Fix any such value. The two proposals use independent examples. By \cref{lem:halve,lem:jump} they supply $z_1$ and $z_2$ with probability at least $1/4$ and $1/2$, respectively. The product is at least $(\alpha/10)(1/4)(1/2)=\alpha/80$.
\end{proof}

The trials at $c$ are independent. By \cref{clm:trial}, the chance that no trial supplies both points is at most
\begin{align*}
(1-\alpha/80)^{N_{\mathrm{pil}}}\leq e^{-\alpha N_{\mathrm{pil}}/80}\leq\delta_{\mathrm{cov}}.
\end{align*}

This costs at most $k\delta_{\mathrm{cov}}$ for all heavy slopes in the round. For any resulting pool $\mathcal Z$, \cref{lem:quantile} and \eqref{eq:n-val} bound the probability of a wrong score by
\begin{align*}
2\abs{\mathcal Z}e^{-\alpha^2N_{\mathrm{val}}/8}
\leq 6kN_{\mathrm{pil}}N_{\mathrm{cnt}}e^{-\alpha^2N_{\mathrm{val}}/8}\leq k\delta_{\mathrm{cov}}.
\end{align*}
Summing over the rounds gives $2kR_{\mathrm{cov}}\delta_{\mathrm{cov}}=\delta/2$.
\end{proof}

\subsection{Proof of the guarantee}
\label{sec:rounds}

We now follow the distance of one heavy slope from the list of centers. First we combine the two proposals with pruning, and then we count the rounds and prove \cref{thm:cover}. From here on $r$ denotes a value of the function $r_i$, as in \cref{fig:gap}, and no longer the offset length.

\begin{lemma}[One round]
\label{lem:round}
Assume the event of \cref{lem:schedule}. Let $t$ and $t'$ be the distances of a heavy slope $\beta_i$ from the list before and after a round. Then
\begin{align}
t'&\leq H_0\sigma&&\text{if }t\leq L\sigma,
\label{eq:round-near}\\
t'&\leq\min\bigl\{t/2,\,H_0r_i(t)\bigr\}&&\text{if }t>L\sigma.
\label{eq:round-far}
\end{align}
\end{lemma}

\begin{proof}
By \cref{lem:prune}, a point of the pool at distance $e$ from $\beta_i$ leaves a center at distance at most $\Lambda(e+\sigma)$. Recall that $H_0=\Lambda(L+1)$. If $t\leq L\sigma$, the old center has $e\leq L\sigma$ and gives $H_0\sigma$. If $t>L\sigma$, the fit has $e\leq Lr_i(t)$ and gives $H_0r_i(t)$, since $\sigma\leq r_i(t)$. For the other bound, even a decoded point with an extra error of $\sigma$ suffices. It gives
\begin{align*}
t'\leq\Lambda\Bigl(\frac{3t}{16\Lambda}+2\sigma\Bigr)\leq\Bigl(\frac3{16}+\frac{2\Lambda}{L}\Bigr)t\leq\frac t2,
\end{align*}
since $\sigma<t/L$ and $L\geq8\Lambda$.
\end{proof}

The two bounds in \eqref{eq:round-far} are useful at different scales. A fit can cross an arbitrarily long gap in one round, but once the distance is below $H_0r_i(t)$ the fit alone no longer guarantees progress. Halving then suffices to make the group smaller. There are at most $k$ possible radii, so this gives a bound on the number of rounds that does not depend on the gaps.

\begin{proof}[Proof of \cref{thm:cover}]
The event of \cref{lem:schedule} has probability at least $1-\delta/2$. We first show that the output is a good cover on this event.

\begin{claim}[Termination]
\label{lem:termination}
On this event, every heavy slope is within $H_0\sigma$ of the list after
\begin{align*}
R_{\mathrm{cov}}= k\bigl(1+\ell(PH_0+1)\bigr)
\end{align*}
rounds.
\end{claim}

\begin{proof}
Fix a heavy slope $\beta_i$ and let $t$ denote its current distance from the list. Once $t\leq H_0\sigma$, it stays so. Indeed, for $t\leq L\sigma$ this follows from \eqref{eq:round-near}, and for $L\sigma<t\leq H_0\sigma$ the distance halves by \eqref{eq:round-far}.

Until then, $t>H_0\sigma\geq L\sigma$. Write $r=r_i(t)$. The next round brings the distance down to at most $H_0r$. If $r=\sigma$, this reaches the target, including when $r=\sigma=0$. Otherwise $r>\sigma$, and after a further $\ell(PH_0+1)$ rounds we have either reached the target or reduced the distance to at most
\begin{align*}
2^{-\ell(PH_0+1)}H_0r\leq\frac{H_0r}{PH_0+1}<\frac rP.
\end{align*}
In the latter case every slope at distance $r$ has left the group (\cref{def:group}). No slope can enter while the distance is decreasing, so the new group radius is strictly smaller than $r$. There are at most $k$ possible radii, including $\sigma$. Each block of $1+\ell(PH_0+1)$ rounds therefore reaches the target or eliminates one of these values, which proves the claim.
\end{proof}

Thus every heavy slope has a center within $H_0\sigma$ at the end. The final list is contained in the pool of the last round, so its scores satisfy the bounds of \cref{lem:quantile}. The list is not empty, because pruning always retains the first point that it considers, and it has at most $k$ points by the stopping rule. Hence the output is a good cover.

\emph{Resources.} All loop lengths are bounded in advance, and no list has more than $k$ centers. Let $N_{\mathrm{mom}}$ be the number of examples in one call of \textsf{EstimateMoment}. The algorithm uses at most
\begin{align*}
R_{\mathrm{cov}}\bigl(kN_{\mathrm{pil}}(1+N_{\mathrm{mom}}+n)+N_{\mathrm{val}}\bigr)
\end{align*}
examples. Since $\Lambda=20/\alpha$, we have $L=O(\Lambda\sqrt d/\alpha)=O(\sqrt d/\alpha^2)$, and hence $s=L^4=O(d^2/\alpha^8)$ and $H_0=\Lambda(L+1)=O(\sqrt d/\alpha^3)$. Also $n=O(d^2/\alpha)$ and $P=10^5n^2=O(d^4/\alpha^2)$. Thus $PH_0=O(d^{9/2}/\alpha^5)$, and the number of rounds is $R_{\mathrm{cov}}=k(1+\ell(PH_0+1))=O(k\log(2d/\alpha))$.

Each trial calls \textsf{EstimateMoment} at most once, with dimension $2d$, degree $s$, ratio $\kappa=2L^2$, tolerance $\alpha/32$ and failure budget $1/2$. Thus the samples, operations and storage per trial, including the count draws, are polynomial in $d,k,1/\alpha$, independently of $\delta$. The remaining work consists of solving linear systems with $d$ unknowns, computing and sorting residuals and comparing squared distances. The repetition and validation counts are polynomial in $d,k,1/\alpha,\log(1/\delta)$. None of these bounds involves the slopes, the weights or $\sigma$, and they hold whether or not the event of \cref{lem:schedule} occurs.
\end{proof}

\subsection{The scores reveal the noise level}
\label{sec:scale}

The scores of the final centers reveal $\sigma$ up to a polynomial factor. For the centers and scores returned by \cref{alg:cover}, define
\begin{align*}
q_*\coloneqq\min_{c\in\mathcal C}q_c.
\end{align*}

\Needspace{6\baselineskip}
\begin{proposition}[Scale]
\label{lem:scale}
Suppose that at least one slope is heavy and that $\mathcal C$ with its scores is a good cover (\cref{def:good-cover}). Then
\begin{align}
\frac{\alpha\sigma}4\leq q_*\leq2(H_0+1)\sigma,
\label{eq:scale}
\end{align}
and in particular $q_*=0$ if and only if $\sigma=0$. Moreover, the following holds.
\begin{itemize}
\item \textbf{No noise.} If $\sigma=0$, then every center $c$ with $q_c=0$ is a slope, and every heavy slope is a center $c$ with $q_c=0$.
\item \textbf{Positive noise.} If $\sigma>0$, define
\begin{align}
b_0\coloneqq\frac{q_*}{2(H_0+1)},\qquad v\coloneqq\frac\sigma{b_0},\qquad F\coloneqq\frac{8(H_0+1)}\alpha,\qquad H\coloneqq H_0F.
\label{eq:unit}
\end{align}
Then every heavy slope $\beta_i$ satisfies
\begin{align*}
1\leq v\leq F,\qquad\min_{c\in\mathcal C}\norm{\frac{\beta_i}{b_0}-\frac c{b_0}}\leq H.
\end{align*}
\end{itemize}
\end{proposition}

\begin{proof}
Recall that $D_j(c)^2=\norm{c-\beta_j}^2+\sigma^2$, and that the scores of a good cover lie between $(\alpha/4)\min_jD_j(c)$ and $2D_i(c)$ for every heavy $\beta_i$. In particular $q_c\geq\alpha\sigma/4$ for every $c\in\mathcal C$. For the upper bound, let $\beta_i$ be a heavy slope, and let $c\in\mathcal C$ be a center within $H_0\sigma$ of it. Then
\begin{align*}
q_*\leq q_c\leq2D_i(c)\leq2\bigl(\norm{\beta_i-c}+\sigma\bigr)\leq2(H_0+1)\sigma.
\end{align*}

Let $\sigma=0$. If $q_c=0$, then $\min_j\norm{c-\beta_j}=\min_jD_j(c)\leq4q_c/\alpha=0$, so $c$ is a slope. If $\beta_i$ is a heavy slope, then it has a center at distance at most $H_0\sigma=0$. Hence $\beta_i\in\mathcal C$, and its score is at most $2D_i(\beta_i)=0$.

Let $\sigma>0$. By \eqref{eq:unit}, $v=2(H_0+1)\sigma/q_*$, and \eqref{eq:scale} gives $1\leq v\leq8(H_0+1)/\alpha=F$. After division by $b_0$, the distance from a heavy slope to its nearest center is at most $H_0\sigma/b_0=H_0v\leq H_0F=H$.
\end{proof}

\section{Learning without noise}
\label{sec:no-noise}

Suppose that $\sigma=0$ and that \textsf{CoverSlopes} has returned a good cover. By \cref{lem:scale}, the centers of score zero are then slopes, and they include every heavy slope. We first use this to recover all slopes exactly. For the sampler it remains to estimate the weights, which is the task of \textsf{CountMatches}.

\subsection{Exact recovery}

If the weights have a known lower bound, every slope is heavy, and \textsf{CoverSlopes} alone finds all of them.

\begin{proof}[Proof of \cref{thm:exact}]
Run \textsf{CoverSlopes}$(\alpha,\delta)$ with the given weight bound $\alpha$ and return the centers $c$ with $q_c=0$. Every slope is heavy. With probability at least $1-\delta/2$ the output is a good cover. Since $\sigma=0$, \cref{lem:scale} then shows that every returned point is a slope and that every slope is returned. The resource bounds of \cref{thm:cover} are polynomial in $d$, $k$, $1/\alpha$ and $\log(1/\delta)$.
\end{proof}

\subsection{\textsf{CountMatches}: estimating the weights}
\label{sec:count}

For the sampler no lower bound on the weights is available. We use $\alpha=\epsilon/(32k)$, so the total weight of all slopes that the cover might miss is at most
\begin{align}
\sum_{i:\,w_i<\alpha}w_i\leq k\alpha=\frac\epsilon{32}.
\label{eq:light-weight}
\end{align}

A noiseless example almost surely identifies its slope if the slope is in the set $\mathcal C_0$ of the centers of score zero. So we count. As before, $\ell(x)=\lceil\log_2x\rceil$.

\begin{algorithm}[H]
\caption{\textsf{CountMatches}$(\mathcal C_0)$}
\label{alg:count}
\begin{algorithmic}
\Require nonempty set $\mathcal C_0=\{c_1,\ldots,c_m\}$ of centers in a fixed order
\Ensure a law $\pi$ on $\mathcal C_0$
\end{algorithmic}
\begin{enumerate}
\item Draw $N_0\coloneqq\lceil32k^2\epsilon^{-2}\,\ell(4k/\delta)\rceil$ fresh examples.
\item Assign each example to the first $c_j$ with $Y=c_j^\top X$, or to $c_1$ if there is none.
\item Return the law $\pi$ in which $\pi(c_j)$ is the fraction of the examples assigned to $c_j$.
\end{enumerate}
\end{algorithm}

Only slopes missing from $\mathcal C_0$ contribute to the extra mass at $c_1$, and we have already allowed for their full weight in \eqref{eq:light-weight}.

\begin{proposition}[Guarantee for \textsf{CountMatches}]
\label{lem:noiseless}
Let $0<\epsilon,\delta\leq1/2$, let $\sigma=0$ and $\alpha=\epsilon/(32k)$, and suppose that $\mathcal C$ with its scores is a good cover (\cref{def:good-cover}). Let $\mathcal C_0=\{c\in\mathcal C:q_c=0\}$ and $\pi=\textsf{CountMatches}(\mathcal C_0)$. With probability at least $1-\delta/2$ over the examples of this call, the law of $(X,C^\top X)$ with independent $X\sim\mathcal N(0,I_d)$ and $C\sim\pi$ is within total variation distance $\epsilon$ of $\mathcal L$.
\end{proposition}

\begin{proof}
By \cref{lem:scale}, $\mathcal C_0$ consists of true slopes and contains every heavy slope. A fresh example satisfies $Y=c^\top X$ if it comes from $c$, and otherwise only on a Gaussian null hyperplane. For $c\in\mathcal C_0$ let $\widehat w_c$ be the fraction of the examples that have $c$ as their first match. Almost surely these are precisely the examples from $c$. If $w_c$ denotes the weight of $c$, Hoeffding's inequality gives
\begin{align*}
\Pr\Bigl[\abs{\widehat w_c-w_c}>\frac\epsilon{8k}\text{ for some }c\in\mathcal C_0\Bigr]\leq2k\exp\Bigl(-\frac{2N_0\epsilon^2}{64k^2}\Bigr)\leq2ke^{-\ell(4k/\delta)}\leq\frac\delta2.
\end{align*}

Outside this event we need only bound the mass missing from each slope: sampling $X$ and applying the selected slope cannot increase total variation. The slopes outside $\mathcal C_0$ have total weight at most $k\alpha$ by \eqref{eq:light-weight}. Each $c\in\mathcal C_0$ is drawn with probability at least $\widehat w_c$, and $c_1$ also receives the unmatched examples. Hence
\begin{align*}
\TV\bigl(\beta_I,C\bigr)&\leq k\alpha+\sum_{c\in\mathcal C_0}(w_c-\widehat w_c)_+\leq\frac\epsilon{32}+k\cdot\frac\epsilon{8k}=\frac{5\epsilon}{32}<\epsilon.\qedhere
\end{align*}
\end{proof}

The algorithm need not be told that there is no noise, since it sees $q_*=0$. Each draw of the sampler costs $O(d+k)$ operations.

\section{Learning with noise}
\label{sec:sampling}

Throughout this section $\sigma>0$. We construct the remaining subroutines \textsf{LearnWindow} and \textsf{Draw} and prove that the resulting sampler is accurate.

A good cover (\cref{def:good-cover}) tells us where the heavy slopes are, up to a multiple of $\sigma$. This does not yet describe the mixture. We do not know the weights, several heavy slopes may share a center, and the slopes that are not heavy may lie anywhere. We therefore estimate the conditional density of the \emph{whole} mixture around each center.

Let $\alpha=\epsilon/(32k)$, and suppose that \textsf{CoverSlopes} has returned a good cover $\mathcal C$ with $q_*>0$. We fix any such outcome, and use fresh examples and fresh randomness from now on. Let $b_0$ be the unit of \cref{lem:scale}, and let $\overline{\mathcal C}$ be the list of the rescaled centers $z/b_0$ with $z\in\mathcal C$, in a fixed order. In this section $c$ always denotes a rescaled center.

\begin{proposition}[Guarantee for the sampler]
\label{prop:positive-noise}
Fix centers, scores and $b_0$ as above, and let $A_c=\textsf{LearnWindow}(c,b_0)$ for all $c\in\overline{\mathcal C}$. With probability at least $1-\delta/2$ over the randomness of these calls, the law of $\textsf{Draw}(\overline{\mathcal C},(A_c)_c,b_0)$ is within total variation distance $\epsilon$ of $\mathcal L$. The number of examples, the number of operations in training, the storage and the worst-case number of operations per draw are polynomial in $d$, $k$, $1/\epsilon$ and $\log(1/\delta)$.
\end{proposition}

The proof has three steps.
\begin{enumerate}
\item We fix the density that we learn and an interval, called a \emph{window}, around the prediction of each center (\cref{sec:windows}).
\item \textsf{LearnWindow} learns the density on one window from the moments of \cref{sec:moments} (\cref{sec:window-density}).
\item \textsf{Draw} splices the estimates of all windows and draws from the result by rejection (\cref{sec:splice}).
\end{enumerate}
Each estimate need only be accurate on its window. We still train on all examples and do not select them by their labels, so the design remains Gaussian.

\subsection{Windows around the centers}
\label{sec:windows}

By \cref{lem:scale}, the normalized label $y\coloneqq Y/b_0$ satisfies
\begin{align*}
y=\frac1{b_0}\beta_I^\top X+vZ,\qquad 1\leq v\leq F,
\end{align*}
and for every heavy slope $\beta_i$ there is a center $c\in\overline{\mathcal C}$ with $\norm{\beta_i/b_0-c}\leq H$. The numbers $F$ and $H$ are polynomial in $d$, $k$ and $1/\epsilon$. The algorithm knows them, but not $v$. We write $\varphi_\tau$ for the density of $\mathcal N(0,\tau^2)$. Given $X=x$, the normalized label has the density
\begin{align*}
p_x(y)\coloneqq\sum_iw_i\varphi_v\Bigl(y-\frac1{b_0}\beta_i^\top x\Bigr),\qquad
0\leq p_x(y)\leq\frac1{\sqrt{2\pi}v}<1.
\end{align*}
Since the law of $X$ is known, it suffices to estimate $p_x$ in $L_1$, on average over $x\sim\mathcal N(0,I_d)$.

\paragraph{A slightly noisier target.}
Our kernel has a positive bandwidth $a$, so it sees the label only after adding independent noise $\mathcal N(0,a^2)$. We therefore learn the law of this noisier label. Its conditional density is
\begin{align}
\widetilde p_x\coloneqq p_x*\varphi_a,\qquad a\coloneqq\frac\epsilon{100}.
\label{eq:smoothed-density}
\end{align}
This is again a mixture of the same form, with noise variance $v^2+a^2$. It is close to $p_x$ in $L_1$ over the whole line. A shift by $s$ changes $p_x$ by at most $\abs s\int\abs{p_x'}$ in $L_1$, and $\int\abs{\varphi_v'}=2\varphi_v(0)\leq\sqrt{2/\pi}$. Averaging over the shift $s=aZ$ gives, for every $x$,
\begin{align*}
\int_\R\abs{\widetilde p_x(y)-p_x(y)}\,dy\leq\sqrt{\frac2\pi}\;a\,\E\abs Z=\frac{2a}\pi\leq a.
\end{align*}
We pay this cost once, however many windows we use below. In particular $a$ need not depend on $k$ or on the length of a window.

\paragraph{The windows.}
At a design vector $x$, the center $c$ predicts the label $c^\top x$. We use the estimate of $c$ only near this prediction.

\begin{definition}[Windows]
\label{def:windows}
The \emph{window} of the center $c$ at the design vector $x$ is $\mathcal W_c(x)$, and $\mathcal U(x)$ is the union of all windows, where
\begin{align*}
W\coloneqq\frac{100(H+F+1)}\epsilon,\qquad
\mathcal W_c(x)\coloneqq\bigl[c^\top x-W,\,c^\top x+W\bigr],\qquad
\mathcal U(x)\coloneqq\bigcup_{c\in\overline{\mathcal C}}\mathcal W_c(x).
\end{align*}
\end{definition}

It suffices to learn the density on each window, since a label is unlikely to lie outside all of them.

\begin{claim}[Labels outside the windows]
\label{lem:window-mass}
We have $\Pr[y\notin\mathcal U(X)]\leq k\alpha+\epsilon/100$.
\end{claim}

\begin{proof}
The slopes that are not heavy have total mass at most $k\alpha$. If $\beta_i$ is heavy, choose $c\in\overline{\mathcal C}$ with $\norm{\beta_i/b_0-c}\leq H$. For an example that comes from $\beta_i$, the residual $y-c^\top X$ is a centered Gaussian of variance $\norm{\beta_i/b_0-c}^2+v^2\leq H^2+F^2$. Chebyshev's inequality gives
\begin{align*}
\Pr\bigl[y\notin\mathcal W_c(X)\mid I=i\bigr]&\leq\frac{H^2+F^2}{W^2}\leq\frac{\epsilon^2}{10^4}\leq\frac\epsilon{100}.\qedhere
\end{align*}
\end{proof}

Fix a center $c\in\overline{\mathcal C}$ until the end of \cref{sec:window-density}. In the residual coordinate $z=y-c^\top x$ its window is $[-W,W]$, and the density to be estimated there is
\begin{align*}
\psi_{c,x}(z)\coloneqq\widetilde p_x(c^\top x+z)=\sum_iw_i\varphi_{\sqrt{v^2+a^2}}(z-\theta_i^\top x),\qquad
\theta_i\coloneqq\frac{\beta_i}{b_0}-c.
\end{align*}

\subsection{\textsf{LearnWindow}: a Gaussian coordinate for the label}
\label{sec:window-density}

We want to learn the function $(x,z)\mapsto\psi_{c,x}(z)$ for $z\in[-W,W]$. At a fixed $z$ we could give weight $\exp(-(y-c^\top X-z)^2/(2a^2))$ to an example. This would tell us about the density near $z$, but it would also put an intercept $-z$ in the regression. Instead we draw one extra standard Gaussian $g$ and take $z=Wg$. The intercept becomes a slope, and one expansion will serve the whole window.

More precisely, from each fresh example form
\begin{align}
G=(X,g),\qquad U=y-c^\top X-Wg,\qquad g\sim\mathcal N(0,1)
\label{eq:augmented-window}
\end{align}
with $g$ independent of the example. This is a regression in dimension $d+1$ with slopes $b_i=(\theta_i,-W)$ and noise level $v$. Take $r=1$ and the bandwidth $a$ of \eqref{eq:smoothed-density}. The inequality $S_i\geq r$ follows from $\norm{b_i}\geq W\geq1$ and does not require any upper bound on the slopes.

For $r=1$ the kernel of \cref{lem:kernel} is $\frac1a\exp(-U^2/(2a^2))=\sqrt{2\pi}\,\varphi_a(U)$. Integrating it over the label is therefore a convolution with $\varphi_a$, and gives the target density times $\sqrt{2\pi}$:
\begin{align*}
f_c(x,g)&\coloneqq\E\left[\frac1a\exp\left(-\frac{U^2}{2a^2}\right)\,\middle|\,G=(x,g)\right]\\
&=\sqrt{2\pi}\int_\R p_x(y)\,\varphi_a(y-c^\top x-Wg)\,dy\\
&=\sqrt{2\pi}\,\widetilde p_x(c^\top x+Wg)=\sqrt{2\pi}\,\psi_{c,x}(Wg).
\end{align*}
In particular $0\leq f_c\leq1$, since $v\geq1$.

A long slope can make $f_c$ change quickly with $x$. It also makes the kernel small on average. The factor $1/S_i$ in the moment weight measures precisely this second effect.

\begin{lemma}[Uniform truncation]
\label{lem:kernel-tail}
For \eqref{eq:augmented-window} with $v\geq1$, $r=1$, $0<a\leq1$ and $W\geq1$, and every integer $J\geq1$,
\begin{align*}
\left\|f_c-\sum_{j=0}^J h_{2j}(0)\,p_{M_{2j}}\right\|_{L_2(G)}\leq J^{-1/4}.
\end{align*}
\end{lemma}

\begin{proof}
Fix one component $i$, without its mixing weight. By \cref{lem:kernel,lem:hermite}, its terms are orthogonal, and the term of degree $2j$ has squared norm $h_{2j}(0)^2\norm{u_i}^{4j}/S_i^2$. For $j>J$ we have $h_{2j}(0)^2\leq1/\sqrt J$ by \cref{fact:hermite-zero}. Summing the geometric series bounds the squared norm of the tail by
\begin{align*}
\frac1{S_i^2}\sum_{j>J} h_{2j}(0)^2\norm{u_i}^{4j}
\leq\frac1{\sqrt J\,S_i^2(1-\norm{u_i}^4)}
\leq\frac1{\sqrt J\,S_i^2(1-\norm{u_i}^2)}
=\frac1{\sqrt J\,(v^2+a^2)}\leq\frac1{\sqrt J}.
\end{align*}
Take square roots and average with the weights $w_i$.
\end{proof}

We need an integrated error of at most $\zeta$ on one window. Set
\begin{align}
\zeta\coloneqq\frac{\epsilon}{100k},\qquad \mu\coloneqq\frac{\zeta}{4W},\qquad
J\coloneqq\lceil\mu^{-4}\rceil,\qquad \eta\coloneqq\frac{\mu^2}{2}.
\label{eq:window-parameters}
\end{align}
Here $\mu$ is the $L_2$ accuracy that we need at a Gaussian query. The cutoff makes the tail at most $\mu$ in $L_2$. Accuracy $\eta$ suffices for each tensor, because \cref{fact:hermite-zero} gives
\begin{align*}
\sum_{j=0}^J h_{2j}(0)^2\leq\sum_{j=0}^J(j+1)^{-1/2}
\leq2\sqrt{J+1}\leq4/\mu^2.
\end{align*}
Thus the errors in the retained degrees will also cost at most $\mu$ in $L_2$ if we add their squares.

\Cref{alg:window} is one run of \textsf{EstimateMoment} on the pairs \eqref{eq:augmented-window}, except that it reads out every even order up to $2J$ and not only the last one. Put $D=d+1$ and $T=2J$, and take $r=1$, the bandwidth $a$ of \eqref{eq:smoothed-density} and the error $\eta$ above. The numbers $\theta,\xi,q$ of \cref{sec:recursion} are computed from these values. There are at most $T(Dk)^2$ tests for selection, $Jk$ for the readouts and one for $M_0$. With a failure budget $\gamma=\delta/(2k)$ for the window, each of them gets
\begin{align*}
\gamma'=\frac{\gamma}{T(Dk)^2+Jk+1}.
\end{align*}
The run gives estimates $\widehat M_{2j}$ of $M_{2j}$ for $0\leq j\leq J$. From them we form the acceptance probability, with $[x]_0^1=\min\{1,\max\{0,x\}\}$,
\begin{align}
A_c(x,z)&\coloneqq\left[\sum_{j=0}^J h_{2j}(0)\,p_{\widehat M_{2j}}(x,z/W)\right]_0^1.
\label{eq:window-estimate}
\end{align}

\begin{algorithm}[!htb]
\caption{\textsf{LearnWindow}$(c,b_0)$}
\label{alg:window}
\begin{algorithmic}
\Require rescaled center $c$ and unit $b_0$
\Ensure the acceptance probability $A_c$ of \eqref{eq:window-estimate}
\end{algorithmic}
\begin{enumerate}
\item Form all pairs $(G,U)$ below from fresh examples by \eqref{eq:augmented-window}. Start with the frame $\Phi_0=[1]$ of degree zero.
\item \textbf{For} $n=1,\ldots,T$:
\begin{enumerate}
\item Compute $\Phi_n$ from $\Phi_{n-1}$ as in step~\ref{step:recursion} of \cref{alg:moment}.
\item \textbf{If} $n$ is even, let $\widehat y$ be the vector of estimates from $\textsf{Measure}(\{\text{columns of }\Phi_n\},\eta/(2k),\gamma')$, and store the train of $\widehat M_n\coloneqq\Phi_n\widehat y$. The next degree uses $\Phi_n$, not the readout.
\end{enumerate}
\item Let $\widehat M_0$ be the output of $\textsf{Measure}(\{1\},\eta,\gamma')$. Its target is $M_0=\sum_i\omega_i$, the mean of the kernel weight.
\item Return the function $A_c$ given by $\widehat M_0,\widehat M_2,\ldots,\widehat M_{2J}$.
\end{enumerate}
\end{algorithm}

For the analysis we compare
\begin{align*}
\widehat\psi_c(x,z)\coloneqq\frac{A_c(x,z)}{\sqrt{2\pi}}
\end{align*}
with the density. Every window has the same factor $\sqrt{2\pi}$, so the sampler never has to compute it.

\begin{proposition}[Guarantee for \textsf{LearnWindow}]
\label{lem:window}
Let $v\geq1$, $W\geq1$, and take the parameters of \eqref{eq:window-parameters}. With probability at least $1-\delta/(2k)$, the estimates for this window satisfy
\begin{align*}
\norm{\widehat M_{2j}-M_{2j}}\leq\eta\qquad(0\leq j\leq J).
\end{align*}
For any fixed estimates satisfying these bounds, the function $\widehat\psi_c=A_c/\sqrt{2\pi}$ satisfies
\begin{align*}
\E_X\int_{-W}^W\abs{\widehat\psi_c(X,z)-\psi_{c,X}(z)}\,dz\leq\zeta.
\end{align*}
\end{proposition}

\begin{proof}
\emph{The tensors.} By \cref{lem:scalar} and a union bound, all scalar tests meet their tolerances except with probability $\gamma$. On this event the deficit bound of \cref{lem:frame-accuracy} holds at every degree. Each readout uses at most $k$ entries at tolerance $\eta/(2k)$, so \cref{lem:readout} gives, for every positive even $n\leq T$,
\begin{align*}
\norm{\widehat M_n-M_n}^2\leq\eta^2/4+\Delta(\Phi_n)
\leq\eta^2/4+5T\theta<\eta^2.
\end{align*}
Here $\theta=\eta^2/(64T)$ is fixed for the entire recursion.

\emph{The error at a Gaussian query.} Fix the estimates and write $P_c$ for the polynomial before clipping in \eqref{eq:window-estimate}. At a fresh query $z=Wg$, the errors of different degrees and the omitted tail are orthogonal by \cref{lem:hermite}. Hence \cref{lem:kernel-tail} gives
\begin{align*}
\norm{P_c(X,Wg)-f_c(X,g)}_{L_2}^2
&\leq\sum_{j=0}^J h_{2j}(0)^2\norm{\widehat M_{2j}-M_{2j}}^2+J^{-1/2}\\
&\leq 4\eta^2/\mu^2+\mu^2=2\mu^2.
\end{align*}
Clipping cannot increase the error since $0\leq f_c\leq1$. Since $f_c(X,g)=\sqrt{2\pi}\,\psi_{c,X}(Wg)$, dividing by $\sqrt{2\pi}$ gives
\begin{align*}
\norm{\widehat\psi_c(X,Wg)-\psi_{c,X}(Wg)}_{L_2(X,g)}
\leq\frac{\sqrt2\,\mu}{\sqrt{2\pi}}\leq\mu.
\end{align*}

\emph{The error on the window.} To pass from a random query to the whole window, put $z=Wg$. On $[-1,1]$ we have $\varphi_1(g)\geq\varphi_1(1)>1/5$. Thus for any error function $e$, Cauchy--Schwarz gives
\begin{align*}
\E_X\int_{-W}^W\abs{e(X,z)}\,dz
&\leq W\left(\int_{-1}^1\frac{dg}{\varphi_1(g)}\right)^{1/2}\norm{e(X,Wg)}_{L_2(X,g)}\\
&\leq4W\norm{e(X,Wg)}_{L_2(X,g)}.
\end{align*}
Hence the integrated error is at most $4W\mu=\zeta$.
\end{proof}

\subsection{\textsf{Draw}: splicing and rejection}
\label{sec:splice}

If several windows contain a label, we use the estimate of the first one. \textsf{Draw} (\cref{alg:draw}) chooses a window uniformly, draws a uniform label in that window and rejects it if an earlier window contains it. Every label in the union can then be accepted through just one window. No normalization or sorting of the intervals is needed.

\begin{algorithm}[!htb]
\caption{\textsf{Draw}$(\overline{\mathcal C},(A_c)_c,b_0)$}
\label{alg:draw}
\begin{algorithmic}
\Require rescaled centers $\overline{\mathcal C}$ in order, acceptance rules $(A_c)_c$ and unit $b_0$ from \textsf{LearnMLR}
\Ensure a pair $(X,Y')$ in the original units
\end{algorithmic}
\begin{enumerate}
\item Draw $X\sim\mathcal N(0,I_d)$.
\item \textbf{Repeat} at most $N_{\mathrm{try}}\coloneqq\lceil2kW\,\ell(8/\epsilon)\rceil$ times, with the same $X$:
\begin{enumerate}
\item \emph{Propose.} Draw $c\sim\mathrm{Unif}(\overline{\mathcal C})$ and $u\sim\mathrm{Unif}[0,1]$. Let $z=W(2u-1)$ and $y=c^\top X+z$.
\item \textbf{If} $y\in\mathcal W_{c'}(X)$ for some $c'$ preceding $c$, reject $y$ and go to the next trial.
\item \emph{Accept.} Draw $V\sim\mathrm{Unif}[0,1]$. \textbf{If} $V<A_c(X,z)$, return $(X,b_0y)$.
\end{enumerate}
\item \textbf{If} no trial has returned a pair, return $(X,0)$.
\end{enumerate}
\end{algorithm}

To analyze \textsf{Draw}, we write its accepted labels as draws from one spliced density. For $y\in\mathcal U(x)$ let $c(x,y)$ be the first center in the order of $\overline{\mathcal C}$ with $y\in\mathcal W_c(x)$, and define
\begin{align*}
g_x(y)\coloneqq
\begin{cases}
\widehat\psi_c(x,y-c^\top x)\quad\text{for }c=c(x,y)&(y\in\mathcal U(x)),\\
0&(y\notin\mathcal U(x)).
\end{cases}
\end{align*}
Any other rule for the overlaps would do as well, because all $\widehat\psi_c$ estimate the same density $\widetilde p_x$. Let $e_x\coloneqq\int_\R\abs{g_x(y)-p_x(y)}\,dy$ be the error at the design vector $x$.

For fixed $X=x$, only the first window containing $y$ can return it, and the acceptance probability there is $\sqrt{2\pi}\,g_x(y)$. Thus one trial returns a label in $dy$ with probability
\begin{align*}
\frac{g_x(y)}C\,dy,\qquad C=\frac{2\abs{\overline{\mathcal C}}W}{\sqrt{2\pi}}.
\end{align*}
We call $g_x/C$ the \emph{subdensity} of the trial. Its integral is the probability of acceptance, which could be zero at some $x$.

The error of \textsf{Draw} has two parts: the error $e_X$ of the estimate (\cref{lem:splice}) and the cost of stopping after $N_{\mathrm{try}}$ trials (\cref{lem:capped-rejection}).

\begin{lemma}[Error of the spliced estimate]
\label{lem:splice}
With probability at least $1-\delta/2$ over the training in this section, $\E_Xe_X<\epsilon/8$.
\end{lemma}

\begin{proof}
By a union bound over at most $k$ centers, the conclusion of \cref{lem:window} holds for all of them with probability at least $1-\delta/2$. Recall that $\psi_{c,X}(z)=\widetilde p_X(c^\top X+z)$ is the density of the noisier label. At a label in $\mathcal U(x)$, the value of $g_x$ is the estimate of a single center whose window contains the label. Outside $\mathcal U(x)$ it is zero, and the error is $p_x$. Inside we compare with $\widetilde p_x$ and use $\int\abs{\widetilde p_x-p_x}\leq a$ once for the whole union. We get
\begin{align*}
\E_Xe_X&\leq\sum_{c\in\overline{\mathcal C}}\E_X\int_{-W}^W\bigl\lvert\widehat\psi_c(X,z)-\psi_{c,X}(z)\bigr\rvert\,dz
+\E_X\int_{\mathcal U(X)}\abs{\widetilde p_X-p_X}\,dy+\Pr\bigl[y\notin\mathcal U(X)\bigr]\\
&\leq k\zeta+a+k\alpha+\frac\epsilon{100}=\Bigl(\frac1{100}+\frac1{100}+\frac1{32}+\frac1{100}\Bigr)\epsilon<\frac\epsilon8,
\end{align*}
where the last probability is bounded by \cref{lem:window-mass}.
\end{proof}

\begin{fact}[Rejection with a cap]
\label{lem:capped-rejection}
Let $p$ be a probability density, $C\geq1$ and $g\geq0$ with $\int g\leq C$. Run independent trials, each returning a point with subdensity $g/C$ and otherwise failing. Let $P_n$ be the law of the first success in $n$ trials, with an independent draw from a fixed fallback law if all fail. Then
\begin{align*}
\TV(P_n,p)\leq\int\abs{g-p}+e^{-n/C}.
\end{align*}
\end{fact}

\begin{proof}
An ideal trial returns a draw from $p$ with probability $1/C$ and otherwise fails. Including failure as one extra outcome, the TV distance between a real and an ideal trial is
\begin{align*}
\frac{1}{2C}\left(\int\abs{g-p}+\left|\int(g-p)\right|\right)
\leq\frac1C\int\abs{g-p}.
\end{align*}
Replace the trials by ideal ones from first to last. Replacing trial $j$ matters only if all $j-1$ preceding ideal trials failed. The remaining trials and the fallback are the same in both experiments. Hence the total change in TV is at most
\begin{align*}
\sum_{j=1}^n(1-1/C)^{j-1}\frac1C\int\abs{g-p}\leq\int\abs{g-p}.
\end{align*}
The ideal sampler returns a draw from $p$ unless all trials fail, an event of probability $(1-1/C)^n\leq e^{-n/C}$.
\end{proof}

\begin{proof}[Proof of \cref{prop:positive-noise}]
\emph{Accuracy.} Given $X=x$, apply \cref{lem:capped-rejection} with $p=p_x$, $g=g_x$ and $C=2\abs{\overline{\mathcal C}}W/\sqrt{2\pi}$. Since $W\geq100$, we have $1\leq C\leq2kW$. Also $g_x\leq1/\sqrt{2\pi}$, because $A_c\leq1$, and $\mathcal U(x)$ has length at most $2\abs{\overline{\mathcal C}}W$. Hence $\int g_x\leq C$, as the fact requires. The number $N_{\mathrm{try}}$ of trials gives $e^{-N_{\mathrm{try}}/C}\leq\epsilon/8$. Since the sampler and the target have the same design, averaging the conditional bound gives a joint total variation distance at most
\begin{align*}
\E_X e_X+\epsilon/8<\epsilon/4
\end{align*}
on the event of \cref{lem:splice}. Multiplying labels by $b_0$ preserves this distance.

\emph{Cost.} We call \textsf{LearnWindow} at most $k$ times, with $D=d+1$, $T=2J$ and $\kappa=1/a$. By \cref{thm:cover}, $H_0$ is polynomial in $d,k,1/\epsilon$. Hence so are $F=8(H_0+1)/\alpha$, $H=H_0F$ and $W$, and then also $1/a$, $J$, $1/\eta$ and $N_{\mathrm{try}}$. Each call stores $J$ readouts of rank at most $q$ and a scalar. The test count, \cref{lem:scalar} and the resource bounds in the proof of \cref{prop:tower}, now with $J$ readouts, give polynomial training and storage costs. After $X$ is drawn, each trial checks at most $k$ windows and evaluates at most $J$ trains by \cref{lem:train-use}. Even if the cover fails, $b_0$ on this branch is positive and the ratios, dimensions and loop bounds are unchanged. The cost bound therefore still holds, including when the true noise is zero.
\end{proof}

\section{Proof of the main theorem}
\label{sec:main-proof}

\begin{proof}[Proof of \cref{thm:main}]
\textsf{LearnMLR} (\cref{alg:learn}) first runs \textsf{CoverSlopes} with $\alpha=\epsilon/(32k)$. Since $\alpha\leq1/k$, at least one slope is heavy. By \cref{thm:cover}, it returns a good cover with probability at least $1-\delta/2$.

Fix any such output. By \cref{lem:scale}, we have $q_*=0$ exactly when $\sigma=0$. In this case \cref{lem:noiseless} gives the required sampler. Otherwise \cref{prop:positive-noise} gives the same guarantee for \cref{alg:draw}. Both branches use fresh examples, so the conditional failure probability is at most $\delta/2$ in either case. Adding the probability of a bad cover gives total failure probability at most $\delta$.

\emph{Resources.} With $1/\alpha=32k/\epsilon$, \cref{thm:cover} gives the required polynomial bound for the first stage. In the noiseless case the additional sample and operation counts are
\begin{align*}
N_0=O\bigl(k^2\epsilon^{-2}\log(k/\delta)\bigr)\qquad\text{and}\qquad O(dkN_0),
\end{align*}
and a draw costs $O(d+k)$ operations. In the positive-noise case we use \cref{prop:positive-noise}. All loops and lists have bounds fixed before training. They hold even if an estimate fails. If an operation is then undefined, the learner returns the fixed sampler $(X,0)$.
\end{proof}

\section*{AI disclosure and background}

Our moment estimator builds on our earlier work on learning positive sums
of ReLUs.\footnote{We submitted \emph{Fully Polynomial Learning of Positive ReLU Sums} to ICLR~2027 on September~9, 2026 and later withdrew it. \citeurl{cqw26relu}{https://openreview.net/forum?id=5Snb3vwZsu}}
That work already stored tests as trains in the coordinates of \cref{def:counts}
and used the product rule of \cref{lem:products}. It selected at most $k$ tests from
an estimated second moment matrix, controlled a weighted average loss and compressed
after each step. It combined two degrees of about half the size, kept orthonormal bases
and rounded the tensors in norm. Here we raise the degree by one, and the compression
only has to nearly preserve the inner products with powers (\cref{lem:sweep}). It can
destroy orthonormality, so we track the average loss for contractions (\cref{def:frame}).
The weighted tests of \cref{sec:moments} handle the unknown noise.

We used GPT~6.3 Astra (OpenAI) and Claude Opus~5.6 (Anthropic) to develop
the algorithm and proofs and to draft and revise the paper. We used
Claude Fable~5.2 (Anthropic) to check proofs, and GPT~6.2 Astra and
Claude Opus~5.5 earlier in the project.

The authors revised the exposition and take full responsibility for the
contents of this paper.

\PaperPrintBibliography

\appendix
\addtocontents{toc}{\protect\setcounter{tocdepth}{1}}
\section{Finite precision}
\label{sec:bits}

\Cref{thm:main} assumes that we observe real numbers and compute with them exactly. This appendix shows that finitely many digits suffice, and proves \cref{thm:bits}. Put $R=2^B$ and $m=2^{-B}$, so that $\norm{\beta_i}\leq R$ and $m\leq\sigma\leq R$. The proof has two parts.
\begin{itemize}
\item \emph{Observation.} We need about $2B$ binary digits after the point in each coordinate. In \cref{sec:bits-lower} we show that fewer do not suffice. In \cref{sec:bits-cells} we show that we can replace all further digits by fair coin flips, since this hardly changes the law of the sample (\cref{lem:cells}).
\item \emph{Computation.} With the extra digits filled in, we run the algorithm of \cref{thm:main} on a very fine grid. Apart from a few range checks the algorithm stays the same. We only have to say where it rounds, and to check that rounding does no harm and that all numbers remain short (\cref{sec:bits-arithmetic,sec:bits-learner}).
\end{itemize}

For $s>0$, write $\lfloor v\rfloor_s$ for coordinatewise rounding down to a multiple of $s$. The \emph{$s$-cell} of $v$ is the half-open cube of side $s$ with this lower corner. All grid steps are powers of two. As before, $\ell(x)=\lceil\log_2x\rceil$. In this appendix $\poly$ without arguments stands for a polynomial in $d,k,1/\epsilon,\log(1/\delta)$.

\subsection{Necessary precision}
\label{sec:bits-lower}

\begin{proof}[Proof of the lower bound in \cref{thm:bits}]
We use Le Cam's two-point argument.

\emph{Two models.} Consider $Y=RX+\sigma Z$ with $\sigma=m$ or $2m$. The probabilities of $\abs{Y-RX}\leq m$ in the two models differ by
\begin{align*}
\Pr[\abs Z\leq1]-\Pr[\abs Z\leq1/2]
=2\int_{1/2}^1\varphi_1(u)\,du\geq\varphi_1(1)>1/5.
\end{align*}
The TV balls of radius $1/10$ around the two joint laws are therefore disjoint. A successful learner must output a law in the first ball with probability at least $2/3$ in the first model and at most $1/3$ in the second.

\emph{One observation.} Let $\Delta=2^{-p}$. The learner sees the $\Delta$-cell $I$ of $X$ and the exact value of $Y/R$. Conditional on $Z$, this value is
\begin{align*}
X+\frac mR Z\qquad\text{or}\qquad X+\frac{2m}R Z.
\end{align*}
For a fixed cell $I$, the two subdensities are translates of $\varphi_1\1_I$ at distance $s=m\abs Z/R$. Since $I$ lies on one side of zero, $\varphi_1$ is monotone on it, and the translation loses mass at most $s\sup_I\varphi_1$. On each side of zero, the supremum on every cell but the first is at most the average on the preceding cell, counting outwards from zero. Thus the TV distance for one observation is at most
\begin{align*}
\E[s]\sum_I\sup_I\varphi_1
&\leq \frac mR\left(2\varphi_1(0)+\frac1\Delta\right)
\leq 2^{p+1-2B},
\end{align*}
since $\E\abs Z<1$, $2\varphi_1(0)<1$ and $p\geq0$.

\emph{All observations.} Replacing one observation at a time, the output probabilities in the two models differ by at most $N2^{p+1-2B}$. This must be at least $1/3$, which gives $p\geq2B-\log_2(6N)$.
\end{proof}

\subsection{Sufficient precision}
\label{sec:bits-cells}

Let $N$ be the number of examples, and set
\begin{align*}
L_* = d+\frac{1+\sqrt d\,R}{m},\qquad
p=\lceil\log_2(16L_*\sqrt N)\rceil,\qquad \Delta=2^{-p}.
\end{align*}
We observe the $\Delta$-cells of the examples. If the learner asks for a finer step $h$, we append $\log_2(\Delta/h)$ fair bits to each coordinate. The learner then sees exactly the $h$-cells of examples from the law $\mathcal L_\Delta$ that has the same mass as $\mathcal L$ on every $\Delta$-cell and constant density on it. The next lemma compares the two laws for the whole sample. It holds for every $h$.

\begin{lemma}[Filling in digits]
\label{lem:cells}
We have $\chi^2(\mathcal L_\Delta\Vert\mathcal L)\leq 2e^3\varrho^2$ for $\varrho=\Delta L_*\leq1/(16\sqrt N)$. Any event on $N$ independent examples and independent coins with probability at most $\delta^2/8$ under $\mathcal L$ has probability at most $\delta/2$ under $\mathcal L_\Delta$.
\end{lemma}

\begin{proof}
\emph{One observation.} Write $f=\sum_i w_i f_i$ for the density of $\mathcal L$ and $g$ for that of $\mathcal L_\Delta$. Draw $V=(X,Y)$ from the mixture with component index $I$, and $V'$ uniformly in the $\Delta$-cell of $V$. The ratio $r=f_I(V')/f_I(V)$ satisfies
\begin{align*}
\E[r\mid V]=\sum_i\frac{w_if_i(V)}{f(V)}
  \frac{\E[f_i(V')\mid V]}{f_i(V)}=\frac{g(V)}{f(V)}.
\end{align*}
Hence $\chi^2(\mathcal L_\Delta\Vert\mathcal L)\leq\E[(r-1)^2]$ by Jensen's inequality.

In the coordinates $U=(X,(Y-\beta_I^\top X)/\sigma)$ the component is standard Gaussian. Moving from $V$ to $V'$ changes these coordinates by at most
\begin{align*}
b_1=\dots=b_d=\Delta,\qquad b_{d+1}=\Delta(1+\sqrt d\,R)/m,\qquad \sum_j b_j=\varrho.
\end{align*}
The Gaussian density formula gives
$\abs{\log r}\leq\sum_j b_j(\abs{U_j}+1/2)$, since $b_j\leq1$.
By convexity, placing weight $1-\varrho$ at zero,
\begin{align*}
\abs{r-1}\leq e^{\abs{\log r}}-1
\leq\sum_j b_j\bigl(e^{\abs{U_j}+1/2}-1\bigr).
\end{align*}
Each term in parentheses has $L_2$ norm at most $\sqrt{2e^3}$, since $\E e^{2\abs{U_j}}\leq2e^2$. The triangle inequality gives $\sqrt{\chi^2(\mathcal L_\Delta\Vert\mathcal L)}\leq\varrho\sqrt{2e^3}$.

\emph{All observations.} Let $Q$ be the product of the $N$ likelihood ratios $g(V_i)/f(V_i)$. By independence,
\begin{align*}
\E_{\mathcal L}Q^2=\bigl(1+\chi^2(\mathcal L_\Delta\Vert\mathcal L)\bigr)^N\leq\exp(2e^3N\varrho^2)<2.
\end{align*}
For an event $\mathcal F$ with $\Pr_{\mathcal L}[\mathcal F]\leq\delta^2/8$, Cauchy--Schwarz gives
\begin{align*}
\Pr_{\mathcal L_\Delta}[\mathcal F]&=\E_{\mathcal L}[Q\1_{\mathcal F}]
\leq\sqrt{2\Pr_{\mathcal L}[\mathcal F]}\leq\delta/2.\qedhere
\end{align*}
\end{proof}

It remains to learn from cells whose step $h$ we may choose as small as we like.

\begin{proposition}[Learning from fine cells]
\label{lem:bits-cost}
There are $N=\poly$ independent of $B$, a step $h\leq\Delta$ with at most $(B+1)\poly$ fractional bits, a power of two $A_0$ with $\log_2A_0=O(\log(2dk/\epsilon)+\log\log(4/\delta))$ and a learner with the following property. The learner receives the $h$-cells of $N$ independent examples from $\mathcal L$ and stops if a coordinate lies outside $[-2RA_0,2RA_0)$. With probability at least $1-\delta^2/8$ it returns a sampler of $\Delta$-cells whose law, filled uniformly within each cell, is within TV distance $\epsilon$ of $\mathcal L$. On every run, training, storage and each draw cost a number of bits and bit operations polynomial in $B$, $d$, $k$, $1/\epsilon$ and $\log(1/\delta)$.
\end{proposition}

\begin{proof}[Proof of the upper bound in \cref{thm:bits}]
\label{sec:bits-proof}
Observe the $\Delta$-cells, append fair bits down to the step $h$ of \cref{lem:bits-cost}, and run its learner (\cref{sec:bits-learner}). Let $\mathcal F$ be the event that the learner does not return a sampler as described there. This event depends only on the $h$-cells and the coins of the learner. It has probability at most $\delta^2/8$ under $\mathcal L$, hence at most $\delta/2$ under $\mathcal L_\Delta$ by \cref{lem:cells}.

The box can be checked on the observed cells, since its endpoints are multiples of $\Delta$. Since $L_*\leq3dR^2$ and $N=\poly$, the number of digits after the point is
\begin{align*}
p\leq2B+1+\log_2(48d\sqrt N)=2B+O\bigl(\log(2dk/\epsilon)+\log\log(4/\delta)\bigr).
\end{align*}
Before the point, $B+1+\log_2A_0$ digits and a sign suffice.
\end{proof}

\subsection{Three computations with finitely many digits}
\label{sec:bits-arithmetic}

To prove \cref{lem:bits-cost} we need to draw normal variables, to store the frames of the moment recursion, and to evaluate the statistics.

\begin{fact}[Normal variables]
\label{lem:bits-normal}
Let $0<\lambda\leq1/2$, let $A_0$ be a power of two with $A_0\geq2\ell(8/\lambda)$, and let $g$ be standard normal. For every step $h\leq1$ we can draw a multiple of $h$ in $[-A_0,A_0)$ whose law is within TV distance $\lambda$ of that of $\lfloor g\rfloor_h$. The cost is polynomial in $A_0$ and $\log(1/h)$.
\end{fact}

\begin{proof}
We may assume $h\leq\lambda/(8A_0)$, since otherwise we draw on a finer grid and round down. Propose a uniform grid point $u\in[-A_0,A_0)$ and accept it with a dyadic probability within $\lambda/(8A_0)$ of $e^{-u^2/2}$. A Taylor polynomial of degree $O(A_0^2)$ gives this probability. After $A_0\,\ell(4/\lambda)$ failures return zero.

Fill the cells uniformly. One trial then has a subdensity $\psi/C$ with $C=2A_0/\sqrt{2\pi}$, where $\psi$ differs from $\varphi_1$ by at most $\lambda/(4A_0)$ on $[-A_0,A_0)$, because $e^{-u^2/2}$ is $1$-Lipschitz. The normal mass outside is at most $2e^{-A_0^2/2}\leq\lambda/4$. By \cref{lem:capped-rejection} the total error is at most $\lambda/2+\lambda/4+\lambda/4=\lambda$.
\end{proof}

When we pass from one frame to the next in the moment recursion, only the weights $\sqrt{a_i/n}$ in the lift are irrational (\cref{sec:frame-trains}). We round them down.

\begin{lemma}[Rounded lift]
\label{lem:storage}
Let $\Phi$ be a frame of degree $n-1$. For $0\leq t\leq n$ let $r_t\geq0$ satisfy $\sqrt{t/n}-\theta/\sqrt D\leq r_t\leq\sqrt{t/n}$. The tensors with count coordinates
\begin{align*}
A_{c,i}(a)=r_{a_i}\,\Phi^{(c)}(a-e_i)\qquad(1\leq i\leq D),
\end{align*}
taken to be zero if $a_i=0$, are the columns of a frame $A$ of degree $n$ with $\norm{A-\Phi^\uparrow}_{\op}\leq\theta$.

If every lift in the moment recursion uses the largest such $r_t$ in $2^{-b}\mathbb Z$, where $b=\ell(\sqrt D/\theta)$, then all stored cores have entries of magnitude at most one and bit length polynomial in $D,k,T,1/\eta$.
\end{lemma}

\begin{proof}
\emph{Accuracy.} The lift has the entries $\Phi^\uparrow_{c,i}(a)=\sqrt{a_i/n}\,\Phi^{(c)}(a-e_i)$. Let $y$ consist of coefficient vectors $y_1,\ldots,y_D$ for the $D$ groups of columns, and put $f_i=\Phi y_i$. For $\abs a=n$, Cauchy--Schwarz gives
\begin{align*}
(Ay)(a)^2=\Bigl(\sum_ir_{a_i}f_i(a-e_i)\Bigr)^2
\leq\sum_i\frac{a_i}n\sum_if_i(a-e_i)^2=\sum_if_i(a-e_i)^2.
\end{align*}
Summing over $a$ yields $\norm{Ay}^2\leq\sum_i\norm{\Phi y_i}^2\leq\norm y^2$. The same computation with the weights $\sqrt{a_i/n}-r_{a_i}$, whose squares sum to at most $\theta^2$, bounds the difference.

\emph{Storage.} After compression, every core but the first consists of blocks of a rotation $Q_j$ (\cref{clm:small-matrices}). By \cref{lem:rotation} the common denominators of $Q_j$ and $V$ have polynomial bit length, no matter which matrices we diagonalized. An entry of the new first core is a sum of products. Each product contains one entry of the old first core, one entry of $V$, one weight $r_t$, and for each $j\geq2$ at most one entry of the old $Q_j$ and one of the new $Q_j$. The common denominator of the first core thus gains a polynomial number of bits per degree, and there are $T$ degrees. The entries are at most one, because the rotations are orthogonal and the first core lists coordinates of projections of the vectors $E_c[a_1]$ in an orthonormal basis.
\end{proof}

A readout $\Phi_n\widehat y$ changes only the first core. We will round $\widehat y$ to polynomially many bits, so the bit length of this core remains polynomial. Its entries are at most $k$.

Finally we evaluate the statistic $\Psi_C$ of a test and the acceptance probability $A_{c/b_0}(x,z)$ of a window. Here $c$ is a center in the original units. The kernel in $\Psi_C$ has the argument
\begin{align*}
\frac{2L}{\hat t}(y-c^\top x)+\frac{2L^2}{\sqrt d}\sum_jx'_j\quad\text{in \textsf{Halve}},
\qquad
\frac{y-c^\top x}{ab_0}-\frac Wa g\quad\text{in \textsf{LearnWindow}}.
\end{align*}
The frames are stored as in \cref{lem:storage}, and $c$, $\hat t$ and $b_0$ are rationals with $(B+1)\poly$ bits. We say that the numbers are \emph{in range} if they satisfy the following bounds. The learner in \cref{sec:bits-learner} enforces them.
\begin{itemize}
\item \emph{Centers, pilots and unit.} We have $\abs{c_j}\leq R$, $\hat t\geq m$ and $m/F\leq b_0\leq R$. The learner projects its centers, skips smaller pilots and stops at any other unit.
\item \emph{Examples.} We have $\abs{x_j}\leq2RA_0$ and $\abs y\leq2RA_0$. The learner stops at any other example.
\item \emph{Auxiliary variables.} We have $\abs{x'_j}\leq A_0$ and $\abs g\leq A_0$ by \cref{lem:bits-normal}, and $\abs z\leq W$ in a window.
\end{itemize}

\begin{lemma}[Evaluating a statistic]
\label{lem:bits-evaluation}
There is a number $M=2^{(B+1)\poly}$, known in advance, with the following property. As long as the numbers are in range, $\Psi_C$ and $A_{c/b_0}$ change by at most $Mh$ if each of the inputs $x,y,x',g,z$ changes by at most $h\leq1$. For inputs in $h\mathbb Z$ we can compute them to within $h$ in time polynomial in $B,d,k,1/\epsilon,\log(1/\delta)$ and $\log(1/h)$.
\end{lemma}

\begin{proof}
\emph{Sensitivity.} By \cref{lem:train-use}, $p_C$ is a product of $D$ matrices of polynomial order. The entries of the $j$th matrix are polynomials in the $j$th coordinate, of polynomial degree and with coefficients at most $2^{\poly}$ (\cref{lem:storage,lem:products}). So $p_C$ and its partial derivatives are at most $2^{(B+1)\poly}$ as long as the numbers are in range.

The argument of the kernel is linear in the inputs, with coefficients of at most this size. The rational function that replaces the exponential in \cref{sec:one-coordinate} is $1$-Lipschitz with values in $[0,1]$. This proves the claim for $\Psi_C$. The function $A_{c/b_0}$ is a sum of polynomially many polynomials of the same kind, clipped to $[0,1]$. Clipping does not increase differences.

\medskip
\emph{Computation.} The formulas contain polynomially many constants $\sqrt u$ with $u$ rational. Before clipping, the bound on the derivatives also holds with respect to these constants, so we may replace them by rationals of polynomial bit length. The rest is exact arithmetic: a product of $D$ matrices with rational entries and a power of polynomial order.
\end{proof}

\subsection{Learning from fine cells}
\label{sec:bits-learner}

The learner of \cref{lem:bits-cost} is \cref{alg:learn} on the $h$-grid. There is no branch for zero noise. The learner stops if a coordinate of an example lies outside $[-2RA_0,2RA_0)$. Otherwise it replaces each example by the lower corner of its $h$-cell and runs three steps.
\begin{enumerate}
\item \emph{Cover.} Run \cref{alg:cover} with $\alpha=\epsilon/(32k)$ and with $\delta'=\delta^2/32$ in place of $\delta$. This gives centers $\mathcal C$ and scores.
\item \emph{Unit.} Compute $b_0=\min_{c\in\mathcal C}q_c/(2(H_0+1))$, and stop unless $m/F\leq b_0\leq R$.
\item \emph{Windows.} List the rescaled centers $z/b_0$, $z\in\mathcal C$, in a fixed order. For each $c$ in this list learn $A_c$ as in \cref{sec:window-density}, again with $\delta'$ in place of $\delta$.
\end{enumerate}
It returns the sampler that we describe before \cref{lem:bits-output}. If it stops early, it returns the sampler of the cell of zero.

\paragraph{Where we round.}
These steps differ from the original ones only as follows.
\begin{itemize}
\item \emph{Examples.} Every request for examples, alone or in a batch, takes the next unused rounded examples. As before, all tests that we measure together share the same blocks.
\item \emph{Auxiliary draws.} Each auxiliary normal is a multiple of $h$, drawn by \cref{lem:bits-normal} with error $\lambda$. To draw from a rational distribution on $l$ outcomes, such as a count, let $\nu$ be the largest power of two with $\nu\leq\lambda/l$. We draw a uniform multiple of $\nu$ in $[0,1)$ and take the first outcome whose partial sum strictly exceeds it. This has error at most $\lambda$ and never returns an outcome of probability zero.
\item \emph{Centers.} We skip pilots $\hat t<m$. Each new center is projected onto $[-R,R]^d$ and rounded to the $h$-grid before we add it to the pool. In a decoded point we compute $\sqrt d$ to within $h/\max\{1,r\}$, which changes each coordinate by at most $h$.
\item \emph{Moments.} Each lift in the moment recursion is rounded as in \cref{lem:storage}. We compute each statistic to within $h$ and round the clipped median to a multiple of $2^{-\ell(8/\rho)}$, where $\rho$ is the tolerance of the test.
\end{itemize}
All other computations are exact on the rounded examples.

\paragraph{Parameters.}
It remains to choose $N$, $\lambda$, $A_0$ and $h$. Let $N$ be the number of examples used if every list has $k$ centers and no pilot is skipped. The sample sizes depend on the scales only through $r/a$, which is $2L^2$ in the cover and $1/a$ in the windows. So $N$ does not depend on $B$. Also $N\geq\epsilon^{-2}$.

Let $\lambda$ be the largest power of two such that
\begin{align*}
\lambda\cdot\#\{\text{auxiliary draws and example coordinates in training}\}&\leq\delta^2/32,\\
\lambda\cdot\#\{\text{auxiliary draws for one output}\}&\leq\epsilon/16.
\end{align*}
Let $A_0$ be the least power of two with $A_0\geq2\ell(8/\lambda)$.

Finally, let $h\leq\Delta$ be the largest step that satisfies finitely many bounds of the form $h\leq2^{-(B+1)\poly}$. All of them are known in advance and do not depend on the data. We state them where we use them. The first one is
\begin{align*}
\tau\coloneqq(1+dR)h\leq\frac{\alpha m}{100}.
\end{align*}
For a stored center or a true slope $c$, rounding an example changes the residual $y-c^\top x$ by at most $\tau\leq\alpha\sigma/100$.

\begin{lemma}[Training on cells]
\label{lem:bits-cover}
With probability at least $1-\delta^2/8$ the learner does not stop early, $\mathcal C$ with its scores is a good cover, and the estimates for the windows satisfy $\E_Xe_X<\epsilon/8$ in the notation of \cref{lem:splice}.
\end{lemma}

\begin{proof}
\emph{An auxiliary learner.} We compare with an auxiliary learner. For each auxiliary normal it draws a standard normal $g$ exactly and uses $\lfloor g\rfloor_h$. It draws counts exactly from their law. It does not check for overflow. If a hypothesis of \cref{lem:bits-evaluation} fails, on the range or on the number of bits, it uses the exact statistic at the unrounded inputs. Each of these variables is within TV distance $\lambda$ of the one that the actual learner draws, by \cref{lem:bits-normal} and the rule for rational distributions. A coordinate of an example has standard deviation at most $\sqrt2R$ in each component and leaves $[-2RA_0,2RA_0)$ with probability at most $2e^{-A_0^2}\leq\lambda$. By a union bound, we can couple the two learners so that they differ with probability at most $\delta^2/32$.

From now on we consider the auxiliary learner. Condition on its past. The stored centers, pilots and frames are then fixed, its next examples before rounding are independent draws from $\mathcal L$, and its next auxiliary normals before rounding are standard normal. So the lemmas of the main text apply to the unrounded variables, and only the effect of rounding matters.

\medskip
\emph{Moment estimates.} By \cref{lem:bits-evaluation}, rounding the inputs and computing to within $h$ changes a statistic by at most $(M+1)h$. We choose $h$ so that this is at most $\rho/50$ for the smallest tolerance $\rho$ of a test. \Cref{lem:scalar} allows this error and the rounding of the median, and \cref{lem:frame-accuracy} allows the rounded lift. The moment estimates thus keep their accuracies and failure probabilities.

\medskip
\emph{Proposals.} Consider a center at distance $t>L\sigma$ from a heavy slope $\beta_i$. With probability at least $\alpha/10$ the exact absolute residual lies in $[1.1t,2.9t]$ (proof of \cref{lem:pilot}). The rounded pilot then lies in $[t,3t]$, and it is not skipped.

Given such a pilot, \cref{clm:rows} allows a change of $nt$ in the residuals. On the event of \cref{clm:rows,clm:design,clm:response}, rounding changes the design matrix and the error vector by at most $\sqrt n\,\tau$ in norm. So the rounded error vector has norm at most $\sqrt n(10r_i(t)+\tau)$, and the smallest singular value of the rounded design matrix is at least $\sqrt n(\sqrt{\alpha/2}-\tau)$. As in the proof of \cref{lem:jump}, their ratio bounds the error of the fit $z$:
\begin{align*}
\norm{z-\beta_i}\leq\frac{10r_i(t)+\tau}{\sqrt{\alpha/2}-\tau}\leq\frac{16}{\sqrt\alpha}r_i(t)\leq Lr_i(t)-\sigma.
\end{align*}
The second inequality uses $\tau\leq\alpha m/100\leq\alpha/100$ and $\tau\leq\sigma/100\leq r_i(t)/100$, and the third uses $\sigma\leq r_i(t)$ and $L\geq1+16/\sqrt\alpha$.

Projecting a proposal does not increase its distance to $\beta_i$, and rounding adds at most $2\sqrt d\,h\leq\tau\leq\sigma$. So the fit still satisfies \cref{lem:schedule}, and the decoded point does up to an extra error of $\sigma$.

\medskip
\emph{Scores.} Each order statistic of the absolute residuals changes by at most $\tau\leq\alpha D_j(z)/100$ for every $j$. For the exact residuals, the proof of \cref{lem:quantile} also works with $0.26\alpha$ and $1.9$ in place of $\alpha/4$ and $2$, since a standard normal $g$ satisfies
\begin{align*}
\Pr[\abs g<0.26\alpha]<\alpha/4\qquad\text{and}\qquad\Pr[\abs g>1.9]<1/4.
\end{align*}
After rounding we obtain the original bounds.

\medskip
\emph{Conclusion.} The proof of \cref{lem:round} allows the extra error $\sigma$. As in \cref{thm:cover}, we obtain a good cover with probability at least $1-\delta'/2$. Then $\sigma/F\leq b_0\leq\sigma$ by \cref{lem:scale}, so the test of $b_0$ is passed. By \cref{lem:splice} the windows fail with probability at most $\delta'/2$. The total failure probability is at most $\delta^2/32+\delta'<\delta^2/8$.
\end{proof}

\paragraph{The sampler.}
We use \cref{alg:draw} with the following changes.
\begin{itemize}
\item The coordinates of $X$ are multiples of $h$, drawn by \cref{lem:bits-normal} with error $\lambda$ each.
\item The center $c$ is drawn uniformly, up to error $\lambda$, by the rule for rational distributions above.
\item The variables $u$ and $V$ are uniform on the multiples of $h$ in $[0,1)$.
\item We compute $A_c(X,z)$ to within $h$ and compare the result with $V$.
\item We return the $\Delta$-cell of $(X,b_0y)$, or of $(X,0)$ if all trials fail.
\end{itemize}

\begin{lemma}[Sampling cells]
\label{lem:bits-output}
On the event of \cref{lem:bits-cover}, the law of the returned cell, filled uniformly, is within TV distance $\epsilon$ of $\mathcal L$.
\end{lemma}

\begin{proof}
\emph{Coupling.} With exact arithmetic and the same estimates, \cref{alg:draw} returns a pair whose law is within $\epsilon/4$ of $\mathcal L$, by the proof of \cref{prop:positive-noise}. We couple the two samplers so that both use the same centers and that $X$, $u$ and $V$ in the rounded sampler are the exact ones rounded down to $h\mathbb Z$. This fails with probability at most $\epsilon/16$. The cells of $X$ then agree, since $\Delta$ is a multiple of $h$.

\medskip
\emph{One trial.} We measure labels in the original units. The proposed labels, the endpoints of the windows and the acceptance probabilities of the two samplers differ by at most $M'h$ with $M'=2^{(B+1)\poly}$. The trials can have different results only in two cases:
\begin{itemize}
\item the exact proposal lies within $2M'h$ of a multiple of $\Delta$ or of an endpoint of a window, or
\item $V$ lies within $2M'h$ of the acceptance probability.
\end{itemize}
Given $X$ and the center, the exact proposal is uniform on an interval of length $2b_0W\geq m/F$, and $V$ is uniform and independent of it. So these cases have probability at most $h\,2^{(B+1)\poly}$. We choose $h$ so that their total probability over all trials is at most $\epsilon/16$. If all trials fail, both samplers return the label zero.

\medskip
\emph{Total error.} The returned cell thus has a law within $\epsilon/4+\epsilon/8$ of that of the $\Delta$-cell of $\mathcal L$. Filling the cells uniformly turns the latter law into $\mathcal L_\Delta$, and by \cref{lem:cells}
\begin{align*}
\TV(\mathcal L_\Delta,\mathcal L)\leq\tfrac12\sqrt{\chi^2(\mathcal L_\Delta\Vert\mathcal L)}\leq\frac1{5\sqrt N}\leq\frac\epsilon5.
\end{align*}
The sum is less than $\epsilon$.
\end{proof}

\begin{proof}[Proof of \cref{lem:bits-cost}]
The accuracy follows from \cref{lem:bits-cover,lem:bits-output}. For the bound on $A_0$, note that $\log(1/\lambda)=O(\log(2dk/\epsilon)+\log(1/\delta))$ and $A_0<4\ell(8/\lambda)$. Hence $\log_2A_0=O(1+\log\log(8/\lambda))=O(\log(2dk/\epsilon)+\log\log(4/\delta))$.

It remains to bound the cost. All loops and lists have bounds fixed in advance, so we only have to bound the bit lengths.
\begin{itemize}
\item Examples, centers and pilots are rationals with $(B+1)\poly$ bits. Fits are solved by fraction-free elimination, and distances are compared through their squares.
\item Frames and statistics are covered by \cref{lem:storage,lem:bits-evaluation}. A compression multiplies polynomially many stored matrices. During a diagonalization we recompute $Q^\top HQ$ from $H$ and the accumulated rotation $Q$, whose denominator is bounded in \cref{lem:rotation}.
\end{itemize}
Hence all numbers have polynomial bit length on every run.
\end{proof}

\PaperEndMatter
\end{document}